\ifx\XeTeXrevision\undefined\pdfoutput=1\fi
\documentclass[twoside,11pt]{article}
\PassOptionsToPackage{numbers,sort&compress}{natbib}
\usepackage[preprint]{jmlr2e}
\ifx\XeTeXrevision\undefined
  \usepackage[utf8]{inputenc}
  \usepackage[T1]{fontenc}
  \usepackage{lmodern}
\fi
\usepackage{amsmath,amssymb,amsthm,mathtools,bm}
\usepackage{booktabs,array}
\usepackage{graphicx}
\usepackage{enumitem}
\usepackage[colorlinks=true,linkcolor=blue,citecolor=blue,urlcolor=blue,pdftitle={Why Does Deep Learning Generalize? Coherent Fitting},pdfauthor={Takuo Hamaguchi}]{hyperref}

\newtheorem{theorem}{Theorem}[section]
\newtheorem{proposition}[theorem]{Proposition}
\newtheorem{lemma}[theorem]{Lemma}
\newtheorem{corollary}[theorem]{Corollary}
\newtheorem{assumption}[theorem]{Assumption}
\theoremstyle{remark}
\newtheorem{remark}[theorem]{Remark}

\ShortHeadings{Why Does Deep Learning Generalize? Coherent Fitting}{Hamaguchi}
\firstpageno{1}

\title{Why Does Deep Learning Generalize? Coherent Fitting}
\author{\name Takuo Hamaguchi \email{takuo-hamaguchi@proof-mining.ai} \\
\addr Independent Researcher}

\newcommand\blfootnote[1]{%
  \begingroup
  \renewcommand\thefootnote{}\NoHyper\footnote{#1}\endNoHyper
  \addtocounter{footnote}{-1}%
  \endgroup
}

\begin{document}
\maketitle
\blfootnote{Companion code, Google Colab reproduction notebooks, and standalone Lean~4 (\texttt{v4.35.0} / \texttt{Mathlib}) formalization (64-file modular package, $1{,}778$ declarations, zero \texttt{sorry}, standard three axioms; Appendix~\ref{app:proofs}): \url{https://github.com/grad13/coherent-fitting}.}

\begin{abstract}
Why do deep learning models memorize $100\%$ random labels yet generalize on structured data? How do they avoid overfitting? We find a \emph{ratchet mechanism} in which \emph{Cancellation Tension} forces models to progress from simple, shared features to finer ones ahead of memorization---whereas random labels offer no shared features and jump straight to memorization. We call this process \emph{coherent fitting}. To establish it, we begin with an inherent Kronecker structure that stratifies neural networks into nested \emph{stages}, along which Cancellation Tension gates effective capacity regardless of width. To connect these stages to mild data assumptions that hold broadly in practice, we introduce two \emph{bridges} between model and data: the \emph{Cross-Hessian} and \emph{discrete holonomy}. Together, they show how SGD pinches Cancellation Tension early in training and cross-entropy loss releases it stage by stage. Focusing on vanilla mini-batch cross-entropy SGD for simplicity, this resolves the rethinking-generalization puzzle directly in a practical setting---without infinite-width limits, continuous-time or SDE approximations, full-batch assumptions, linear or squared-loss surrogates, or synthetic data generators. Beyond this finite setup, the theory is machine-checked in Lean~4 under only four standing assumptions.
\end{abstract}


\section{Introduction}
\label{sec:intro}

A central puzzle in modern deep learning theory is how over-parameterized neural networks trained by ordinary finite-step mini-batch cross-entropy stochastic gradient descent (CE-SGD) generalize reliably on natural data while retaining sufficient capacity to memorize completely randomized labels \cite{arXiv:1611.03530,arXiv:1706.05394}. Explanations anchored purely in parameter-space capacity control, linearized neural tangent kernels, infinite-width mean-field or $\mu$P feature-learning limits \cite{arXiv:1805.09545,arXiv:2011.14522,arXiv:2303.00055,arXiv:2310.02244}, continuous-time gradient flow ($\eta \to 0$), or squared-loss surrogates miss essential structural features of real training dynamics (Table~\ref{tab:paradigm-comparison}): they either break on random labels, rely on asymptotic width limits rather than exact finite-width invariance, omit finite-width Cancellation-Tension curl compression, or lack stagewise cross-entropy margin attenuation.

\begin{figure}[t]
\centering
\includegraphics[width=0.96\textwidth]{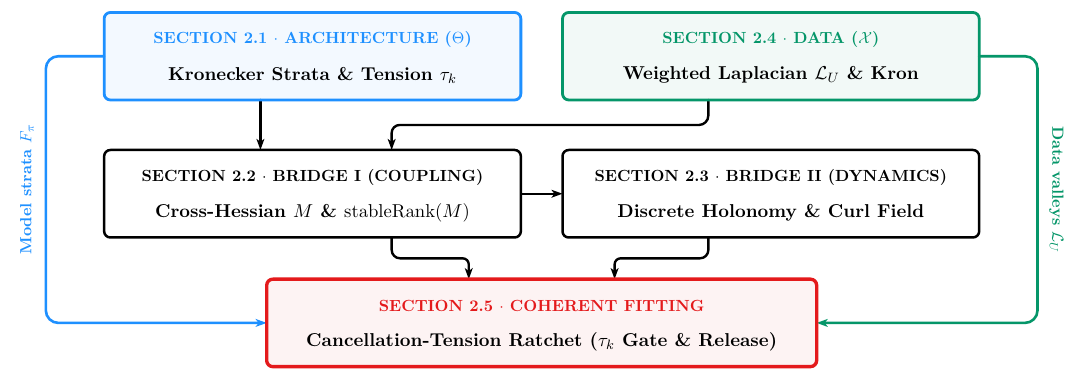}
\caption{Architecture--data bridge and Cancellation-Tension ratchet. Parameter-space strata and $\tau_k$ (blue, Section~\ref{sec:ch1}) meet data-space Laplacian geometry $\mathcal{L}_U$ (green, Section~\ref{sec:ch4}) across the Cross-Hessian and discrete-holonomy bridges (Sections~\ref{sec:ch2}--\ref{sec:ch3}) to drive coherent fitting (red, Section~\ref{sec:ch5}).}
\label{fig:overview}
\end{figure}

\paragraph{Architecture--data bridge and the Cancellation-Tension ratchet.}
This paper shows that under plain finite-step CE-SGD, generalization arises from an \emph{architecture--data bridge} across $(\Theta, \mathcal{X})$ (Figure~\ref{fig:overview}) that drives a \emph{Cancellation-Tension ratchet} along training time $t$. Across space, the Cross-Hessian $M = D_x g_\theta$ and finite-step discrete holonomy $[T_{B_1}, T_{B_2}]$ bridge parameter symmetries to the valley spectrum of the label-free data Laplacian $\mathcal{L}_U$. Along training time, \emph{Cancellation Tension} $\tau_k(a)$---a scalar measuring redundant-unit cancellation on function-preserving fibers---ratchets the network up through nested representations via two coupled laws (Section~\ref{sec:ch5}): \textup{(Law~I: Capacity Gating)}~near-minimal $\tau_k \approx 1/k$ confines trajectories near symmetric Kronecker strata $F_{\pi_s}$ and caps effective capacity ($\mathrm{stableRank}(M)$) independently of width; and \textup{(Law~II: Dynamic Relaxation)}~across the finite non-catapult step-size window $0 < \eta < \eta_{\mathrm{cat}}$, discrete dynamics initially pinch $\tau_k$ near $1/k$ ($O(\eta^{-1})$ via Edge-of-Stability and $O(\eta^{-4/3})$ at fixed commutator budget via discrete holonomy) and relax this ceiling notch by notch as coarse stages saturate under cross-entropy loss, advancing $F_{\pi_s} \to F_{\pi_{s+1}}$ without eroding prior margins.

Three structural ingredients in Sections~\ref{sec:ch1}--\ref{sec:ch4} underpin this mechanism:
\begin{enumerate}[leftmargin=2em,itemsep=1pt]
  \item \textbf{Kronecker strata and Cancellation Tension on $\Theta$ (Section~\ref{sec:ch1}).} Unit-permutation symmetries and function-preserving affine expansions stratify $\Theta$ into nested subspaces $F_\pi = \mathrm{Fix}(S_\pi)$, where finite-step linear stability compactifies $\tau_k(a)$ around symmetric Kronecker points.
  \item \textbf{Two analytical bridges: Cross-Hessian and discrete holonomy (Sections~\ref{sec:ch2}--\ref{sec:ch3}).} $M = D_x g_\theta$ gates width-independent capacity via $\mathrm{stableRank}(M)$, while $[T_{B_1}, T_{B_2}]$ complements EoS ($O(\eta^{-1})$) as an SDE-free mini-batch pillar---acting even sub-EoS via $\eta^4 \tau_k^3$ curl and separating intra- vs.\ inter-valley pairs on $\mathcal{L}_U$.
  \item \textbf{Label-free data geometry on $\mathcal{X}$ (Section~\ref{sec:ch4}).} Independently of architecture or labels, $U(x) = -\log p(x)$ induces the weighted data Laplacian $\mathcal{L}_U$ and multiscale Kron reduction $L_U^{\mathrm{eff}}$, providing the intra-valley spectral gap that suppresses fine-scale gradient fluctuations on structured tasks.
\end{enumerate}

\paragraph{What is assumed.}
To answer Zhang et al.\ \cite{arXiv:1611.03530} in the \textbf{actual and practical} setting of deep learning, we make every positive premise explicit upfront. Because Zhang et al.\ already established the clean-versus-random generalization puzzle under plain SGD without explicit regularizers, we focus on the vanilla setting---a finite-width $\mathrm{ReLU}$ or $\tanh$ network trained by finite-step mini-batch CE-SGD---for simplicity; even this baseline setting already requires a substantial body of analysis, and we expect the mechanism to extend naturally to richer settings such as momentum, Adam, and weight decay (see Theorem~\ref{thm:ch3-weight-decay} for $\lambda > 0$). Beyond this concrete model, optimizer, and point-local Kronecker stage specification, our end-to-end ratchet theorem is formalized in Lean~4 (Assumption~\ref{assump:5-2}, Proposition~\ref{prop:ch5-converses}, and Table~\ref{tab:mechanism-vs-batch}) under \textbf{strictly four standing assumptions}---imposing zero trajectory recurrences over $t \in \mathbb{N}$---so that all $K$ stages hit and retain margin $\gamma_0$ ahead of $T_{\mathrm{mem}}$ with high probability $\ge 1 - \delta$:
\begin{enumerate}[leftmargin=2em,itemsep=1pt]
  \item \textbf{\underline{\smash{(A1) Mild step size}}\vphantom{p}} ($0 < \eta < \eta_{\mathrm{cat}}$): the learning rate is positive and realistically bounded below the divergence cutoff where large steps blow up (Section~\ref{sec:ch5}).
  \item \textbf{\underline{\smash{(A2) Distinct mini-batches}}\vphantom{p}} ($B_1 \neq B_2$): updates draw ordinary mini-batches from the dataset rather than repeating one fixed batch, so consecutive steps differ and induce batch-order curl (Section~\ref{sec:ch3}).
  \item \textbf{\underline{\smash{(A3) Small full-rank initialization}}\vphantom{p}}: initial weights at $t = 0$ are small and generically full-rank (with no artificially tied units, driving Phase-0 alignment and carrying a non-zero seed for finer stages; Sections~\ref{sec:ch1}, \ref{sec:ch5}).
  \item \textbf{\underline{\smash{(A4) Natural data has valley geometry}}\vphantom{p}}: inputs concentrate along class-consistent density valleys rather than unstructured noise or $100\%$ random labels, formalized via the data Laplacian spectral gap and coarse signal dominance (Sections~\ref{sec:ch4}--\ref{sec:ch5}).
\end{enumerate}

\paragraph{What is \emph{not} assumed.}
Conversely, because a theory of practical deep learning cannot trade away the real architecture, loss, or finite-step dynamics for tractable surrogates, our analysis rejects five pervasive idealizations (Table~\ref{tab:paradigm-comparison}):
\begin{enumerate}[leftmargin=2em,itemsep=1pt]
  \item \textbf{\underline{\smash{No infinite-width limit}}\vphantom{p}} ($m \to \infty$): rejecting NTK, Mean-Field, and $\mu$P asymptotics \cite{arXiv:1806.07572,arXiv:1805.09545,arXiv:2011.14522,arXiv:2310.02244}, finite-width networks are analyzed directly via Kronecker symmetry strata $F_\pi = \mathrm{Fix}(S_\pi)$ and Cancellation Tension $\tau_k(a)$.
  \item \textbf{\underline{\smash{No infinitesimal-step or SDE limit}}\vphantom{p}} ($\eta \to 0$): rejecting gradient flow, Brownian SDEs, and small-$\eta$ scalar potentials \cite{arXiv:2101.12176}, dynamics are analyzed at finite non-catapult step sizes $0 < \eta < \eta_{\mathrm{cat}}$, preserving the $2/\eta$ wall and non-conservative curl.
  \item \textbf{\underline{\smash{No full-batch assumption}}\vphantom{p}} ($B_1 = B_2$): while minimal coherent fitting closes under full-batch GD via EoS ($O(\eta^{-1})$), practical mini-batch SGD ($B_1 \neq B_2$) often operates sub-EoS ($\lambda_{\max} < 2/\eta$), which discrete holonomy $[T_{B_1}, T_{B_2}]$ closes without SDEs (Table~\ref{tab:mechanism-vs-batch}).
  \item \textbf{\underline{\smash{No linear-network, frozen-feature, or squared-loss surrogate}}\vphantom{p}}: avoiding deep linear, quadratic, or constant-curvature MSE models, theorems hold on nonlinear $\mathrm{ReLU}$ and $\tanh$ networks under cross-entropy loss, whose Fisher factor $p(1 - p) \le e^{-\gamma_0}$ drives stage release.
  \item \textbf{\underline{\smash{No synthetic data generator}}\vphantom{p}}: imposing neither Gaussian inputs nor fixed tree grammars, natural data enter via a positive discrete graph Laplacian gap $\lambda_{\mathrm{in}} > 0$ and multiscale Kron hierarchy of $L_U$ (analogous to finite variance in probability theory).
\end{enumerate}

\paragraph{Paper organization and companion archive.}
Section~\ref{sec:ch5} combines these ingredients (Figure~\ref{fig:overview}) into the two main theorems of coherent fitting (Theorems~\ref{thm:5-1} and~\ref{thm:5-2}) and establishes why removing any single pillar---randomizing labels, replacing cross-entropy with squared loss, or sending $\eta \to 0$---breaks the mechanism. Section~\ref{sec:experiments} evaluates these structural predictions across fourteen empirical settings on sample-additive architectures (controlled at $\lambda = 0$ with explicit negative controls), Section~\ref{sec:related} situates the framework within prior and concurrent literature, and Section~\ref{sec:ch6} concludes. Self-contained proof derivations, noisy-label and rational-rate extensions, the Lean~4 formalization index, and experimental protocols are given in Appendices~\ref{app:proofs}--\ref{app:experiments}; standalone Lean~4 proofs, self-contained Google Colab notebooks, and the interactive companion website are available at \url{https://github.com/grad13/coherent-fitting}.

\begin{table}[t]
\centering
\footnotesize
\setlength{\tabcolsep}{3.5pt}
\renewcommand{\arraystretch}{1.15}
\caption{Comparison of deep learning generalization and optimization frameworks across four structural phenomena under plain finite-step mini-batch CE-SGD.}
\label{tab:paradigm-comparison}
\begin{tabular}{@{}>{\raggedright\arraybackslash}p{0.29\textwidth}cccc@{}}
\toprule
Framework & \shortstack{100\% Random\\Memorization} & \shortstack{Width-Indep.\\Capacity Gating} & \shortstack{Finite-$\eta$\\Batch Curl} & \shortstack{CE Margin\\Release} \\
\midrule
Uniform Capacity / Static Norm & No & Partial & No & No \\
Infinite-Width NTK \cite{arXiv:1806.07572} & Yes & No (frozen) & No & No \\
Mean-Field / $\mu$P \cite{arXiv:1805.09545,arXiv:2011.14522} & Yes & Limit ($m\!\to\!\infty$) & No $\tau_k$ pinch & No stage notch \\
Flow / $O(\eta^2)$ BEA \cite{arXiv:2101.12176,arXiv:2312.16143,arXiv:2311.00235,arXiv:2502.01557} & Yes & No ($\tau_{\max}\!=\!\infty$) & Yes ($\frac{\eta}{2}[H_2,H_1]$) & Partial (no $\tau_k$) \\
IG / Static SLT \cite{fukumizu-amari-2000,arXiv:1208.6338} & Static & Static ($n$-axis) & No & No \\
\textbf{Present (Bridge \& $\tau_k$ Ratchet)} & \textbf{Yes} & \textbf{Yes ($\le p_s$)} & \textbf{Exact + $\tau_k$ pinch} & \textbf{Yes ($e^{\gamma_0}$)} \\
\bottomrule
\end{tabular}
\end{table}

\clearpage
\section{Theoretical Framework}
\label{sec:theory}
\subsection{Architecture: Kronecker Structure and Cancellation Tension}
\label{sec:ch1}
\label{sec:ch1-k-expansion}
\label{sec:ch1-k-valleys}
\label{sec:ch1-cc-expansion}
\label{sec:ch1-cancellation-tension}
\label{sec:ch1-gaussian-init}
\label{sec:ch1-deriving-k}

Every neural function $f$ inhabits an unbounded redundancy fiber
$\mathcal{F}(f) := \{\theta \in \Theta \mid f_\theta \equiv f\}$ where
classical statistical regularity breaks down. Statically, every realization
in $\mathcal{F}(f)$ represents the exact same input--output map; yet a finite
step size $\eta > 0$ breaks that symmetry through curvature tension and the
linear-stability ceiling $2/\eta$. What appears statically as degenerate
overparameterization is, dynamically, the geometric structure that governs how
neural networks learn under ordinary finite-step stochastic gradient descent
(SGD).

\paragraph{Kronecker expansion and singular permutation strata.}
Consider a sequential neural network
$f_\theta : \mathbb{R}^{d_{\mathrm{in}}} \to \mathbb{R}^{d_{\mathrm{out}}}$
of computational depth $L \ge 0$ (layer widths
$n_0 = d_{\mathrm{in}}, n_1, \dots, n_L, n_{L+1} = d_{\mathrm{out}}$)
parameterized by $\theta \in \Theta = \mathbb{R}^P$. Classical information
geometry treats $\Theta$ as a smooth regular manifold whose Fisher information
metric is everywhere positive definite. Overparameterized neural networks
violate this regularity because distinct parameter vectors represent the exact
same input--output function, forming a nontrivial \emph{redundancy fiber}
(iso-functional fiber)
\begin{equation}
\label{eq:ch1-iso-fiber}
\mathcal{F}(f) \;:=\; \bigl\{\theta \in \mathbb{R}^P \;\big|\; f_\theta(x) = f(x) \text{ for all } x \in \mathbb{R}^{d_{\mathrm{in}}}\bigr\}.
\end{equation}

Hidden-unit permutation symmetries $S_p$ (acting on $p$ hidden units) and
unit-replication degeneracies inside $\mathcal{F}(f)$ cause the Fisher
information matrix to lose rank throughout $\Theta$, partitioning parameter
space into a \emph{stratified singular space}
\cite{fukumizu-amari-2000,arXiv:1208.6338}. For any unit-equality partition
$\pi$, let $S_\pi \le S_p$ be the subgroup permuting units within blocks of
$\pi$; its fixed-point subspace $F_\pi := \mathrm{Fix}(S_\pi) \subset \mathbb{R}^P$
is the closure of the corresponding labelled coincidence stratum, and coarser
partitions intersect via $F_\pi \cap F_\rho = F_{\pi \vee \rho}$.
Fukumizu and Amari \cite{fukumizu-amari-2000}, Fukumizu et al.\ \cite{arXiv:1906.04868},
and \c{S}im\c{s}ek et al.\ \cite{arXiv:2105.12221} showed that replicating
units of a narrow core network embeds its critical points into $F_\pi$ as
critical points, semi-flat minima, or saddles, instantiating Palais's principle
of symmetric criticality \cite{doi:10.1007/BF01941322} and Michel's orbit-type
stratification \cite{doi:10.1103/RevModPhys.52.617}.

\paragraph{Stages versus computational layers.}
This section extends those static and continuous-time results to \emph{plain
finite-step Cross-Entropy (CE) SGD} (no weight decay) over iterated Kronecker
expansion hierarchies. We keep
computational \emph{layers} (depth $L$) strictly distinct from structural
Kronecker expansion \emph{stages}:
\begin{itemize}
\item \textbf{One stage:} a single specified Kronecker-product expansion
embedding a core parameter space $\mathbb{R}^q$ into a wider space
$\mathbb{R}^P$ while preserving $f_\theta$.
\item \textbf{Multistage structure:} an iterated sequence of Kronecker-product
expansions with explicit intermediate models (for example, $2^n$ chains
$2 \to 4 \to 8$ or $3^n$ chains $3 \to 9 \to 27$).
\end{itemize}

Relations between two networks are always stated in symbols: componentwise
parameter equality $\theta_1 = \theta_2 \in \mathbb{R}^P$, represented-function
equality $f_{\theta_1}(x) = f_{\theta_2}(x)$ for all
$x \in \mathbb{R}^{d_{\mathrm{in}}}$ (membership in the same iso-functional
fiber $\mathcal{F}(f)$), or equality modulo a named symmetry group
$\theta_1 = g \cdot \theta_2$.

Fukumizu-type local attractor results establish only a local statement near an
embedded core minimum; global entry from generic initialization under
finite-step CE-SGD is analyzed in Section~\ref{sec:ch5}.

\paragraph{Minimal $k = 2$ Kronecker expansion example.}
To make Kronecker expansion concrete without positive homogeneity, consider a
two-layer network $f(x) = W_2\,\sigma(W_1 x)$
($W_1 \in \mathbb{R}^{m \times d_{\mathrm{in}}}$,
$W_2 \in \mathbb{R}^{d_{\mathrm{out}} \times m}$), or a deeper block inserting
an intermediate hidden layer $W_{\mathrm{hid}} \in \mathbb{R}^{m' \times m}$ as
$f(x) = W_2\,\sigma\bigl(W_{\mathrm{hid}}\,\sigma(W_1 x)\bigr)$. Duplicating
each hidden layer once ($k = 2$) with $u_2 := (1, 1)^\top$ and averaging
projection $P_2 := \frac{1}{2} u_2 u_2^\top$ embeds the weights as
\begin{equation}
\label{eq:ch1-k2-example}
\tilde{W}_1 \;=\; \begin{pmatrix} 1 \\ 1 \end{pmatrix} \otimes W_1, \qquad
\tilde{W}_{\mathrm{hid}} \;=\; \frac{1}{2}\begin{pmatrix} 1 & 1 \\ 1 & 1 \end{pmatrix} \otimes W_{\mathrm{hid}}, \qquad
\tilde{W}_2 \;=\; \frac{1}{2}\begin{pmatrix} 1 & 1 \end{pmatrix} \otimes W_2.
\end{equation}
For \emph{every} elementwise activation $\sigma$ (both $\tanh$ and
$\mathrm{ReLU}$), the first hidden block outputs identical copies
$\sigma(\tilde{W}_1 x) = u_2 \otimes \sigma(W_1 x)$; multiplying by
$\tilde{W}_{\mathrm{hid}}$ uses $P_2 u_2 = u_2$ to propagate identical
copies across hidden layers, and readout averaging
$\frac{1}{2} u_2^\top u_2 = 1$ recovers $\tilde{f}(x) = f(x)$ for all
$x \in \mathbb{R}^{d_{\mathrm{in}}}$. Moreover, for any batch loss $L_B$,
chain-rule differentiation yields
$\nabla_{\tilde{W}_1} L_B = \frac{1}{2} u_2 \otimes \nabla_{W_1} L_B$,
$\nabla_{\tilde{W}_{\mathrm{hid}}} L_B = P_2 \otimes \nabla_{W_{\mathrm{hid}}} L_B$,
and $\nabla_{\tilde{W}_2} L_B = u_2^\top \otimes \nabla_{W_2} L_B$: one
plain SGD step keeps the parameters strictly inside the Kronecker subspace
(with exact layerwise effective step-size factors $\frac{1}{2}, 1, 2$).
Iterating~\eqref{eq:ch1-k2-example} $s$ times produces the multistage tensor
power $P_2^{\otimes s} \otimes W_{\mathrm{hid}}$, whereas replacing the
symmetric readout average $(\frac{1}{2}, \frac{1}{2})$ by an asymmetric split
$(a_1, 1 - a_1)$ leads to the Cancellation-Copy fiber below.

\paragraph{Isometric versus non-isometric compatible embeddings.}
The parameter-space metric induced by symmetric copy redundancy splits
according to whether the activation $\sigma : \mathbb{R} \to \mathbb{R}$ is
positively homogeneous ($\sigma(\alpha z) = \alpha \sigma(z)$ for all
$\alpha > 0$, $z \in \mathbb{R}$). For ReLU-type activations, scaling both
incoming and readout weights by $1/\sqrt{m}$ yields composite copy matrices
$C_i \in \mathbb{R}^{n_i^{\mathrm{wide}} \times n_i^{\mathrm{core}}}$
satisfying $C_i^\top C_i = I$, making $E_C : \mathbb{R}^q \to \mathbb{R}^P$ an
exact \emph{Euclidean isometry}. For $\tanh$, positive homogeneity fails: one
copies incoming weights without rescaling ($\times 1$) and averages readout
weights by $1/m$, yielding a \emph{non-isometric compatible embedding}
$E : \mathbb{R}^q \to \mathbb{R}^P$ that preserves $f_\theta$ and finite-step
SGD invariance without assuming positive homogeneity.

On multistage Kronecker subspaces $M_0 := \mathrm{range}(E_C) \subset \mathcal{F}(f)$, exact
finite-step SGD trajectory transport holds without leakage into $M_0^\perp$,
mirroring synchrony subspaces in coupled-cell networks
\cite{arXiv:1209.3209,doi:10.1017/S0305004107000345} and architecture-induced
invariant manifolds \cite{arXiv:2510.09564}.

\begin{theorem}
\label{thm:ch1-async-transport}
Let $g(B, \theta) := \nabla_\theta L_B(\theta) \in \mathbb{R}^P$ be the batch
CE gradient, and consider plain finite-step SGD
$\theta_{t+1} = \theta_t - \eta_t g(B_t, \theta_t)$ ($t \in \mathbb{N}$)
with arbitrary real learning rates $\eta_t \in \mathbb{R}$ and arbitrary
minibatch sequence $B_t$. For any uniform compatible embedding
$E : \mathbb{R}^q \to \mathbb{R}^P$ with coordinate-wise effective-rate factors
$\mathrm{rate}_c > 0$ and linear Jacobian $J_E : \mathbb{R}^q \to \mathbb{R}^P$,
the wide trajectory obeys
\begin{equation}
\theta_t(E(\varphi_0)) \;=\; E\bigl(\varphi^{\mathrm{rate}}_t(\varphi_0)\bigr)
\qquad (\forall t \in \mathbb{N}),
\end{equation}
with zero gradient leakage into $\mathrm{range}(J_E)^\perp$ and two-step SGD
commutator contained in $\mathrm{range}(J_E)$.
\end{theorem}

\paragraph{Off-manifold Parseval band filtration.}
Practical training trajectories lie off the exact symmetry submanifold $M_0$.
To quantify multistage structure for off-manifold parameters
$\theta \notin M_0$, consider a nested filtration of stage tangent subspaces
$U_0 \le U_1 \le \dots \le U_K = \mathbb{R}^P$ (with $M_m \subset U_m$ for each
stage index $m \in \{0, \dots, K\}$). Defining orthogonal band projections
$\Pi_0 := P_{U_0}$ and $\Pi_{m+1} := P_{U_{m+1}} - P_{U_m}$ yields the exact
Euclidean Parseval decomposition $\|\theta\|_2^2 = \sum_{m=0}^K \|\Pi_m(\theta)\|_2^2$,
which satisfies \emph{permutation equivariance} under every hidden-unit
permutation $\pi \in S_p$: mapping $(U_m, \theta) \mapsto (\pi(U_m), \pi\cdot\theta)$
preserves every band norm $\|\Pi_m(\theta)\|_2 = \|\pi(\Pi_m)(\pi\cdot\theta)\|_2$
isometrically (while an unpermuted fixed filtration $U_m$ is not generally permutation-invariant;
extending permutation-modulo linear mode connectivity
\cite{arXiv:2110.06296,arXiv:2209.04836} from static endpoints to finite-step
dynamics). Theorem~\ref{thm:ch1-spectral-truncation} next connects
parameter-space Parseval tail energy (non-redundant energy outside $U_m$)
directly to function-space discrepancy at arbitrary depth $L \ge 0$, and
Proposition~\ref{prop:ch1-stage-separation} establishes a quantitative converse separating stages.

\begin{theorem}
\label{thm:ch1-spectral-truncation}
Assume $\sigma : \mathbb{R} \to \mathbb{R}$ is $1$-Lipschitz and satisfies
$\sigma(0) = 0$. For any depth $L \ge 0$, flattened parameter vector $\theta \in \mathbb{R}^P$, stage index $m \in \{0, \dots, K\}$,
and orthogonal projection $\theta_m := P_{U_m}(\theta)$, every input
$x \in \mathbb{R}^{d_{\mathrm{in}}}$ and output coordinate
$o \in \{1, \dots, d_{\mathrm{out}}\}$ obey
\begin{equation}
\bigl(f_\theta(x)_o - f_{\theta_m}(x)_o\bigr)^2 \;\le\;
\Bigl((\|\theta\|_2^2 + 1)^{L+1} - (\|\theta\|_2^2)^{L+1}\Bigr)(\|x\|_2^2 + 1)
\sum_{j > m} \|\Pi_j(\theta)\|_2^2.
\end{equation}
In particular, whenever $\theta \in M_m$, the tail energy vanishes and
$f_\theta(x) = f_{\theta_m}(x)$ identically.
\end{theorem}

\begin{proposition}
\label{prop:ch1-stage-separation}
For any monotone $1$-Lipschitz activation with $\sigma(0) = 0$ at $L = 1, K = 2$,
every parameter on $M_0$ and its entire permutation orbit incurs error $\ge 1/2$
on a three-point bump target, whereas for $\sigma \in \{\mathrm{ReLU}, \tanh\}$, $M_1$ achieves error $< 1/32$ (hence
$M_0 \subsetneq_{\mathrm{fn}} M_1$). Consequently, any flattened parameter vector $\theta \in \mathbb{R}^P$ achieving error $\mathrm{err} < 1/2$ obeys
\begin{equation}
\left(\frac{1}{2} - \mathrm{err}\right)^2 \;\le\;
2(2\|\theta\|_2^2 + 1)\bigl(\|\Pi_1 \theta\|_2^2 + \|\Pi_2 \theta\|_2^2\bigr)
\;\implies\; \|\Pi_1 \theta\|_2^2 + \|\Pi_2 \theta\|_2^2 > 0.
\end{equation}
\end{proposition}

\paragraph{Singular learning theory and layerwise effective rates.}
In Watanabe's singular learning theory \cite{arXiv:1208.6338}, a Kronecker
symmetry stratum $F_\pi \subset \mathcal{F}(f)$ possesses a degenerate Fisher
nullspace and a real log canonical threshold (RLCT) $\lambda < d/2$. Coarse
strata dominate the Bayesian free energy $F_n \approx n L_n + \lambda \log n$
at small sample sizes $n$ until non-realizability
(Proposition~\ref{prop:ch1-stage-separation}) unlocks finer bands; Section~\ref{sec:ch5}
shows that finite-step CE-SGD traverses this same coarse-to-fine ordering along
training time $t$.

As an independent structural property across depth, Kronecker copying also
determines exact layerwise effective learning rates without invoking positive
homogeneity:

\begin{theorem}
\label{thm:ch1-rational-scale}
For any depth $L \ge 0$, layer widths $n_0, \dots, n_{L+1} \in \mathbb{N}_{\ge 1}$,
and positive copy multiplicities $c_0, \dots, c_{L+1} \in \mathbb{N}_{\ge 1}$
with $c_0 = c_{L+1} = 1$, Kronecker copying preserves represented functions
($\theta \in \mathcal{F}(f_\varphi)$), batch loss, and plain SGD, while
assigning exact layer-$i$ effective rates
\begin{equation}
\mathrm{rate}_{W_i} = \frac{c_i}{c_{i+1}}, \qquad
\mathrm{rate}_{b_i} = \frac{1}{c_{i+1}} \qquad (i = 0, \dots, L).
\end{equation}
\end{theorem}

Two algebraic corollaries---the realization of any positive rational effective
rate $p/q \in \mathbb{Q}_{>0}$ at depth $L = 2$ (impossible at $L = 1$) and the
all-step equivalence to ReLU $\alpha = \sqrt{k}$ rescaling at $L = 1$---are
recorded in Appendix~\ref{app:rational-scale}.

\paragraph{Cancellation-Copy expansion and affine hyperplane.}
A natural question is whether uniform Kronecker chains are overly
special, and what else lies inside the iso-functional fiber $\mathcal{F}(f)$ at
arbitrary widths---such as unequal unit duplications, zero-padded extra
neurons, or opposite-sign cancelling copies.

Fix a narrow network $\theta_{\mathrm{narrow}}$ and isolate one hidden unit
$(v, w) \in \mathbb{R}^{d_{\mathrm{out}}} \times \mathbb{R}^{d_{\mathrm{in}}}$
contributing $v\,\sigma(w^\top x)$ to the logits
$f_{\theta_{\mathrm{narrow}}}(x) \in \mathbb{R}^{d_{\mathrm{out}}}$ (with all
other units held fixed and the bias absorbed into
$x \in \mathbb{R}^{d_{\mathrm{in}}}$ via an appended $1$). For any copy
multiplicity $k \in \mathbb{N}_{\ge 2}$ and any real allocation vector
$a = (a_1, \dots, a_k) \in \mathbb{R}^k$ in the unbounded
\emph{Cancellation-Copy (CC) affine hyperplane}
\begin{equation}
\mathcal{A}_k \;:=\; \Bigl\{a = (a_1, \dots, a_k) \in \mathbb{R}^k \;\Big|\; \sum_{j=1}^k a_j = 1\Bigr\},
\end{equation}
define the $k$-way CC embedding $\theta(a)$ replacing $(v, w)$ by $k$ aligned
units $(v_j, w_j) := (a_j v, w)$ for $j = 1, \dots, k$. Because
$\sum_{j=1}^k a_j = 1$ with unrestricted sign and magnitude, every
$a \in \mathcal{A}_k$ lies strictly inside
$\mathcal{F}(f_{\theta_{\mathrm{narrow}}})$---preserving
$f_{\theta(a)}(x) = f_{\theta_{\mathrm{narrow}}}(x)$ and
$L_B(\theta(a)) = L_B(\theta_{\mathrm{narrow}})$ identically for every
activation $\sigma$. Writing
$\mathbf{1}_k := (1, \dots, 1) \in \mathbb{R}^k$ and standard basis vectors
$e_m \in \{0, 1\}^k$, three regimes sit on this single affine space:
\begin{itemize}
\item \textbf{Kronecker (K) expansion point:}
$a = a^{\mathrm{K}} := \frac{1}{k}\mathbf{1}_k$ (symmetric equal-weight
duplication).
\item \textbf{Zero-padding branch ($a = e_m \in \{0, 1\}^k$):} for example
$a = (1, 0)$ at $k = 2$. At $a_j = 0$, the incoming weight $w_j$ decouples from
$f_\theta$; collapsing $w_j \to 0$ yields the \emph{full zero-padding} singular
point $(v_j, w_j) = (0, 0)$ that embeds an $(N - 1)$-wide model inside an
$N$-wide model (e.g., width $33 = 2^5 + 1$ dropping to $32 = 2^5$).
\item \textbf{Opposite-sign cancellation copies ($a_j < 0$):} allocation
vectors $a \in \mathcal{A}_k$ with at least one negative entry (for example
$a = (10, -9) \in \mathcal{A}_2$), where large opposite-sign copies partially
cancel in the sum $\sum_j a_j v = v$.
\end{itemize}

\paragraph{Vector readouts and orthogonal channel cancellation.}
In general output dimension $d_{\mathrm{out}} \ge 2$ (including multi-class
readouts and CNN output channels), this iso-functional fiber generalizes
directly to $k$ aligned units $(v_j, w)$ with vector readouts
$V = (v_1, \dots, v_k) \in (\mathbb{R}^{d_{\mathrm{out}}})^k$ satisfying
$\sum_{j=1}^k v_j = v$. Writing $v_j = \frac{1}{k}v + u_j$ with
$\sum_{j=1}^k u_j = 0$ reveals a genuinely higher-dimensional form of
redundancy absent in scalar outputs: \emph{orthogonal cancellation}
($u_j \perp v$), where zero-sum vectors orthogonal to $v$ vanish in the logit
sum yet carry nonzero channel energy.

\paragraph{Rank-drop dichotomy and consecutive-width inclusion.}
Crucially, the null-redundancy branch $a = e_m$ exhibits a sharp
\emph{rank-drop dichotomy ($N \to N - 1$)} under plain finite-step CE-SGD. Let
$\delta_s := \nabla_f \ell_{\mathrm{CE}}(f_{\theta_{\mathrm{narrow}}}(x_s), y_s) \in \mathbb{R}^{d_{\mathrm{out}}}$
denote the per-sample logit residual on batch $B$. At \emph{output-only}
zero-padding ($v_2 = 0, w_2 \neq 0$), the incoming gradient vanishes
($\nabla_{w_2} L_B = 0$), but the outgoing gradient
$\nabla_{v_2} L_B = \frac{1}{|B|}\sum_{s \in B} \delta_s \sigma(w_2^\top x_s)$
is generically nonzero, waking up the dormant unit immediately on step~1. By
contrast, at \emph{full} zero-padding $(v_2, w_2) = (0, 0)$, $\sigma(0) = 0$
(both $\tanh$ and ReLU) annihilates both $\nabla_{v_2} L_B = 0$ and
$\nabla_{w_2} L_B = 0$ for every batch $B$: the extra unit remains strictly
invariant at $(0, 0)$ for all $t \in \mathbb{N}$, while the remaining $N - 1$
units follow the exact $(N - 1)$-unit SGD trajectory (note that exact
invariance does not imply transverse stability if the saddle has negative
normal curvature). Near $(0, 0)$ with $\|v_2\|_2 \le \epsilon$,
$\|w_2\|_2 \le \delta$, bounded inputs $\|x_s\|_2 \le R$, and $1$-Lipschitz
$\sigma$, the extra unit's logit contribution is bounded by $\epsilon \delta R$
and its one-step parameter movement by $O(\eta(\epsilon + \delta))$, giving
quantitative continuity for prime widths $2^n \pm 1$ embedding $(2^n)$-wide
Kronecker valleys.

\paragraph{Cancellation Tension across scalar, vector, and matrix readouts.}
Although every $a \in \mathcal{A}_k$ represents the exact same function $f$,
distinct realizations on the fiber carry drastically different curvature costs.
For a $k$-way allocation vector $a = (a_1, \dots, a_k) \in \mathcal{A}_k \subset \mathbb{R}^k$
($k = \dim(a) \ge 2$), write $\Delta a := a - a^{\mathrm{K}} \in \mathbb{R}^k$
(so $\langle \Delta a, \mathbf{1}_k \rangle = 0$) and define its
\emph{Cancellation Tension}
\begin{equation}
\tau_k(a) \;:=\; \sum_{j=1}^k a_j^2 \;=\; \|a\|_2^2 \;=\; \frac{1}{k} + \|\Delta a\|_2^2 \;\in\; \left[\frac{1}{k},\, \infty\right).
\end{equation}
For general vector readouts
$V = (v_1, \dots, v_k) \in (\mathbb{R}^{d_{\mathrm{out}}})^k$ with
$v := \sum_{j=1}^k v_j \neq 0$ and mean $\bar{v} := \frac{1}{k}v$, the
dimensionless \emph{general-dimension Cancellation Tension} is
\begin{equation}
\tau_k(V) \;:=\; \frac{\sum_{j=1}^k \|v_j\|_2^2}{\bigl\|\sum_{j=1}^k v_j\bigr\|_2^2}
\;=\; \frac{1}{k} + \frac{\sum_{j=1}^k \|v_j - \bar{v}\|_2^2}{\|v\|_2^2},
\end{equation}
where $\tau_k$ is evaluated on the \emph{normalized/projective Cancellation-Copy fiber}: for $1$-homogeneous $\mathrm{ReLU}$, positive homogeneity identifies $(v_j, w_j)$ with $(\|w_j\|_2 v_j, \hat{w}_j)$ on equal-direction fibers ($\hat{w}_j := w_j / \|w_j\|_2$), whereas for non-homogeneous $\tanh$ it is evaluated on raw $(v_j, w)$ along equal-incoming-weight fibers $w_j = w$; exact full zero-padding $(v, w), (0, 0)$ lies on the invariant boundary excluded by full-rank active-cone initialization~\textup{(A3)}. With logit Hessian $H_z \succeq 0$ (assuming $v^\top H_z v > 0$), the
corresponding \emph{matrix Cancellation Tension} is
$\tau_{H_z}(V) := (\sum_{j=1}^k v_j^\top H_z v_j) / (v^\top H_z v)$, which
reduces to $\tau_k(a)$ along rank-1 allocations $v_j = a_j v$. The quadratic
($\ell_2^2$) geometry---rather than an $\ell_1$ norm---is forced directly by
Gauss--Newton Gram products $J^\top J$: it strictly separates Kronecker
expansion ($\tau_k = 1/k$), output-zero padding ($\tau_k = 1$), and
opposite-sign high-tension cancellation copies ($\tau_k > 1$; e.g.,
$a = (10, -9) \in \mathcal{A}_2$ has $\tau_2(a) = 181$, which is $362\times$
larger than the Kronecker point).

\begin{lemma}
\label{lem:ch1-tau-scaling}
On the CC hyperplane $\mathcal{A}_k$, let
$g_v := \nabla_v L_B(\theta_{\mathrm{narrow}}) \in \mathbb{R}^{d_{\mathrm{out}}}$
and $g_w := \nabla_w L_B(\theta_{\mathrm{narrow}}) \in \mathbb{R}^{d_{\mathrm{in}}}$
be the narrow batch CE gradients, let
$H_w^{\mathrm{GN}} := \frac{1}{|B|}\sum_{s \in B} J_{w,s}^\top H_{z,s} J_{w,s} \in \mathbb{R}^{d_{\mathrm{in}} \times d_{\mathrm{in}}}$
be the narrow incoming Gauss--Newton block (with
$J_{w,s} := D_w f_{\theta_{\mathrm{narrow}}}(x_s)$ and
$H_{z,s} := \nabla_f^2 \ell_{\mathrm{CE}}(f(x_s), y_s) \succeq 0$), and let
$H_W^{\mathrm{GN}}(\theta(a)) \in \mathbb{R}^{(k d_{\mathrm{in}}) \times (k d_{\mathrm{in}})}$
be its stacked $k$-copy counterpart. Then for every $a \in \mathcal{A}_k$:
\begin{gather}
\sum_{j=1}^k \|v_j\|_2^2 \;=\; \tau_k(a)\,\|v\|_2^2, \qquad
\|\nabla_{(V,W)} L_B(\theta(a))\|_2^2 \;=\; k\|g_v\|_2^2 + \tau_k(a)\|g_w\|_2^2, \\
H_W^{\mathrm{GN}}(\theta(a)) \;=\; (a a^\top) \otimes H_w^{\mathrm{GN}}, \qquad
\lambda_{\max}\bigl(H_W^{\mathrm{GN}}(\theta(a))\bigr) \;=\; \tau_k(a)\,\lambda_{\max}(H_w^{\mathrm{GN}}).
\end{gather}
\end{lemma}

(The analogous $\tau_k(a)$ scaling of the Cross-Hessian Frobenius norm and the
cubic $\eta^4 \tau_k(a)^3$ amplification of two-step discrete holonomy are
developed in Sections~\ref{sec:ch2}--\ref{sec:ch3} and~\ref{sec:ch5}.)

\paragraph{Finite-step compactification of unbounded rescaling fibers.}
In particular, sending $\tau_k(a) = \|a\|_2^2 \to \infty$ along $\mathcal{A}_k$
preserves $f_{\theta(a)}$ identically while inflating
$\lambda_{\max}(H_W^{\mathrm{GN}}) = \tau_k(a)\lambda_w \to \infty$ without
positive homogeneity, extending the curvature-inflation phenomenon of Dinh et
al.\ \cite{arXiv:1703.04933} to general activations. A finite step size
$\eta > 0$ compactifies this unbounded fiber directly.

\begin{theorem}
\label{thm:ch1-eos-compactification}
Let $\lambda_w := \lambda_{\max}(H_w^{\mathrm{GN}}) > 0$ be the narrow incoming
Gauss--Newton top eigenvalue. For any finite step size $\eta > 0$ satisfying
$\eta\lambda_w \le 2k$, the linear-stability ceiling
$\lambda_{\max}(H_W^{\mathrm{GN}}(\theta(a))) \le 2/\eta$ restricts the CC
hyperplane $\mathcal{A}_k \subset \mathbb{R}^k$ to the closed Euclidean ball
\begin{equation}
\|a - a^{\mathrm{K}}\|_2^2 \;\le\; \frac{2}{\eta\,\lambda_w} - \frac{1}{k}.
\end{equation}
\end{theorem}

\begin{figure}[t]
\centering
\includegraphics[width=0.78\textwidth]{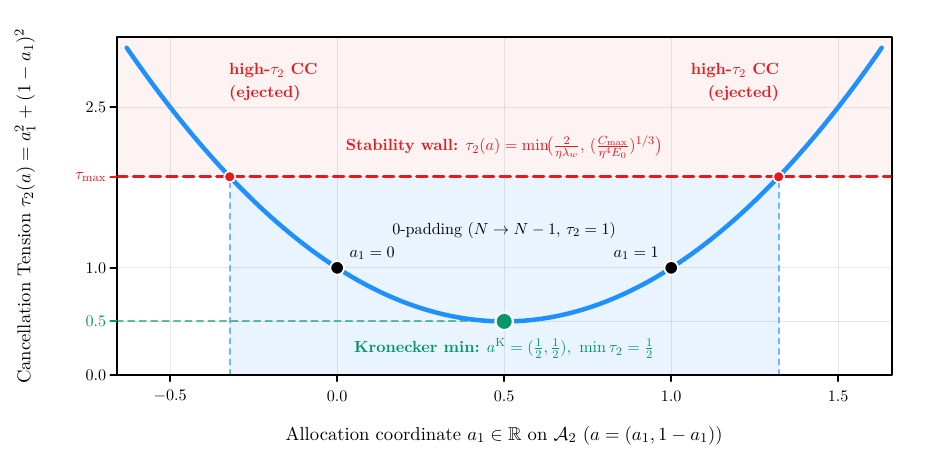}
\caption{Cancellation Tension $\tau_2(a) = a_1^2 + (1 - a_1)^2$ along the iso-functional line $\mathcal{A}_2$: finite-step stability ejects high-$\tau_2$ cancellation copies onto a compact ball around the Kronecker minimum $a^{\mathrm{K}} = (\tfrac{1}{2}, \tfrac{1}{2})$ (Theorems~\ref{thm:ch1-eos-compactification} and~\ref{thm:ch1-deriving-k}, Lean Table~\ref{tab:lean-correspondence}; verified in Figure~\ref{fig:empirical}(a)--(b)).}
\label{fig:cc-parabola}
\end{figure}

\begin{proof}[Proof sketch]
By Lemma~\ref{lem:ch1-tau-scaling}, $\lambda_{\max}(H_W^{\mathrm{GN}}(\theta(a))) = \tau_k(a)\lambda_w$. Imposing $\tau_k(a)\lambda_w \le 2/\eta$ and substituting the orthogonal decomposition $\tau_k(a) = \frac{1}{k} + \|a - a^{\mathrm{K}}\|_2^2$ on $\mathcal{A}_k$ yields the stated Euclidean ball directly (illustrated for $k = 2$ in Figure~\ref{fig:cc-parabola}).
\end{proof}

\begin{remark}[Linear stability vs.\ mini-batch SGD and the $\eta \to 0$ limit]
\label{rem:ch1-linear-stability}
Theorem~\ref{thm:ch1-eos-compactification} does not rely on proving global
Edge-of-Stability hovering for arbitrary non-convex networks; it uses only the
linear-stability ceiling $\lambda_{\max}(H^{\mathrm{GN}}) \le 2/\eta$ near
stationary regimes. In the small-step limit $\eta \to 0$, the stable radius
$2/(\eta\lambda_w) - 1/k$ diverges---reflecting the fact that continuous
gradient flow ($\eta \to 0$) cannot pinch the unbounded redundancy fiber,
whereas finite $\eta > 0$ does. Conversely, in practical mini-batch SGD, both the alignment-free trace and
gradient-noise floor in Proposition~\ref{prop:ch1-generic-tubular} and the
mini-batch discrete-holonomy curl of Section~\ref{sec:ch3} ($\eta^4 \tau_k^3 E_0$)
act \emph{below} the $2/\eta$ Edge-of-Stability ceiling (the sub-EoS regime),
tightening the pinch on high-$\tau_k$ copies even before deterministic EoS
hovering is reached.
\end{remark}

\paragraph{Gaussian initialization and alignment-free lower bounds.}
A natural objection is that the affine Cancellation-Copy hyperplane
$\mathcal{A}_k$ assumes aligned incoming weights ($w_1 = \dots = w_k$), whereas
standard neural networks start from independent isotropic Gaussian weights that
are nearly mutually orthogonal ($\cos(w_j, w_\ell) \approx 0$). The following
proposition establishes that Cancellation Tension $\tau_k(V)$ constrains
unaligned parameters immediately at $t = 0$ and recovers full strength once
coherent training pulls incoming weights into a tubular neighborhood.

\begin{proposition}
\label{prop:ch1-generic-tubular}
Consider $k$ hidden units $(v_1, w_1), \dots, (v_k, w_k)$ with
$v_{\mathrm{sum}} := \sum_{j=1}^k v_j \neq 0$ and arbitrary incoming weights
$w_j$. If each diagonal Gauss--Newton block satisfies a Rayleigh lower bound
$\|v_j\|_2^2 c_{\min}$ ($c_{\min} > 0$), then
\begin{equation}
\lambda_{\max}(H_W^{\mathrm{GN}}) \;\ge\;
\frac{\tau_k(V)}{k}\,\|v_{\mathrm{sum}}\|_2^2\,c_{\min}.
\end{equation}
Moreover, if $|\sigma'(w_j^\top x_s) - \sigma'_\star| \le \varepsilon_s \le \varepsilon_{\max}$
around a constant scalar $\sigma'_\star > 0$ ($2\varepsilon_{\max} \le \sigma'_\star$) on inputs
$\|x_s\|_2 \le 1$ with logit-Hessian curvature
$h_{\min} := \min_{s \in S} (v^\top H_{z,s} v / \|v\|_2^2) > 0$ and restricted minimum positive eigenvalue $\lambda_{\min}^+(X_S X_S^\top / |S|) := \min_{\|u\|_2=1,\, u \in \mathrm{span}(X_S)} u^\top (X_S X_S^\top / |S|) u > 0$ on $\mathrm{span}(X_S)$ (avoiding the trivial zero minimum eigenvalue whenever $|S| < d_{\mathrm{in}}$), the factor $1/k$ tightens on
rank-$1$ readouts $v_j = a_j v$ to
$h_{\min}\bigl((\sigma'_\star)^2 - 2\sigma'_\star\varepsilon_{\max}\bigr)\lambda_{\min}^+(X_S X_S^\top / |S|)\,\tau_k(a)\|v\|_2^2$
(recovering factor~$1$ as $\varepsilon_{\max} \to 0$), and to
$\tfrac{1}{r}\tau_k(V)\|v_{\mathrm{sum}}\|_2^2 \bigl(h_{\min}^{(q_\star)}(\sigma'_\star)^2\lambda_{\min}^+(X_S X_S^\top / |S|) - 2\sqrt{r}\,h_{\max}\sigma'_\star\varepsilon_{\max}\bigr)$
on rank-$r$ readouts obeying $\sum_{j=1}^k \|v_j\|_2^2 \le r \sigma_1(V)^2$
(where $h_{\min}^{(q_\star)} := \min_{s \in S} q_\star^\top H_{z,s} q_\star$ along the top singular readout direction $q_\star$ and $h_{\max} := \max_{s \in S} \lambda_{\max}(H_{z,s})$).
\end{proposition}

Thus $\lambda_{\max}(H_W^{\mathrm{GN}}) \le 2/\eta$ rejects
$\tau_k(V) > 2k / (\eta\|v_{\mathrm{sum}}\|_2^2 c_{\min})$ without assuming
$w_i = w_j$. Directly from the definition of $\tau_k(V)$, any per-unit trace or
noise floor $t_j \ge t_{\min} > 0$ also obeys
$\sum_{j=1}^k \|v_j\|_2^2 t_j \ge \tau_k(V)\|v_{\mathrm{sum}}\|_2^2 t_{\min}$
with no $1/k$ dilution, so a finite noise budget $B_{\mathrm{noise}}$ caps
$\tau_k(V)$ even at $t = 0$.

\paragraph{Two-phase small-initialization alignment and warm-up pinch.}
At $t = 0$ under small initialization $\|\theta_0\| = r_0 \ll 1$ (with $L$ hidden layers and $L + 1$ weight matrices, differentiating $f_\theta(x) = O(r_0^{L+1})$ drops one power of $r_0$ to $\|J_w(0)\|, \|g_w(0)\| = O(r_0^L)$), incoming Jacobian curvature $\lambda_w(0) = O(r_0^{2L})$ and base holonomy $E_0(0) = O(r_0^{6L})$ are tiny, so the pinch radius $\Delta_\tau$ is unpinched at $t = 0$. Instead, a two-phase small-initialization warm-up mechanism resolves entry from arbitrary or orthogonal small initialization~\textup{(A3)} in two consecutive phases:

\emph{Phase~0 ($0 \le t \le T_{\mathrm{warm}}$: Radial norm growth and cone alignment).} While remaining sub-EoS ($r_t \le r_{\mathrm{EoS}}$, $S_t \le 2/\eta$), finite-step SGD amplifies unit norms along a shared coherent drift $b_{\mathrm{coh}}$ ($\tanh$ universal small-init linearization $|\tanh'(z) - 1| \le z^2$ into signed hemispheres $\mathcal{B}_\pm$; $\mathrm{ReLU}$ $0$-homogeneous projective gate invariance outside the $\gamma$-slab on active positive-drift cones). Pairwise unit cosines contract as
\[
\cos\bigl(w_j^{(t)}, w_\ell^{(t)}\bigr)
\;\ge\; \sqrt{1 - (\gamma_j^{(t)})^2}\sqrt{1 - (\gamma_\ell^{(t)})^2} - \gamma_j^{(t)}\gamma_\ell^{(t)}
\;\ge\; 1 - 2\max\bigl(\gamma_j^{(t)}, \gamma_\ell^{(t)}\bigr)^2,
\]
with noise-plus-remainder-to-signal ratio $\gamma_j^{(t)} \le (\|w_j(0)\| + \eta\|\sum_{\tau<t}\xi_j(\tau)\| + \eta t\,\bar{\delta}) / (\eta(\sum_{\tau<t}a_j(\tau))\|b_{\mathrm{coh}}\|) = O((\eta t)^{-1} + (t m \lambda_{\mathrm{in}})^{-1/2}) + O(\bar{\delta}/\|b_{\mathrm{coh}}\|)$ (where $\bar{\delta}$ bounds the per-step linearization remainder, satisfying $\bar{\delta}/\|b_{\mathrm{coh}}\| \ll 1$ within the small-radius Phase-0 cone when coherent signal dominates linearization remainder, and $w_j \approx w_\ell$ holds projectively even when $\|w_j\| \neq \|w_\ell\|$).

\emph{Phase~1 ($T_{\mathrm{warm}} \le t < T_0$: Pre-saturation $\tau_k$ pinch activation).} Once units reach radial norm $r_{\mathrm{act}}$ inside the $\gamma_{\mathrm{target}}$-cone prior to logit saturation ($|\gamma_s| \le \gamma_{\mathrm{warm}}$), the pre-saturation CE Fisher lower bound $p(1-p) \ge e^{-\gamma_{\mathrm{warm}}}(1+e^{-\gamma_{\mathrm{warm}}})^{-2} > 0$ activates dynamic EoS and holonomy $\tau_k$ pinching, closing the $1/k$ tubular gap before stage-$0$ saturation. Conversely, under random labels (Section~\ref{sec:ch4}), $b_{\mathrm{coh}} = 0$ identically and no Phase-0 alignment occurs.

\paragraph{Deriving Kronecker expansion from Cancellation Tension.}
Instead of postulating Kronecker expansion a priori, we now derive it directly
from the unrestricted CC hyperplane $\mathcal{A}_k$ and Cancellation Tension
$\tau_k(a)$: under plain finite-step CE-SGD (no weight decay, both $\tanh$ and
ReLU), variational minimization and dynamical invariance select the exact same
unique point $a^{\mathrm{K}} = \frac{1}{k}\mathbf{1}_k$ inside $\mathcal{F}(f)$.

\begin{theorem}
\label{thm:ch1-deriving-k}
Fix $k \in \mathbb{N}_{\ge 2}$ and assume $\eta > 0$, $v \neq 0$,
$g_w \neq 0$, per-example narrow Cross-Hessian $M_w(x) := D_x g_w(x) \neq 0$
(Section~\ref{sec:ch2}), and $\lambda_w := \lambda_{\max}(H_w^{\mathrm{GN}}) > 0$.
For any allocation vector $a \in \mathcal{A}_k$, the following five conditions
are equivalent:
\begin{enumerate}
\item[(i)] $\tau_k(a) = 1/k$ (unique minimum of Cancellation Tension on $\mathcal{A}_k$);
\item[(ii)] $w_j^{(1)} = w_\ell^{(1)}$ for all $j, \ell$ under 1-step plain SGD;
\item[(iii)] $a$ is the unique survivor of the stability ball in the pinch limit
$\frac{2}{\eta\lambda_w} \searrow \frac{1}{k}$;
\item[(iv)] $a$ minimizes $\|V\|_F^2$, incoming gradient energy $\|g_W\|_2^2$, incoming Cross-Hessian energy $\|M_W\|_F^2$, and incoming linearized Gauss--Newton curl energy on $\mathcal{A}_k$;
\item[(v)] $a = a^{\mathrm{K}} = \frac{1}{k}\mathbf{1}_k$ (exact Kronecker expansion).
\end{enumerate}
\end{theorem}

Beyond single-stage fibers, multi-stage compositions and preconditioned updates
admit a direct characterization (independent of the plain-SGD theorems in
Section~\ref{sec:ch5}).

\begin{proposition}
\label{prop:ch1-multistage-kfac}
Across $\ge 2$-stage compositions, uniform compatible Kronecker divisor chains ($n_i \mid m_i \mid q_i$) preserve exact all-step trajectory conjugacy under plain isotropic SGD, whereas unbalanced non-uniform allocations (such as $1 \to 2 \to 3$) exit the uniform subspace strictly on step~$1$. Moreover, on a $k$-copy Kronecker-lifted two-layer block $(V, W)$ at $a^{\mathrm{K}} = \frac{1}{k}\mathbf{1}_k$, the block covariances factorize as $G_W^{(k)} = (a^{\mathrm{K}}(a^{\mathrm{K}})^\top)\otimes G_\delta$ and $A_V^{(k)} = J_k \otimes A_h$, so both exact Moore--Penrose K-FAC and stage-covariantly damped K-FAC ($\gamma_G^{(k)} = \gamma_G/k$, $\gamma_A^{(k)} = k\gamma_A$) preserve unit synchronization and represented functions across all steps, whereas non-uniform allocations or unscaled isotropic damping ($\gamma > 0$, $k \ge 2$) break synchronization or functional equivalence on step~$1$.
\end{proposition}

Under $k$-fold $(1, 1/k)$ Kronecker expansion ($a^{\mathrm{K}} = \frac{1}{k}\mathbf{1}_k$), $a^{\mathrm{K}}(a^{\mathrm{K}})^\top$ has nonzero eigenvalue $1/k$ while $J_k := \mathbf{1}_k \mathbf{1}_k^\top$ has nonzero eigenvalue $k$, giving opposite $1/k$ versus $k$ scaling on $G_W^{(k)}$ and $A_V^{(k)}$; stage-covariant damping matches this scaling so all-$t$ invariance holds for both $\mathrm{ReLU}$ and $\tanh$, whereas equipping unbalanced splits with the fibre-rescaled metric restores step-wise conjugacy across non-divisible allocations.

\paragraph{Summary of fiber dynamics and readout contraction.}
Together, the results of this subsection explain
how plain finite-step CE-SGD navigates $\mathcal{F}(f)$ without weight decay.
High-tension cancellation copies ($\tau_k(a) \gg 1$) violate the stability
ceiling $\tau_k(a)\lambda_w \le 2/\eta$
(Theorem~\ref{thm:ch1-eos-compactification}) and are expelled toward the compact
ball centered at $a^{\mathrm{K}}$. Inside this ball, readout growth
contracts relative asymmetry directly: on the $k = 2$ CC line
$a = (a_1, 1 - a_1)$ with scalar readout $v \neq 0$ and narrow gradient
$g_{v,1}$, step~1 conserves $v_1^{(1)} - v_2^{(1)} = (2a_1 - 1)v$ while updating
$v_1^{(1)} + v_2^{(1)} = v - 2\eta g_{v,1}$, giving
\begin{equation}
2a_1^{(1)} - 1 \;:=\; \frac{v_1^{(1)} - v_2^{(1)}}{v_1^{(1)} + v_2^{(1)}}
\;=\; \frac{2a_1 - 1}{1 - 2\eta (g_{v,1}/v)},
\end{equation}
which contracts strictly toward $a_1 = 1/2$ whenever $v \cdot g_{v,1} < 0$.
Prime or non-divisible widths embed Kronecker backbones via rank-drop
zero-padding $(0, 0)$ and partial-unit strata $F_\pi$. Conversely, when the
coarse stratum $M_0$ cannot realize the target
(Proposition~\ref{prop:ch1-stage-separation}), slight off-K asymmetry splits
incoming weights on step~1 ($\Delta w^{(1)} = -\eta(2a_1 - 1) g_{w,1}$) and
seeds feature specialization (with orthogonal $u_j \perp v$ seeding multi-class
splits).

While this section establishes invariance, band decomposition, and
compactification on $\mathcal{F}(f)$, explaining how randomly initialized SGD
aligns incoming weights into low-dimensional strata requires coupling parameter
curvature to data-space geometry via the \emph{Cross-Hessian}
$M = D_x \nabla_\theta \ell_{\mathrm{CE}}$ (Section~\ref{sec:ch2}).

\subsection{Bridge I: Cross-Hessian Coupling}
\label{sec:ch2}

The Cross-Hessian $M = \nabla_x \nabla_\theta \ell(\theta, x)$ links input shifts
$\delta x$ to parameter-gradient shifts $\delta g_\theta = M\,\delta x$ via two
algebraic properties. First, on a singular symmetry valley $F_\pi$ where
parameter curvature $G_\theta$ loses rank, joint stability forces the range
inclusion $\mathrm{ran}(M) \subseteq \mathrm{ran}(G_\theta)$
(Theorem~\ref{thm:ch2-schur}). Second, in the Gauss--Newton factorization
$H_\theta \approx A_\theta^\top A_\theta$ and $M_{\mathrm{GN}} = A_\theta^\top A_x$,
sharing the left factor $A_\theta^\top$ aligns the leading left singular vector
$u_1(M)$ with the Edge-of-Stability eigenvector $v_1(H_\theta)$, while leaving
$\sigma_1(M)$ free to grow via input sensitivity $J_x$ even after
$\lambda_{\max}(H_\theta)$ pins at $2/\eta$ (Proposition~\ref{prop:ch2-gn-bound}).

\paragraph{Why parameter curvature $H_\theta$ alone is not enough.}
\label{sec:ch2-why-m}

Optimization theory for deep learning has focused largely on the parameter
Hessian $H_\theta = \nabla_\theta^2 \ell(\theta, x)$ and the Fisher information
matrix \cite{arXiv:1503.05671,arXiv:1806.01316,arXiv:1703.04933}. The Hessian
$H_\theta$ measures how a weight perturbation $\delta\theta$ alters the
parameter gradient, setting the maximum stable step size (the Edge of
Stability) \cite{arXiv:2103.00065}.

However, $H_\theta$ is closed entirely within parameter space $\Theta$. During
actual training, a network faces a different question: when the input shifts
from $x$ to $x + \delta x$, how much does the parameter gradient $g_\theta$
change? If distinct data points induce aligned gradients, fitting progresses
rapidly; if their gradients point in conflicting directions, they cancel.

The linear operator mapping an input shift $\delta x$ directly to a
parameter-gradient shift $\delta g_\theta$ is the per-example \emph{Cross-Hessian}
$M(x, \theta) := \nabla_x \nabla_\theta \ell(\theta; x, y) \in \mathbb{R}^{P \times d_{\mathrm{in}}}$ ($\delta g_\theta = M\,\delta x$; distinct from the batch-averaged matrix $M_B := |B|^{-1}\sum_{s \in B} M(x_s, \theta)$ and the sample-stacked per-example matrix $V_{\mathrm{mem}} \in \mathbb{R}^{P \times n}$ of Proposition~\ref{prop:5-1-mem-jump}).
Whereas $H_\theta$ governs optimization stability within $\Theta$ (constraining
$\lambda_{\max}(H_\theta) \le 2/\eta$ while remaining blind to input shifts
$\delta x$), $M$ serves as the coupling interface between data geometry and
parameter updates.

\paragraph{Coupling $H_\theta$ and $M$ on singular valleys.}
\label{sec:ch2-theory}

Treating data space and parameter space jointly produces a symmetric block matrix built from parameter curvature $G_\theta$, input curvature $G_x$,
and the off-diagonal coupling block $M$. In particular, the joint Gauss--Newton
Gram matrix
$\begin{psmallmatrix} A_\theta^\top \\ A_x^\top \end{psmallmatrix}
\begin{psmallmatrix} A_\theta & A_x \end{psmallmatrix}
= \begin{psmallmatrix} G_\theta^{\mathrm{GN}} & M_{\mathrm{GN}} \\ M_{\mathrm{GN}}^\top & G_x^{\mathrm{GN}} \end{psmallmatrix}$
(with $A_\theta = H_z^{1/2} J_\theta$ and $A_x = H_z^{1/2} J_x$) is
automatically positive semidefinite at every point of training, even though $x$
is not optimized. For the full second-derivative Hessian $\begin{psmallmatrix} H_\theta & M \\ M^\top & H_x \end{psmallmatrix}$, joint positive semidefiniteness is not automatic at parameter-only minima (where only $H_\theta \succeq 0$ holds); rather, Theorem~\ref{thm:ch2-schur} records the exact algebraic generalized Schur-complement criterion of Albert \cite{doi:10.1137/0117041} for any symmetric block matrix with $G_\theta \succeq 0$. On a smooth regular
statistical manifold, one can invert $G_\theta$ to write the standard Schur
complement. As established in Section~\ref{sec:ch1}, however, on a neural
network's multistage symmetry valley $F_\pi$, unit-copy degeneracy causes
$G_\theta$ to lose rank so that $G_\theta^{-1}$ does not exist
\cite{fukumizu-amari-2000,arXiv:1906.04868,arXiv:2105.12221}.

\begin{theorem}[Generalized Schur Complement on Singular Valleys; cf.\ Albert \cite{doi:10.1137/0117041}]
\label{thm:ch2-schur}
On a symmetry valley where the positive semidefinite parameter curvature
$G_\theta \succeq 0$ has a nontrivial kernel, the joint block matrix
$\begin{pmatrix} G_\theta & M \\ M^\top & G_x \end{pmatrix}$ is positive
semidefinite if and only if both of the following conditions hold
simultaneously:
\begin{equation}
\mathrm{ran}(M) \subseteq \mathrm{ran}(G_\theta), \qquad
G_x - M^\top G_\theta^+ M \succeq 0,
\end{equation}
where $G_\theta^+$ denotes the spectral Moore--Penrose pseudoinverse. Conversely,
whenever the range inclusion $\mathrm{ran}(M) \subseteq \mathrm{ran}(G_\theta)$
fails (kernel leakage), the joint block matrix necessarily acquires a strictly
negative eigenvalue regardless of how large $G_x$ is.
\end{theorem}

\begin{remark}[Preview: Poincar\'e--Cross-Hessian bridge to Section~\ref{sec:ch4}]
\label{rem:ch2-poincare-preview}
The range inclusion $\mathrm{ran}(M) \subseteq \mathrm{ran}(G_\theta)$ is the
necessary condition for data-space coherence to transfer faithfully into
parameter-gradient alignment. In Section~\ref{sec:ch4} (Theorem~\ref{thm:4-1}),
we prove the canonical Poincar\'e--Cross-Hessian inequality
$\mathrm{Var}_{p_c}(g_\theta) \le \lambda_1(\mathcal{M}_c)^{-1}\,
\mathbb{E}_{p_c}[\|M(x, \theta)\|_F^2]$, which---combined with mini-batch
averaging ($m^{-1/2}$)---yields double suppression of fine-scale noise gradients
globally for smooth $\tanh$ and on fixed-gate interiors for ReLU. Keeping the
formal statement in Section~\ref{sec:ch4} avoids duplicating it here.
\end{remark}

\begin{figure}[t]
\centering
\includegraphics[width=0.98\textwidth]{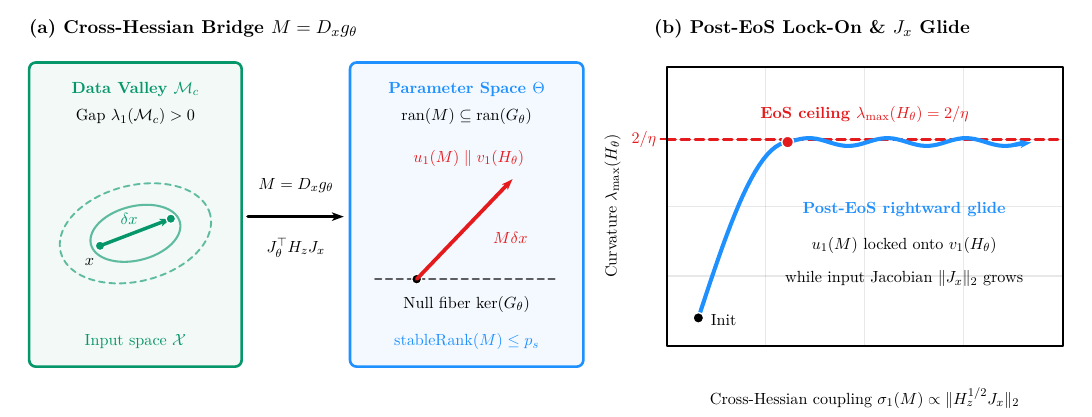}
\caption{Cross-Hessian bridge $M = D_x g_\theta$ (Theorem~\ref{thm:ch2-schur}, Proposition~\ref{prop:ch2-gn-bound}, Lean Table~\ref{tab:lean-correspondence}; verified in Figures~\ref{fig:empirical}(c)--(d) and~\ref{fig:exp-bridge-deep}(a)). \textbf{(a)}~$M$ maps valley displacements $\delta x$ into $\mathrm{ran}(G_\theta) \perp \ker(G_\theta)$ ($\mathrm{stableRank}(M) \le p_s$). \textbf{(b)}~At the $2/\eta$ ceiling, $u_1(M) \parallel v_1(H_\theta)$ while $\sigma_1(M)$ grows via $\|J_x\|_2$.}
\label{fig:bridge-cross-hessian}
\end{figure}

\paragraph{Gauss--Newton factorization and $J_x$-driven coupling growth.}
\label{sec:ch2-mechanism}

Under the Edge of Stability \cite{arXiv:2103.00065}, finite-step training
drives the top parameter Hessian eigenvalue $\lambda_{\max}(H_\theta)$ up to
the stability threshold $2/\eta$, where it saturates and oscillates
\cite{arXiv:2209.15594,arXiv:2410.24206,arXiv:2106.06530,arXiv:2506.06194}.
A central theoretical question is how the leading Cross-Hessian singular value
$\sigma_1(M)$ can continue to grow even when $\lambda_{\max}(H_\theta)$ pins at
$2/\eta$ and the leading left singular vector $u_1(M)$ remains aligned with
$v_1(H_\theta)$ rather than rotating into flat bulk directions.

The Gauss--Newton decomposition of the logits $z = f_\theta(x)$ resolves this
tension in two lines (schematically illustrated in Figure~\ref{fig:bridge-cross-hessian}) \cite{arXiv:1503.05671,arXiv:2008.08186}. Letting
$H_z = \nabla_z^2 \ell$ be the output Hessian, $J_\theta = \nabla_\theta f_\theta$
the parameter Jacobian, and $J_x = \nabla_x f_\theta$ the input Jacobian,
\begin{equation}
H_\theta \;=\; G_\theta^{\mathrm{GN}} + R_{\theta\theta} \;=\; J_\theta^\top H_z\, J_\theta + R_{\theta\theta}, \qquad
M \;=\; J_\theta^\top H_z\, J_x + R_{\theta x},
\end{equation}
where $R_{\theta\theta} := (\nabla_z \ell)^\top \nabla_\theta^2 f_\theta$ and $R_{\theta x} := (\nabla_z \ell)^\top \nabla_x \nabla_\theta f_\theta$ are
the second-order logit-Hessian residuals. Because $G_\theta^{\mathrm{GN}}$ and $M_{\mathrm{GN}}$ share the exact same left
factor $A_\theta^\top = J_\theta^\top H_z^{1/2}$, principal-direction lock-on
between $u_1(M)$ and $v_1(H_\theta)$ is algebraically natural, while the right
factor of $M$ carries the input Jacobian $J_x = \nabla_x f_\theta$, which is
not directly capped by $2/\eta$.

\begin{proposition}
\label{prop:ch2-gn-bound}
Setting $A_\theta = H_z^{1/2} J_\theta$ and $A_x = H_z^{1/2} J_x$ with $G_\theta^{\mathrm{GN}} = A_\theta^\top A_\theta$ and $M_{\mathrm{GN}} = A_\theta^\top A_x$, the leading singular value satisfies the exact bounds
\begin{equation}
\sigma_1(M_{\mathrm{GN}}) \;\le\; \|A_\theta\|_2\,\|A_x\|_2 \;=\;
\sqrt{\lambda_{\max}(G_\theta^{\mathrm{GN}})}\,\|H_z^{1/2} J_x\|_2,
\end{equation}
and hence $\sigma_1(M) \le \sqrt{\lambda_{\max}(H_\theta) + \|R_{\theta\theta}\|_2}\,\|H_z^{1/2} J_x\|_2 + \|R_{\theta x}\|_2$ (for multiclass softmax CE, $\|H_z^{1/2}\|_2 \le 1/\sqrt{2}$).
Consequently, if $\lambda_{\max}(H_\theta)$ remains bounded by $2/\eta + C_{\mathrm{ov}}$ on
the EoS rail with bounded $\|R_{\theta\theta}\|_2$ while $u_1(M)$ stays locked onto $v_1(H_\theta)$ and $\sigma_1(M)$
keeps increasing, then input-space decision-boundary sensitivity (the input
Jacobian $J_x = \nabla_x f_\theta$) or the second-order residual $R_{\theta x}$
must be growing.
\end{proposition}

This mechanism connects directly to the memorization transition analyzed in
Section~\ref{sec:ch5}: when a network fits individual noisy labels while
parameter curvature $H_\theta$ cannot exceed the $2/\eta$ ceiling, the network
bends its input-space decision boundary locally, driving up $J_x$ and hence
$\sigma_1(M)$.

\begin{remark}[Cancellation Tension scaling and effective capacity via $\mathrm{stableRank}(M)$]
\label{rem:ch2-tau-stablerank}
Along the $k$-way Cancellation-Copy hyperplane $\mathcal{A}_k$ of
Section~\ref{sec:ch1-cc-expansion}, differentiating $g_W(\theta(a)) = a \otimes g_w$
with respect to $x$ gives $M_W(\theta(a)) = a \otimes M_w$, so incoming
Cross-Hessian energy scales directly with Cancellation Tension:
$\|M_W(\theta(a))\|_F^2 = \|a\|_2^2 \|M_w\|_F^2 = \tau_k(a)\|M_w\|_F^2$. Off the
exact symmetry stratum, we measure width-independent effective model capacity in
Section~\ref{sec:ch5} via $\mathrm{stableRank}(M) := \|M\|_F^2 / \|M\|_{\mathrm{op}}^2$
(Theorem~\ref{thm:5-1}): small excess tension $\tau_k(a) - 1/k$ suppresses
transverse leakage $M_\perp$ and caps $\mathrm{stableRank}(M)$ near the
low-stage dimension $p_s$, whereas noisy-label memorization inflates $J_x$ across private sample
directions so the sample-indexed per-example gradient / Cross-Hessian
column matrix $V_{\mathrm{mem}} \in \mathbb{R}^{P \times n}$ ($P \ge n$,
Proposition~\ref{prop:5-1-mem-jump}) reaches $\mathrm{stableRank}(V_{\mathrm{mem}}) = \Omega(n)$.
\end{remark}

\begin{remark}[Theoretical scope]
\label{rem:ch2-nulls}
In infinite-width NTK or gradient-flow limits \cite{arXiv:1806.07572} and in
squared-loss models, Cross-Entropy margin saturation and post-EoS nonlinear
coupling vanish; the coupling mechanism analyzed here emerges specifically
under finite-step CE-SGD
\cite{arXiv:1710.10345,arXiv:1906.05890,arXiv:2002.10657,arXiv:2106.15933}.
\end{remark}

Having established how the coupling operator $M$ locks onto $v_1(H_\theta)$
while growing via input sensitivity $J_x$ along the EoS ceiling, we turn next to the non-conservative order non-commutativity generated
when finite-step SGD acts sequentially on distinct mini-batches $(B_1, B_2)$.

\subsection{Bridge II: Discrete Holonomy}
\label{sec:ch3}

In the continuous-time gradient-flow limit ($\eta \to 0$), mini-batch ordering
averages out and vanishes. Under ordinary finite-step cross-entropy SGD
($\eta > 0$), however, applying batch $B_1$ followed by $B_2$ reaches a
different parameter vector $\theta_{12} \neq \theta_{21}$ than the reverse
order. This section characterizes the exact algebraic and geometric structure
governing this order non-commutativity (\emph{discrete holonomy}), establishes
the local Jacobian Helmholtz-type decomposition of finite-step SGD, and characterizes the
three-way commutativity dichotomy and weight-decay separation.

Separating \emph{mechanism} (EoS versus discrete holonomy) from \emph{batch
regime} (full-batch GD versus mini-batch SGD) clarifies the exact role of
discrete holonomy (Table~\ref{tab:mechanism-vs-batch}). Because the one-step
curvature ceiling $\lambda_{\max} \le 2/\eta$ ($\tau_k \le O(\eta^{-1})$) acts
in both full-batch GD ($B_1 = B_2$) and mini-batch SGD ($B_1 \neq B_2$), a
minimal version of coherent fitting already closes under full-batch GD once
trajectories reach $2/\eta$. By contrast, discrete holonomy $[T_{B_1}, T_{B_2}]$
vanishes identically in full-batch GD ($[T, T] \equiv 0$) and activates
exclusively in mini-batch SGD ($\tau_k - \frac{1}{k} \le O(\eta^{-4/3})$ at fixed commutator budget $C_{\max}$, or $O(\eta^{-2/3})$ when $C_{\max} \propto \eta^2$), closing two gaps
essential to practical training: \textup{(i)}~\emph{sub-EoS compression}
---practical mini-batch runs frequently operate below $2/\eta$
($\lambda_{\max} < 2/\eta$), where EoS alone gives no $\tau_k$ pinch until
$2/\eta$ is hit, whereas mini-batch curl $E_0 > 0$ compresses $\tau_k$
immediately; and \textup{(ii)}~\emph{stratum stability under batch
fluctuations without SDEs}---rather than destabilizing symmetric strata
$F_{\pi_s}$, per-batch Gauss--Newton / Fisher non-commutativity
$[H_{B_2}, H_{B_1}]$ penalizes high tension via $\eta^4 \tau_k^3$ while
cancelling as $\lambda_{\mathrm{in}}^{-1}$ within $\mathcal{L}_U$ data valleys
($C_{\mathrm{intra}} \ll C_{\mathrm{inter}} = O(1)$, Section~\ref{sec:ch4}).

\begin{table}[t]
\centering
\footnotesize
\setlength{\tabcolsep}{3.5pt}
\renewcommand{\arraystretch}{1.18}
\caption{Separating mechanism (EoS vs.\ discrete holonomy) from batch regime (full-batch vs.\ mini-batch) across the non-catapult window $0 < \eta < \eta_{\mathrm{cat}}$.}
\label{tab:mechanism-vs-batch}
\begin{tabular}{@{}>{\raggedright\arraybackslash}p{0.24\textwidth}>{\raggedright\arraybackslash}p{0.18\textwidth}>{\raggedright\arraybackslash}p{0.24\textwidth}>{\raggedright\arraybackslash}p{0.26\textwidth}@{}}
\toprule
Mechanism ($0 < \eta < \eta_{\mathrm{cat}}$) & Full-Batch ($B_1 = B_2$) & Mini-Batch ($B_1 \neq B_2$) & Role in Coherent Fitting \\
\midrule
\textbf{Edge of Stability} ($\lambda_{\max} \le 2/\eta$) & Active: $\tau_k \le O(\eta^{-1})$ & Active: $\tau_k \le O(\eta^{-1})$ & Minimal closure at $2/\eta$; leaves sub-EoS unconstrained \\
\addlinespace[3pt]
\textbf{Discrete Holonomy} ($[T_{B_1}, T_{B_2}]$) & Identically $0$ ($[T, T] \equiv 0$) & Active: $\tau_k - \frac{1}{k} \le \bigl(\frac{4 C_{\max}}{\eta^4 E_0}\bigr)^{1/3}$ & Compresses $\tau_k$ even sub-EoS; batch curl reinforces $F_{\pi_s}$ \\
\bottomrule
\end{tabular}
\end{table}

\paragraph{Exact two-step commutator identity.}
\label{sec:ch3-exact-identity}

Classical optimization analyses of deep learning frequently pass to continuous
gradient flow $\dot{\theta} = -\nabla \mathcal{L}(\theta)$ or the
infinite-width Neural Tangent Kernel (NTK) limit \cite{arXiv:1806.07572}. Once
$\eta \to 0$ or parameter freezing is assumed, the finite-step interaction
through which an update on mini-batch $B_1$ alters the subsequent gradient on
$B_2$ disappears. Write the finite-step SGD map as
$T_B(\theta) := \theta - \eta\, g(B, \theta)$, and define the one-step gradient
displacement $\Delta g(B, \theta, \theta') := g(B, \theta) - g(B, \theta')$.
Expanding the two-step commutator
$[T_{B_1}, T_{B_2}](\theta) := T_{B_2}(T_{B_1}(\theta)) - T_{B_1}(T_{B_2}(\theta))$
cancels the current gradients $g(B_1, \theta)$ and $g(B_2, \theta)$
identically, yielding an exact identity with no small-$\eta$ expansion.

\begin{theorem}
\label{thm:ch3-exact-commutator}
For any activation $\sigma : \mathbb{R} \to \mathbb{R}$, any step size
$\eta \in \mathbb{R}$, any finite batches $B_1, B_2$, and any parameter
$\theta$, the two-step SGD commutator obeys the exact identity
\begin{equation}
T_{B_2}(T_{B_1}(\theta)) - T_{B_1}(T_{B_2}(\theta)) \;=\;
\eta\Bigl(\Delta g(B_2, \theta, T_{B_1}(\theta)) -
\Delta g(B_1, \theta, T_{B_2}(\theta))\Bigr).
\end{equation}
In particular, vanishing cross-batch gradient displacement implies exact
commutativity $T_{B_2}(T_{B_1}(\theta)) = T_{B_1}(T_{B_2}(\theta))$ for every
$\eta \in \mathbb{R}$.
\end{theorem}

Along any nested uniform compatible embeddings $U_0 \le U_1$, orthogonal
projection yields the monotone hierarchy
$\|P_{U_0}(\mathrm{comm})\|_2^2 \le \|P_{U_1}(\mathrm{comm})\|_2^2 \le \|\mathrm{comm}\|_2^2$,
and while $\theta$ remains inside a lower-stage copy family $M_k$, plain
finite-step SGD confines commutators strictly to $U_k$ with zero leakage into
$U_k^\perp$. Transverse commutator energy appears only when the trajectory
departs $M_k$. Because Theorem~\ref{thm:ch3-exact-commutator} holds for all
differentiable models, however, it is a bookkeeping identity by itself;
explaining neural network generalization requires the non-conservative curl
geometry developed next.

\paragraph{Local Jacobian Helmholtz-type decomposition of finite-step SGD and Magnus drift.}
\label{sec:ch3-fshhd}

Data ordering strongly influences finite-step training. Random reshuffling (RR)
provably outperforms with-replacement SGD
\cite{arXiv:1510.08560,arXiv:2006.05988,arXiv:2406.03696}, active permutation
selection (GraB) accelerates convergence further \cite{arXiv:2205.10733}, and
optimizer state amplifies shuffle order into a first-order noise source
\cite{arXiv:2606.29554}. Meanwhile, implicit regularization studies have
analyzed finite-step dynamics via backward error analysis (BEA) modified losses
\cite{arXiv:2101.12176,arXiv:2311.00235}, flat-minimum preference over gradient
flow \cite{arXiv:2501.09137,arXiv:2106.06530}, and Edge of Stability (EoS)
self-stabilization
\cite{arXiv:2103.00065,arXiv:2209.15594,arXiv:2412.20553}.

\begin{figure}[t]
\centering
\includegraphics[width=0.98\textwidth]{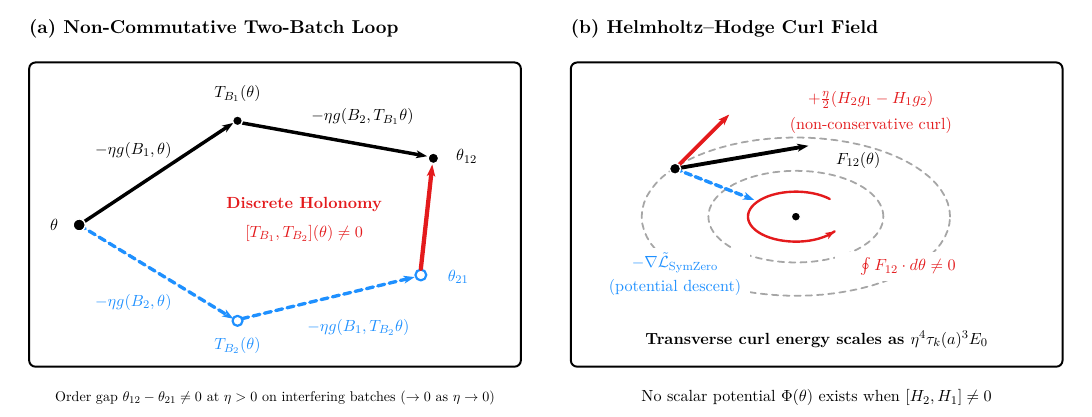}
\caption{Finite-step discrete holonomy and local Helmholtz-type curl (Theorems~\ref{thm:ch3-exact-commutator} and~\ref{thm:ch3-fshhd}, Lean Table~\ref{tab:lean-correspondence}; verified in Figures~\ref{fig:empirical-regimes}(a), \ref{fig:exp-bridge-deep}(b)--(d), and~\ref{fig:exp-extensions}(a)). \textbf{(a)}~Batch order leaves residual gap $[T_{B_1}, T_{B_2}](\theta) \neq 0$ for $\eta > 0$. \textbf{(b)}~$F_{12}$ splits into potential descent $-\nabla\tilde{\mathcal{L}}_{\mathrm{SymZero}}$ and curl $\frac{\eta}{2}(H_2 g_1 - H_1 g_2)$.}
\label{fig:bridge-holonomy}
\end{figure}

Crucially, alternating two or more mini-batches under finite-step SGD cannot be
represented as gradient descent on any scalar modified potential $\Phi(\theta)$.
Whereas Theorem~\ref{thm:ch3-exact-commutator} holds exactly for arbitrary $\eta$
and non-smooth activations (including $\mathrm{ReLU}$) without small-$\eta$
truncation, for $C^3$ batch losses we may also inspect the second-order
Backward Error Analysis (BEA) modified vector field $F_{12}(\theta)$ of
$T_{B_2} \circ T_{B_1}$ (satisfying
$T_{B_2}(T_{B_1}(\theta)) = \exp(\eta F_{12})(\theta) + O(\eta^3)$). Splitting
$F_{12}$ into its gradient-potential component $-\nabla\tilde{\mathcal{L}}_{\mathrm{SymZero}}$
and Lie-bracket curl component $\frac{\eta}{2}(H_2 g_1 - H_1 g_2)$ induces an
exact \emph{local Jacobian symmetric--antisymmetric (Helmholtz-type)
decomposition} of $DF_{12}$ (schematically illustrated in
Figure~\ref{fig:bridge-holonomy}).

\begin{theorem}
\label{thm:ch3-fshhd}
For arbitrary $C^3$ batch losses $\mathcal{L}_i := L_{B_i}$ ($i \in \{1, 2\}$) and $\eta > 0$,
the second-order BEA modified vector field $F_{12}(\theta)$ of
$T_{B_2} \circ T_{B_1}$ decomposes as
\begin{align}
F_{12}(\theta) &\;=\; -\nabla \tilde{\mathcal{L}}_{\mathrm{SymZero}}(\theta) \;+\; \frac{\eta}{2}\bigl(H_2 g_1 - H_1 g_2\bigr), \\
\tilde{\mathcal{L}}_{\mathrm{SymZero}} &\;:=\; \mathcal{L}_1 + \mathcal{L}_2 + \frac{\eta}{4}\!\left(\|g_1\|_2^2 + \|g_2\|_2^2\right).
\end{align}
All third-order derivatives cancel identically in the antisymmetric part of the
Jacobian $DF_{12}$ by Schwarz symmetry, yielding a \emph{local Jacobian
symmetric--antisymmetric (Helmholtz-type) decomposition}---exact and
Frobenius-orthogonal on $DF_{12}$, with skew-symmetric Lie-bracket curl part
$\frac{1}{2}(DF_{12} - DF_{12}^\top) = \frac{\eta}{2}[H_2, H_1]$ (which
reduces to an exact divergence-free Helmholtz--Hodge split on locally quadratic
objectives, whereas on general $C^3$ losses $\nabla_\theta \cdot (H_2 g_1 - H_1 g_2)$
retains third-derivative divergence contractions). Whenever $[H_2, H_1] \neq 0$, Stokes' theorem gives non-zero
closed-loop work $\oint F_{12} \cdot d\theta \neq 0$, so no $C^2$ scalar
potential $\Phi(\theta)$ can reproduce finite-step RR-SGD.
\end{theorem}

\begin{proof}[Proof sketch]
Matching $T_{B_2}(T_{B_1}(\theta)) = \theta - \eta(g_1 + g_2) + \eta^2 H_2 g_1 + O(\eta^3)$
against $\exp(\eta F_{12})(\theta) = \theta + \eta F_{12} + \frac{\eta^2}{2}(DF_{12})F_{12} + O(\eta^3)$
gives $F_{12} = -(g_1 + g_2) - \frac{\eta}{2}(H_1 g_1 + H_2 g_2) + \frac{\eta}{2}(H_2 g_1 - H_1 g_2)$,
where the first two terms equal $-\nabla\tilde{\mathcal{L}}_{\mathrm{SymZero}}$.
Differentiating $\frac{\eta}{2}(H_2 g_1 - H_1 g_2)$ and antisymmetrizing cancels
the symmetric third-derivative contractions $(\nabla^3\mathcal{L}_2)[g_1] - (\nabla^3\mathcal{L}_1)[g_2]$
in $DF_{12} - DF_{12}^\top$ (for locally quadratic $\mathcal{L}_i$, $\nabla\cdot(H_2 g_1 - H_1 g_2) = \mathrm{tr}(H_2 H_1 - H_1 H_2) = 0$),
leaving $\frac{\eta}{2}(H_2 H_1 - H_1 H_2) = \frac{\eta}{2}[H_2, H_1]$.
\end{proof}

Over an epoch of $N$ mini-batches, pairwise Hessian commutators $[H_j, H_i]$
accumulate as $\Theta(N^2)$ in the second-order Magnus expansion, opening a
finite-step domain-wall window $(\xi_{\min}(\eta), \xi_{\max}(\eta))$ that
collapses as $\eta \to 0$. When progressive decoupling separates samples onto
non-interfering subnetworks, the curl vanishes; conversely, conflicting labels
on shared support enforce a strictly positive curl lower bound.

This decomposition connects directly to the Cross-Hessian
$M = D_x \nabla_\theta \ell_{\mathrm{CE}}$ above. Input
differences between mini-batches map through $M$ into parameter-gradient
differences, which then interact non-commutatively with the opposing batch
Hessians to generate the curl term $\frac{\eta}{2}(H_2 g_1 - H_1 g_2)$. A
vanishing curl ($\eta \to 0$) cannot escape high-curvature fine basins,
whereas an excessive curl destroys coherent residence time $T_{\mathrm{res}}$;
intermediate finite step sizes select a Goldilocks regime that filters
misaligned modes while preserving lower-stage structure.

\begin{remark}[Normal-projected CC holonomy energy, Taylor validity cutoff, and the $\tau_k$ pinch]
\label{rem:ch3-tau-pinch}
Along the $k$-way Cancellation-Copy hyperplane $\mathcal{A}_k$
(Section~\ref{sec:ch1-cc-expansion}), substituting $g_{W,i} = a \otimes g_{w,i}$
and $H_{W,i}^{\mathrm{GN}} = (a a^\top) \otimes H_{w,i}^{\mathrm{GN}}$ into the
leading Gauss--Newton curl vector yields
$c_{\mathrm{gn},j} = \eta^2 \tau_k(a)\,a_j u_{\mathrm{hol}}$ with
$E_0 := \|u_{\mathrm{hol}}\|_2^2 := \|H_{w,2}^{\mathrm{GN}} g_{w,1} - H_{w,1}^{\mathrm{GN}} g_{w,2}\|_2^2$.
Projecting onto the orthogonal complement $F_{\pi_s}^\perp$ (requiring no fixed
reference center) isolates the exact
normal-projected CC commutator energy
\[
\bigl\|P_{F_{\pi_s}}^\perp \bigl(\eta^2 \tau_k(a)\, a \otimes u_{\mathrm{hol}}\bigr)\bigr\|_2^2
\;=\; \sum_{j=1}^k \|c_{\mathrm{gn},j} - \bar{c}_{\mathrm{gn}}\|_2^2
\;=\; \eta^4 \tau_k(a)^2 \bigl(\tau_k(a) - \tfrac{1}{k}\bigr) E_0.
\]
Under tubular residence $\mathrm{dist}(T_2 T_1\theta, F_{\pi_s}),\, \mathrm{dist}(T_1 T_2\theta, F_{\pi_s}) \le \delta_{\mathrm{tube}}$,
the normal commutator obeys $\|P_{F_{\pi_s}}^\perp [T_{B_1}, T_{B_2}](\theta)\|_2^2 \le 4\delta_{\mathrm{tube}}^2 =: C_{\max}$
even across $\mathrm{ReLU}$ kinks; likewise, in the non-circular sub-EoS
regime from time-$t$ step displacement $\eta\|g_i(\theta)\|_2 \le D_{\max}$
and segment Lipschitz bound $2/\eta$ alone, $C_{\max} = 16 D_{\max}^2$ holds with
zero future-tube assumption. Together with the $C^{1,1}$ Taylor validity premise---holding locally for smooth $\tanh$, and for piecewise-linear $\mathrm{ReLU}$ provided the step segments $[\theta, \theta - \eta g_{B_i}(\theta)]$ (and corresponding two-step segments) remain inside a fixed activation-gate cell on $B_1 \cup B_2$---the Taylor + residual cutoff $\Delta_{\mathrm{res}} + C_T \eta \tau_k(a) G_w^2 \le \frac{1}{2}\sqrt{E_0}$
(doubling the effective energy constant from $C_{\max}$ to $4 C_{\max}$ via the
reverse triangle inequality) gives $\tau_k(a)^2(\tau_k(a) - \frac{1}{k}) \le \frac{4 C_{\max}}{\eta^4 E_0}$,
yielding simultaneously the cubic and near-floor linear bounds
\[
\tau_k(a) - \frac{1}{k} \;\le\; \min\!\left(\Bigl(\frac{4 C_{\max}}{\eta^4 E_0}\Bigr)^{1/3},\; \frac{4 k^2 C_{\max}}{\eta^4 E_0}\right),
\]
which vanish strictly to $\tau_k(a) = 1/k$ as $\delta_{\mathrm{tube}} \to 0$. Transparently, the $O(\eta^{-4/3})$ scaling (and $O(\eta^{-4})$ near the $1/k$ floor) holds at a fixed commutator/tube budget $C_{\max}$; under step-coupled displacement $C_{\max} \propto \eta^2$ (fixed gradient norm) it reduces to $O(\eta^{-2/3})$, and under the Taylor validity threshold $\eta \tau_k \lesssim O(1)$ (or EoS-coupled $C_{\max} \propto \eta^2 \tau_k G_w^2$) it reduces to $O(\eta^{-1})$, operating sub-EoS below $2/\eta$ before lifting under CE saturation in Section~\ref{sec:ch5}.
\end{remark}

\paragraph{Commutativity regimes and weight-decay separation.}
\label{sec:ch3-trichotomy}

First-order gradient alignment, often measured via stiffness
$\cos(g_1, g_2)$ \cite{arXiv:1901.09491}, is widely used to diagnose feature
sharing. Exact analysis of finite-step cross-entropy SGD reveals a structural
blind spot in stiffness alone: a pair of micro-batches sharing a coarse feature
$x_0$ while opposing on a transverse feature $\pm x_1$ ($x_1^2 \le x_0^2$)
retains strictly positive gradient inner product $\langle g_1, g_2 \rangle > 0$,
yet produces a strictly non-zero two-step commutator on the transverse
coordinate.

\begin{theorem}
\label{thm:ch3-trichotomy}
Under ordinary finite-step binary cross-entropy SGD on a two-layer $\mathrm{ReLU}$ or $\tanh$ network at symmetric or decoupled initialization ($\eta > 0$) (pairs either sharing a
coarse feature $x_0$ with transverse feature $\pm x_1$, $x_1^2 \le x_0^2$, or
supported on disjoint inputs), three commutativity regimes arise:
\begin{itemize}[leftmargin=1.6em,itemsep=3pt]
\item \textbf{Regime~1} (\emph{shared coherent features}):
$\langle g_1, g_2 \rangle > 0$ and $[T_{B_1}, T_{B_2}](\theta) = 0$ across all coordinates.
\item \textbf{Regime~2} (\emph{decoupled memorization}):
$\langle g_1, g_2 \rangle = 0$ and $[T_{B_1}, T_{B_2}](\theta) = 0$ for all $\eta \in \mathbb{R}$ on disjoint-support inputs.
\item \textbf{Regime~3} (\emph{coupled partial-sharing interference}):
$\langle g_1, g_2 \rangle > 0$, with $[T_{B_1}, T_{B_2}](\theta) = 0$ on coherent coordinates and $[T_{B_1}, T_{B_2}](\theta) \neq 0$ strictly on transverse coordinates.
\end{itemize}
\end{theorem}

Along a balanced two-stage hierarchy $M_0 \subsetneq M_1 \subsetneq M_2$, the
commutator accordingly climbs a three-level staircase from $U_0$ at Stage~0
into $U_1 \setminus U_0$ under symmetry breaking and into $U_1^\perp$ under
fine splitting, whereas shuffled labels collapse all coherent gradient
coordinates identically to zero.

Although our main coherent fitting theorems in Section~\ref{sec:ch5} hold at
zero weight decay ($\lambda = 0$), introducing $\lambda > 0$ illuminates how
weight decay separates the two commutative regimes---Regime~1 (shared coherent
representation) and Regime~2 (decoupled memorization)---that coincide at
$\lambda = 0$. In grokking
\cite{arXiv:2201.02177,arXiv:2310.06110}, weight decay destabilizes memorizing
circuits in favor of generalizing shared circuits \cite{arXiv:2310.04415}.
Expanding the commutator of the weight-decayed step
$T_B^\lambda(\theta) := (1 - \lambda\eta)\theta - \eta\, g(B, \theta)$ exposes
the exact algebraic mechanism.

\begin{theorem}
\label{thm:ch3-weight-decay}
For any activation $\sigma : \mathbb{R} \to \mathbb{R}$ and any $\eta, \lambda \in \mathbb{R}$, the weight-decayed two-step
commutator obeys the exact identity
\begin{equation}
[T_{B_1}^\lambda, T_{B_2}^\lambda](\theta) \;=\;
\eta\Bigl(\Delta g(B_2, \theta, T_{B_1}^\lambda\theta) -
\Delta g(B_1, \theta, T_{B_2}^\lambda\theta)\Bigr) \;+\;
\lambda\eta^2\bigl(g(B_1, \theta) - g(B_2, \theta)\bigr).
\end{equation}
Zero-offset multistage copy hierarchies remain invariant under this update.
Moreover, Regime~1 remains identically commutative ($= 0$) for all
$\eta, \lambda \in \mathbb{R}$, whereas Regime~2 commutes at $\lambda = 0$ yet
strictly breaks commutativity ($\neq 0$) for every $\lambda \neq 0$,
$\eta \neq 0$.
\end{theorem}

The mechanism is transparent. At $\lambda = 0$, orthogonal memorizing branches
leave each other's gradients untouched and sit at a commutative fixed point.
When $\lambda > 0$, however, updating on batch $B_1$ shrinks the unused branch
of $B_2$ by $(1 - \lambda\eta)$, creating an order-dependent discrepancy
proportional to $\lambda\eta^2(g_1 - g_2) \neq 0$. Only symmetric shared
features (Regime~1), where $g_1 = g_2$, survive as a commutative fixed point
under weight decay.

With the parameter-side multistage structure and Cancellation Tension $\tau_k$
(Section~\ref{sec:ch1}) together with the Cross-Hessian $M$ and discrete holonomy bridges of Sections~\ref{sec:ch2}--\ref{sec:ch3} in place, we now
turn to data space. Section~\ref{sec:ch4} formalizes the label-free regularity structure on
$U(x)$---the weighted data Laplacian $\mathcal{L}_U$ and multiscale Kron
reduction---that drives coherent fitting in Section~\ref{sec:ch5}.

\subsection{Data: Weighted Laplacian and Multiscale Hierarchy}
\label{sec:ch4}

Classical probability theory assumes finite mean and variance to state clean laws; in the same spirit, we place two minimal structural assumptions on the label-free data potential $U(x) = -\log p(x)$: a \emph{weighted data Laplacian} $\mathcal{L}_U$ (measuring smoothness along high-density valleys) and \emph{multiscale Kron reduction} (capturing coarse-to-fine hierarchy). Both arise naturally from local interactions and multiscale composition in real data, without architectural priors or global dataset whitening, and can be swapped independently while preserving the coupling interface.

\subsubsection{Weighted Data Laplacian and Intra-Valley Poincar\'e Bound}
\label{sec:ch4-laplacian}

Classical information geometry equips parameter space $\Theta$ with the Fisher metric and dual connections while treating input space $\mathcal{X}$ as a passive sample space \cite{fukumizu-amari-2000}. In deep learning, however, structured coarse-to-fine learning cannot hold for arbitrary unstructured input--label assignments such as parity, lookup tables, or randomized labels \cite{arXiv:1611.03530,arXiv:1706.05394}. Empirical phenomena such as Spectral Bias \cite{arXiv:1806.08734,arXiv:2110.02424}, the Frequency Principle \cite{arXiv:1901.06523,arXiv:1906.09235}, and task--model alignment \cite{arXiv:2006.13198,arXiv:2003.04560} point instead to an intrinsic geometry on $\mathcal{X}$ that exists independently of any neural network.

Let $x \in \mathbb{R}^{d_{\mathrm{in}}}$ be drawn from a smooth, label-free data probability density $p(x) = e^{-U(x)}$ with potential $U \in C^2(\mathbb{R}^{d_{\mathrm{in}}})$ normalized so that $\int_{\mathbb{R}^{d_{\mathrm{in}}}} e^{-U(x)}\,dx = 1$ (equivalently $U(x) = -\log p(x)$; when data concentrate strictly on a lower-dimensional submanifold with $p = 0$ outside, we work directly with the finite-sample graph Laplacian $L_U$ below). Throughout this section, $f$ denotes a generic test field defined on input space $\mathcal{X}$ (such as a label field $Y$, model output $f_\theta$, or per-example gradient $g_\theta$). For any smooth scalar function $f : \mathbb{R}^{d_{\mathrm{in}}} \to \mathbb{R}$ with vanishing boundary flux at infinity (e.g., $f \in C_c^2(\mathbb{R}^{d_{\mathrm{in}}})$), the canonical self-adjoint operator on $L^2(\mathbb{R}^{d_{\mathrm{in}}}, p)$ associated with $U$ is the \emph{weighted (Witten / Fokker--Planck) data Laplacian}
\begin{equation}
(\mathcal{L}_U f)(x) \;:=\; -\Delta_x f(x) + \bigl\langle \nabla_x U(x),\, \nabla_x f(x) \bigr\rangle,
\end{equation}
where $\nabla_x f(x) := (\partial_{x_1} f(x), \dots, \partial_{x_{d_{\mathrm{in}}}} f(x))^\top \in \mathbb{R}^{d_{\mathrm{in}}}$, $\Delta_x f := \sum_{i=1}^{d_{\mathrm{in}}} \partial_{x_i}^2 f$ is the Euclidean Laplacian, and $\langle u, v \rangle := \sum_{i=1}^{d_{\mathrm{in}}} u_i v_i$ is the Euclidean inner product on $\mathbb{R}^{d_{\mathrm{in}}}$. Integration by parts against $p(x) = e^{-U(x)}$ yields the quadratic form (\emph{Dirichlet energy})
\begin{equation}
\mathcal{E}_U(f) \;:=\; \int_{\mathbb{R}^{d_{\mathrm{in}}}} \|\nabla_x f(x)\|_2^2 \, p(x)\, dx \;=\; \langle f, \mathcal{L}_U f \rangle_{L^2(p)},
\end{equation}
where $\langle f, h \rangle_{L^2(p)} := \int_{\mathbb{R}^{d_{\mathrm{in}}}} f(x)\, h(x)\, p(x)\, dx$. For any smooth vector-valued map $f = (f_1, \dots, f_P)^\top : \mathbb{R}^{d_{\mathrm{in}}} \to \mathbb{R}^P$ (such as per-example parameter gradients $g_\theta(x) \in \mathbb{R}^P$ or multi-class logits $f_\theta(x) \in \mathbb{R}^C$), $\mathcal{L}_U$ acts componentwise---equivalently
\begin{equation}
(\mathcal{L}_U f)(x) \;:=\; -\Delta_x f(x) + (D_x f(x))\,\nabla_x U(x),
\end{equation}
where $(\Delta_x f)_r := \Delta_x f_r$ for $r = 1, \dots, P$ and $D_x f(x) \in \mathbb{R}^{P \times d_{\mathrm{in}}}$ is the Jacobian matrix with entries $(D_x f)_{r,i} = \partial_{x_i} f_r$. Its Dirichlet energy is the Frobenius norm squared,
\begin{equation}
\mathcal{E}_U(f) \;:=\; \int_{\mathbb{R}^{d_{\mathrm{in}}}} \|D_x f(x)\|_F^2 \, p(x)\, dx \;=\; \langle f, \mathcal{L}_U f \rangle_{L^2(p;\, \mathbb{R}^P)},
\end{equation}
where $\|A\|_F := (\sum_{r,i} A_{r,i}^2)^{1/2}$ and $\langle f, h \rangle_{L^2(p;\, \mathbb{R}^P)} := \int \langle f(x), h(x) \rangle_{\mathbb{R}^P}\, p(x)\, dx$.

On a finite unlabeled dataset $X = \{x_1, \dots, x_N\} \subset \mathbb{R}^{d_{\mathrm{in}}}$ with $N$ examples, the continuum operator $\mathcal{L}_U$ is discretized by the symmetric local $k$-NN graph Laplacian matrix $L_U := D_U - W_U \in \mathbb{R}^{N \times N}$ \cite{doi:10.1162/089976603321780317,doi:10.1016/j.acha.2005.07.004}, where $W_U = (w_{ij})_{i,j=1}^N$ is a symmetric matrix of non-negative local affinity weights with no isolated vertices, $\mathbf{1}_N := (1, \dots, 1)^\top \in \mathbb{R}^N$, and $D_U := \mathrm{diag}(W_U \mathbf{1}_N) \succ 0$ is the diagonal degree matrix. For any symmetric positive-semidefinite matrix $L \in \mathbb{R}^{m \times m}$ and vector $v \in \mathbb{R}^m$, we denote the unnormalized matrix quadratic form by $v^\top L v$ (written $\mathcal{E}_L(v)$ in Theorem~\ref{thm:4-2} across block sizes $N, |R|, |E|$); under the uniform empirical measure $p_i = 1/N$ on $X$ (with $L^2(p)$ inner product $\langle u, v\rangle_{L^2(p)} = \frac{1}{N}u^\top v$), we define the matching $1/N$-normalized discrete Dirichlet energy of any field $g : X \to \mathbb{R}^P$ stacked as $G := [g(x_1), \dots, g(x_N)]^\top \in \mathbb{R}^{N \times P}$ by $\mathcal{E}_{L_U}(g) := \frac{1}{2N}\sum_{i,j=1}^N W_{U,ij}\|g(x_i) - g(x_j)\|_2^2 = \frac{1}{N}\mathrm{tr}(G^\top L_U G)$. For any nonzero label matrix $Y \in \mathbb{R}^{N \times C}$ across $C$ classes (such as one-hot class indicators), its scale-free \emph{normalized Dirichlet energy} on $(X, L_U)$ is
\begin{equation}
\widehat{\mathcal{E}}_U(Y) \;:=\; \frac{\mathrm{tr}(Y^\top L_U Y)}{\mathrm{tr}(Y^\top D_U Y)} \;\in\; [0, 2].
\end{equation}
Crucially, $U(x)$, $\mathcal{L}_U$, and $L_U$ are completely \emph{model-free and label-free}: they make no reference to neural architectures, learned score estimators, or global dataset whitening.

\paragraph{Why the weighted data Laplacian $\mathcal{L}_U$ matters.}
\label{sec:ch4-why-laplacian}

From the definition $\mathcal{E}_U(f) = \int \|\nabla_x f(x)\|_2^2 \, e^{-U(x)}\, dx$ alone, the density weight $p(x) = e^{-U(x)}$ penalizes spatial variation $\|\nabla_x f(x)\|_2^2$ exponentially more strongly where $U(x)$ is low (high-density regions) than where $U(x)$ is high (low-density regions). Any non-constant function $f$ with small $\mathcal{E}_U(f)$ must therefore vary slowly on high-density regions and pay its transition cost where $p(x)$ is small. For this mechanism to separate classes, the conditional task $p(y \mid x)$ must align with regions possessing an intra-class spectral gap: even on a unimodal density such as an isotropic Gaussian $x \sim \mathcal{N}(0, I_d)$, a clean structured teacher boundary (e.g., $y = \mathrm{sign}(w_\star^\top x)$) induces piecewise log-concave half-space conditional regions with Poincar\'e gap $\lambda_1 \ge 1$, whereas unstructured label assignments (randomized labels, parity, or lookup tables) provide no macroscopic coarse signal.

Both the mathematical link from valleys to the spectrum of $\mathcal{L}_U$ and its empirical plausibility on real data are established across four lines of work. First, inside any locally strongly convex basin $\mathcal{M}_c$ ($\nabla_x^2 U \succeq \kappa I$), the Bakry--\'Emery criterion guarantees an intra-valley Poincar\'e gap $\lambda_1(\mathcal{M}_c) \ge \kappa > 0$ \cite{doi:10.1007/978-3-319-00227-9}, while Witten-Laplacian metastability theory proves that $K$ wells separated by barriers of height $\Delta U > 0$ produce $K$ exponentially small eigenvalues $O(e^{-\Delta U})$ separated by a spectral gap from the $O(1)$ intra-valley spectrum \cite{doi:10.4310/jdg/1214437492,doi:10.4171/JEMS/14,doi:10.4171/JEMS/22,helffer-klein-nier-2004,arXiv:1202.1510}. Second, on finite graphs, normalized cuts and higher-order Cheeger inequalities establish a two-sided equivalence between $K$ well-separated clusters and $K$ small eigenvalues of $L_U$ \cite{doi:10.1109/34.868688,arXiv:0711.0189,arXiv:1111.1055}, while empirical $k$-NN graph Laplacians converge directly to $\mathcal{L}_U$ \cite{doi:10.1162/089976603321780317,doi:10.1016/j.acha.2006.04.006,doi:10.1016/j.acha.2005.07.004,hein-audibert-von-luxburg-2007,chapelle-zien-2005,belkin-niyogi-sindhwani-2006}.

Third, manifold-discovery studies and intrinsic-dimension measurements on MNIST, CIFAR-10/100, ImageNet, and CelebA confirm that natural images concentrate on low-dimensional high-density neighborhoods separated by low-density voids, with lower intrinsic dimension predicting stronger generalization \cite{doi:10.1126/science.290.5500.2319,arXiv:1206.5538,doi:10.1090/jams/852,arXiv:1905.12784,arXiv:2104.08894}. Fourth, score-based diffusion models directly learn $-\nabla_{x_t} U_t(x_t)$ on natural images and exhibit macroscopic speciation transitions where multimodal valleys emerge well before sample memorization \cite{arXiv:2011.13456,arXiv:2310.02557,arXiv:2402.18491,arXiv:2402.16991}.

\paragraph{Crucial reduction: the assumption rests purely on the spectrum of $\mathcal{L}_U$.}
Everything above enters our proofs \emph{solely as a spectral condition on $\mathcal{L}_U$}---that each connected valley $\mathcal{M}_c$ carries a positive intra-valley Poincar\'e gap $\lambda_1(\mathcal{M}_c) > 0$ separated from inter-valley transitions. We never assume a parametric density family for $p(x)$, a known coordinate chart, a neural architecture, or labels $Y$. Just as probability theory takes finite variance as a standing distributional regularity assumption rather than deriving it from a parametric density formula, we take $\lambda_1(\mathcal{M}_c) > 0$ on mean-zero valley functions as our given regularity hypothesis on $U(x)$ (both here and in the Lean~4 formalization) to bridge data geometry directly to finite-step SGD.

\paragraph{Intra-valley gradient variance bound.}
\label{sec:ch4-poincare-bridge}
Applying the Neumann Poincar\'e inequality of $\mathcal{L}_U$ coordinate-wise to
the per-example parameter gradient $g_\theta(x)$ links data-space valley
geometry directly to the Cross-Hessian $M(x, \theta) = D_x g_\theta(x)$ of
Section~\ref{sec:ch2}.

\begin{theorem}[Poincar\'e--Cross-Hessian Inequality]
\label{thm:4-1}
Let $\mathcal{M}_c \subset \mathbb{R}^{d_{\mathrm{in}}}$ be a connected valley (e.g.\ an axis-aligned box $\prod_{a=1}^{d_{\mathrm{in}}}[\mathrm{lo}_a, \mathrm{hi}_a]$) with constant class label $c \in \{1, \dots, C\}$, restricted probability measure $p_c(dx) := p(x)\, dx / p(\mathcal{M}_c)$, and positive variational Dirichlet-form spectral gap $\lambda_1(\mathcal{M}_c) > 0$ on mean-zero $C^1$ fields (requiring no Neumann boundary conditions on $g_\theta$). For any parameter vector $\theta \in \mathbb{R}^P$ with $g_\theta \in C^1(\mathcal{M}_c)$ (holding globally for smooth $\tanh$ and inside fixed-gate regions for $\mathrm{ReLU}$), let $g_\theta(x) := \nabla_\theta \ell_{\mathrm{CE}}(\theta; x, c) \in \mathbb{R}^P$ be the per-example cross-entropy gradient and $M(x, \theta) := D_x g_\theta(x) \in \mathbb{R}^{P \times d_{\mathrm{in}}}$ its Cross-Hessian. Then
\begin{equation}
\mathrm{Var}_{p_c}(g_\theta) \;\le\; \lambda_1(\mathcal{M}_c)^{-1}\, \mathbb{E}_{p_c}\!\left[\|M(x, \theta)\|_F^2\right],
\end{equation}
where $\mathrm{Var}_{p_c}(g_\theta) := \mathbb{E}_{p_c}\!\left[\|g_\theta(x) - \mathbb{E}_{p_c}[g_\theta]\|_2^2\right]$ is the trace variance of $g_\theta$ on $\mathcal{M}_c$. On the finite data graph $(X, L_U)$ with uniform empirical measure $p_i = 1/N$ and mean $\bar{g} := \frac{1}{N}\sum_{i=1}^N g_i$ ($g_i := g_\theta(x_i)$, $G := [g_1, \dots, g_N]^\top$), the exact discrete counterpart $\mathrm{Var}_p(g_\theta) := \frac{1}{N}\sum_{i=1}^N \|g_i - \bar{g}\|_2^2 \le \lambda_{\mathrm{in}}^{-1}\,\mathcal{E}_{L_U}(g_\theta)$ holds unconditionally for both $\mathrm{ReLU}$ and $\tanh$ without any continuum differentiability assumption, using the matching $1/N$-normalized Dirichlet energy $\mathcal{E}_{L_U}(g_\theta) := \frac{1}{2N}\sum_{i,j=1}^N W_{U,ij}\|g_i - g_j\|_2^2 = \frac{1}{N}\mathrm{tr}(G^\top L_U G)$ and spectral gap $\lambda_{\mathrm{in}} > 0$ of $L_U$ on $\mathbf{1}_N^\perp$.
\end{theorem}

\begin{proof}[Proof sketch]
Applying the variational Dirichlet-form Poincar\'e inequality on $(\mathcal{M}_c, p_c)$ to each
coordinate $(g_\theta)_r$ ($r = 1, \dots, P$) without boundary conditions and summing over $r$ gives
\[
\mathrm{Var}_{p_c}(g_\theta)
\;\le\; \lambda_1(\mathcal{M}_c)^{-1}\,\mathbb{E}_{p_c}\!\left[\|D_x g_\theta(x)\|_F^2\right]
\;=\; \lambda_1(\mathcal{M}_c)^{-1}\,\mathbb{E}_{p_c}\!\left[\|M(x, \theta)\|_F^2\right].
\]
Crucially, when an active $\mathrm{ReLU}$ hyperplane crosses $\mathcal{M}_c$, $g_\theta$ exhibits a codimension-$1$ jump discontinuity so $g_\theta \notin H^1(\mathcal{M}_c, p_c)$, and omitting the singular jump mass invalidates any naive interior-only continuum Poincar\'e bound. By contrast, Section~\ref{sec:ch5}'s end-to-end master theorem relies exclusively on the finite-pool discrete graph Laplacian $L_U$, which requires zero continuum smoothness and holds unconditionally for both $\mathrm{ReLU}$ and $\tanh$. \qedhere
\end{proof}

Theorem~\ref{thm:4-1} bridges data-space geometry directly to Sections~\ref{sec:ch2}--\ref{sec:ch3}. Inside a connected valley $\mathcal{M}_c$, the geometry of $U(x)$ fixes $\lambda_1(\mathcal{M}_c)$ and suppresses intra-valley holonomy $C_{\mathrm{intra}}$.

\begin{remark}[When valley separation fails]
\label{rem:ch4-valley-failure}
Two complementary negative boundaries show why the spectral gap in Theorem~\ref{thm:4-1} is essential. First, under forward diffusion $x_t = \alpha_t x + \sigma_t \xi$ ($t > 0$, $\xi \sim \mathcal{N}(0, I_{d_{\mathrm{in}}})$) with smooth marginal density $p_t(x_t)$, class-conditional density $p_t(x_t \mid y)$, prior $\pi(y) > 0$, and posterior $p_t(y \mid x_t)$, differentiating Bayes' rule gives
\begin{equation}
\nabla_{x_t} \log p_t(y \mid x_t) \;=\; s_t(x_t \mid y) - s_t(x_t) \;=:\; \Delta s_t(x_t, y),
\end{equation}
where $s_t(x_t) := \nabla_{x_t} \log p_t(x_t)$ and $s_t(x_t \mid y) := \nabla_{x_t} \log p_t(x_t \mid y)$ are the marginal and class-conditional scores. Whenever $\|\Delta s_t(x_t, y)\|_2 \le \varepsilon$ across all macroscopic scales $t > t_{\mathrm{mem}}$ above the memorization scale $t_{\mathrm{mem}} > 0$ (as in parity, lookup tables, or randomized labels), plain finite-step cross-entropy SGD receives no macroscopic class-aligned gradient signal prior to memorization. Second, perturbing a hierarchical block Laplacian $L_{\mathrm{hier}}$ by expander edges $L_{\mathrm{hier}} + \epsilon L_{\mathrm{exp}}$ ($\epsilon > 0$) destroys the spectral gap at a single critical threshold $\epsilon_c > 0$, collapsing coarse-graining compressibility and within-valley gradient alignment.
\end{remark}

Because $(X, L_U)$ is fixed and label-free, supervised tasks live as label matrices $Y \in \mathbb{R}^{N \times C}$ on the same input geometry: \emph{valley-aligned labels} group examples inside low-potential valleys of $U(x)$ (small normalized Dirichlet energy $\widehat{\mathcal{E}}_U(Y)$, aligning within-class gradients), whereas \emph{random labels} assign classes uniformly across disconnected valleys at the same class count $C$ (large $\widehat{\mathcal{E}}_U(Y)$, cancelling shared gradient signal).

\subsubsection{Multiscale Kron Reduction and Coarse-Fine Energy Split}
\label{sec:ch4-kron-reduction}
\label{sec:ch4-kron-why}

Natural data distributions admit nested coarse-to-fine label assignments with small $\widehat{\mathcal{E}}_U(Y)$ at every resolution because they slice into an intrinsic valley-within-valley hierarchy already built into the unlabeled potential $U(x)$: coarse near-decomposable clusters subdivide recursively into finer sub-clusters \cite{simon-1962,arXiv:1203.1513,arXiv:1601.04920,arXiv:1611.00740}, a multiscale structure directly confirmed by hierarchical phase transitions in diffusion models \cite{arXiv:2402.16991,arXiv:2505.07067,arXiv:2601.19756}.

Just as the weighted Laplacian above reduced valley separation purely to a spectral condition on $\mathcal{L}_U$, this multiscale data hierarchy is encoded directly in the nested spectrum of $\mathcal{L}_U$ itself: when $U(x)$ possesses hierarchical barrier heights $\Delta U_1 > \Delta U_2 > \dots$, metastability and multiscale diffusion-map theory show that the eigenmodes of $\mathcal{L}_U$ (and the diffusion semigroup $e^{-t\mathcal{L}_U}$ across scales $t$) organize into nested coarse-to-fine bands whose Poincar\'e gaps decompose recursively \cite{doi:10.4171/JEMS/14,arXiv:1202.1510,doi:10.1016/j.acha.2006.04.006,doi:10.1016/j.acha.2005.07.004}. On the finite graph Laplacian $L_U$, we capture this multiscale hierarchy purely algebraically via \emph{Kron reduction} (the discrete Schur complement) \cite{arXiv:1102.2950,doi:10.1109/TSP.2015.2512529,arXiv:2605.06395}---without assuming Euclidean Fourier bases, fixed tree grammars, or architectural priors. Kron reduction is closed on the class of graph Laplacians, preserves effective resistance and coarse Dirichlet energy exactly \cite{arXiv:1102.2950}, and builds a multiscale graph pyramid \cite{doi:10.1109/TSP.2015.2512529} matching nested valley-aligned labelings.

\paragraph{Kron reduction, Schur extension, and harmonic lift.}
\label{sec:ch4-kron-def}

Partition the vertex set $V = \{1, \dots, N\}$ into a disjoint union $V = R \sqcup E$ of retained coarse (macro) nodes $R$ and eliminated fine-scale nodes $E$ ($|R| + |E| = N$), and write the graph Laplacian $L_U \in \mathbb{R}^{N \times N}$ in block form
\begin{equation}
L_U \;=\; \begin{pmatrix} L_{RR} & L_{RE} \\ L_{ER} & L_{EE} \end{pmatrix}, \qquad L_{EE} \succ 0,
\end{equation}
where $L_{EE} \in \mathbb{R}^{|E| \times |E|}$ is symmetric positive definite and $L_{ER} = L_{RE}^\top \in \mathbb{R}^{|E| \times |R|}$. Eliminating the fine-scale modes $E$ yields the \emph{Kron-reduced effective Laplacian} on the retained nodes $R$,
\begin{equation}
L_U^{\mathrm{eff}} \;:=\; L_{RR} - L_{RE} L_{EE}^{-1} L_{ER} \;\in\; \mathbb{R}^{|R| \times |R|}.
\end{equation}
In the continuum limit on a domain $\Omega \subset \mathbb{R}^{d_{\mathrm{in}}}$ with boundary $\partial\Omega$, Kron reduction coincides with the weighted Dirichlet-to-Neumann (Poincar\'e--Steklov) trace operator $\Lambda_\Omega : f|_{\partial\Omega} \mapsto \partial_\nu u|_{\partial\Omega}$, where $u$ solves $\mathcal{L}_U u = 0$ in $\Omega$ with $u|_{\partial\Omega} = f|_{\partial\Omega}$ and $\partial_\nu$ is the outward normal derivative. Conversely, given a coarse operator $L_U^{\mathrm{eff}}$ and coupling $(L_{RE}, L_{EE} \succ 0)$, its exact right inverse is the \emph{Schur extension}
\begin{equation}
L_{\mathrm{fine}} \;:=\; \begin{pmatrix} L_U^{\mathrm{eff}} + L_{RE} L_{EE}^{-1} L_{ER} & L_{RE} \\ L_{ER} & L_{EE} \end{pmatrix} \;\in\; \mathbb{R}^{N \times N},
\end{equation}
paired with the energy-minimizing \emph{harmonic extension (harmonic lift)} $f_R \mapsto (f_R, f_E^*)$ defined by $f_E^* := -L_{EE}^{-1} L_{ER} f_R \in \mathbb{R}^{|E|}$. Strictly distinguishing terminology, data-side Kron reduction and harmonic extension are the exact structural dual of Section~\ref{sec:ch1}'s model-side multistage Kronecker expansion (\emph{stages}), while remaining distinct from both model stages and computational \emph{layers}.

\paragraph{Coarse-fine energy and gradient split.}
\label{sec:ch4-kron-thm}
Expanding any fine-scale vector around its harmonic lift $f_E^*$ recovers the
classical variational Schur-complement / Dirichlet-energy splitting
(cf.\ \cite{arXiv:1102.2950}) without cross terms, which we package in
Theorem~\ref{thm:4-2} as the discrete algebraic partner to Theorem~\ref{thm:4-1}
for neural gradient fields.

\begin{theorem}[Harmonic-Extension Dirichlet Energy Split; cf.\ D\"orfler \& Bullo \cite{arXiv:1102.2950}]
\label{thm:4-2}
Recall the unnormalized block quadratic form $\mathcal{E}_L(v) := v^\top L v$. For any retained coarse vector
$f_R \in \mathbb{R}^{|R|}$ and any fine-scale innovation
$\delta f_E \in \mathbb{R}^{|E|}$, the harmonic lift
$f_E^* := -L_{EE}^{-1} L_{ER} f_R$ splits the fine Dirichlet energy
orthogonally:
\begin{equation}
\mathcal{E}_{L_{\mathrm{fine}}}(f_R, f_E^* + \delta f_E) \;=\; \mathcal{E}_{L_U^{\mathrm{eff}}}(f_R) \;+\; \mathcal{E}_{L_{EE}}(\delta f_E).
\end{equation}
\end{theorem}

On a symmetric hub-aggregated or hierarchical block Laplacian (where each retained
macro node in $R$ couples symmetrically to its block in $E$, as in
Section~\ref{sec:ch5}; on general $k$-NN graphs the harmonic lift gives the
energy-minimizing extension rather than the uniform block average), a nested Kron tower induces an increasing sequence of
block partitions $\mathcal{F}_0 \subset \mathcal{F}_1 \subset \dots \subset \mathcal{F}_{K-1}$
on $V$: the harmonic lift coincides with the block conditional expectation
$g_{\mathrm{coarse}}^{(s)} := \mathbb{E}[g_\theta \mid \mathcal{F}_s]$, whereas
the eliminated innovation $\delta f_E$ is the mean-zero within-block
fluctuation $g_{\mathrm{fine}}^{(s)} := g_\theta - \mathbb{E}[g_\theta \mid \mathcal{F}_s]$.
By Theorem~\ref{thm:4-1} and mini-batch averaging over block batch size $m$,
$g_{\mathrm{fine}}^{(s)}$ receives double suppression by
$\lambda_{\mathrm{in}}^{-1/2} m^{-1/2}$ relative to $g_{\mathrm{coarse}}^{(s)}$.
In Section~\ref{sec:ch5}, we denote this orthogonal split by $B_s + A_s$ and
show how this suppression drives coarse-to-fine \emph{coherent fitting} under
plain finite-step cross-entropy SGD.

This two-pillar picture---label-free weighted Laplacian $\mathcal{L}_U$ (discretized as $L_U$) plus multiscale Kron reduction---is sufficient to drive the data-space side of the theory. When a task's labels $Y$ align with valleys along successive Kron levels, the normalized Dirichlet energy $\widehat{\mathcal{E}}_U(Y)$ stays concentrated in the lowest spectral bands of $L_U^{\mathrm{eff}}$, enabling progressive coarse-to-fine coherent fitting without modality-specific assumptions.

\begin{remark}[Scope limitations and deferred extensions]
\label{rem:ch4-scope}
This section restricts the data-space side to its two load-bearing pillars: the
weighted Laplacian $\mathcal{L}_U$ and multiscale Kron reduction; modality-specific
extensions (attention Laplacians \cite{arXiv:2312.10794}, parse-tree Kron
reduction \cite{arXiv:2305.13673,arXiv:2505.07070}) are deferred. Permuting
pixels or patches destroys the adjacency edges defining $L_U$ and alters
$\widehat{\mathcal{E}}_U(Y)$; the theory relies strictly on fixed input
rescaling $x \mapsto 2x - 1$ and local quantities rather than global dataset
statistics.
\end{remark}

All structural components are now in place: multistage Kronecker subspaces and Cancellation Tension $\tau_k$ on $\Theta$ (Section~\ref{sec:ch1}), the Cross-Hessian $M$ and discrete holonomy bridges (Sections~\ref{sec:ch2}--\ref{sec:ch3}), and the label-free weighted Laplacian $\mathcal{L}_U$ with multiscale Kron reduction on $\mathcal{X}$ (this section). Section~\ref{sec:ch5} shows how this architecture--data bridge drives a \emph{Cancellation-Tension ratchet} along training time: $\tau_k$ gates model complexity to width-independent low stable rank while double suppression, CE saturation, EoS, and discrete holonomy release the $\tau_k$ ceiling notch by notch from coarse to fine.

\subsection{Coherent Fitting Process}
\label{sec:ch5}
\label{sec:ch5-gating}
\label{sec:ch5-relaxation}
\label{sec:ch5-sequence}

\begin{figure}[t]
\centering
\includegraphics[width=0.98\textwidth]{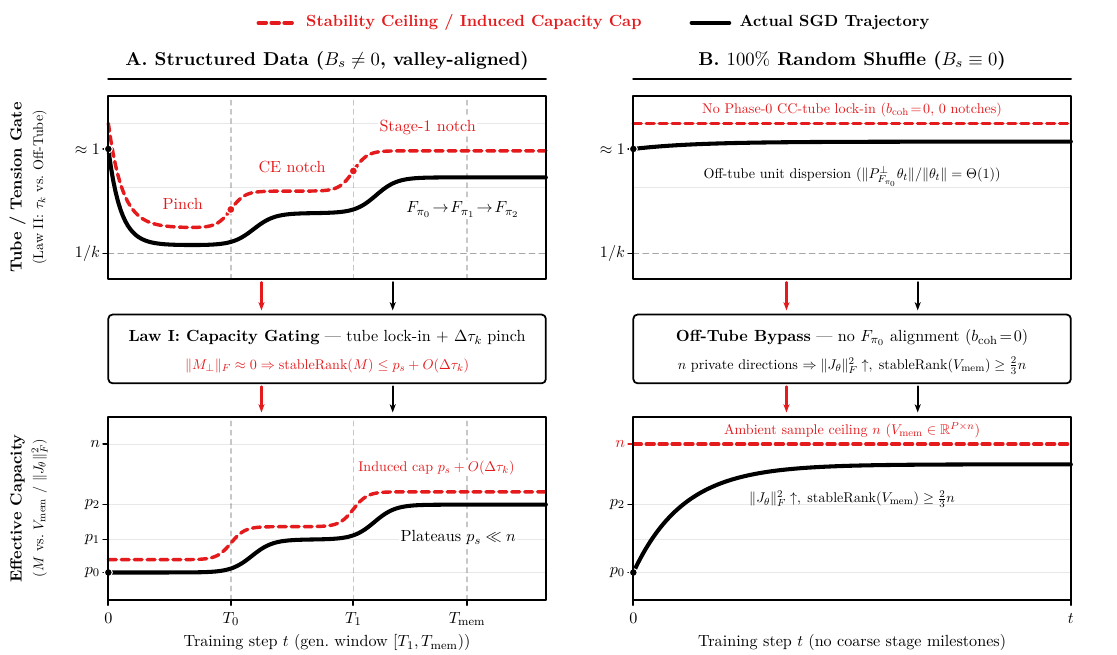}
\caption{Conceptual $2 \times 2$ illustration of the Cancellation-Tension ratchet versus off-tube memorization (Theorems~\ref{thm:5-1} and~\ref{thm:5-2}, Lean Table~\ref{tab:lean-correspondence-ch5}; verified in Figures~\ref{fig:empirical}(a)--(b), \ref{fig:empirical-regimes}(b)--(c), \ref{fig:two-law-converses}, and~\ref{fig:exp-extensions}(b)--(c)): dashed red marks the regime ceiling / induced capacity cap and solid black marks the SGD trajectory. \textbf{Column~A} (structured data, $B_s \neq 0$): Phase-0 coherent drift ($b_{\mathrm{coh}} \neq 0$) pulls redundant units into the symmetric CC-fiber tube near $F_{\pi_0}$, activating a tight $\tau_k$ ceiling near $1/k$ that steps up at CE saturation notches ($T_0, T_1$); via Law~I ($\Delta\tau_k \Rightarrow \|M_\perp\|_F \approx 0$), this notched ceiling induces a width-independent single-input Cross-Hessian cap $\mathrm{stableRank}(M) \le p_s + O(\Delta\tau_k) \ll n$ (until $T_{\mathrm{mem}}$ under partial noise $\rho < 1/2$). \textbf{Column~B} ($100\%$ random shuffle, $B_s \equiv 0$): because $b_{\mathrm{coh}} = 0$, Phase-0 tube lock-in never occurs; units disperse directly off $F_{\pi_0}$ with zero CE stage notches, inflating active logit-Jacobian capacity $\|J_\theta\|_F^2$ and stacked sample rank $\mathrm{stableRank}(V_{\mathrm{mem}}) \ge \frac{2}{3}n = \Omega(n)$.}
\label{fig:coherent-mechanism}
\end{figure}

Over-parameterized neural networks trained by plain finite-step mini-batch
cross-entropy SGD memorize $100\%$ random labels yet generalize on structured
data without explicit capacity bottlenecks
\cite{arXiv:1611.03530,arXiv:1706.05394,arXiv:1906.05271,arXiv:2008.03703}.
Combining the Kronecker subspaces $F_\pi = \mathrm{Fix}(S_\pi)$ and
Cancellation Tension $\tau_k$ (Section~\ref{sec:ch1}), the Cross-Hessian $M$ and finite-step discrete holonomy (Sections~\ref{sec:ch2}--\ref{sec:ch3}), and the weighted data Laplacian
$\mathcal{L}_U$ and Kron reduction (Section~\ref{sec:ch4}), this architecture--data bridge drives a \emph{Cancellation-Tension ratchet}---advancing
representations irreversibly from coarse to fine---captured by \emph{two coupled theorems}
(schematically illustrated in Figure~\ref{fig:coherent-mechanism}):
\begin{enumerate}[label=\textup{(\Roman*)},leftmargin=2.4em]
  \item \textbf{Law~I: Capacity Gating (Theorem~\ref{thm:5-1}):} Small excess tension
  $\tau_k(a) - \frac{1}{k}$ confines trajectories near a stage-$s$ subspace
  $F_{\pi_s}$ and caps $\mathrm{stableRank}(M) \approx p_s$ independently of
  width $W$.
  \item \textbf{Law~II: Dynamic Relaxation (Theorem~\ref{thm:5-2}):} EoS and discrete
  holonomy initially pinch $\tau_k$ near $1/k$; double suppression solves the
  coarse stage first, CE saturation relaxes the $\tau_k$ ceiling, and
  trajectories split $F_{\pi_s} \to F_{\pi_{s+1}}$ without forgetting prior
  stages.
\end{enumerate}

Throughout this section, \emph{coherent fitting} denotes the training regime in which the across-sample coherent gradient component ($B$) is being fitted, whereas \emph{coherent fitting dynamics} denotes the full time course from initialization through coherent fitting to incoherent fitting (such as memorization). We keep copy multiplicity $k \in \mathbb{N}_{\ge 2}$
(appearing in $\tau_k(a) \ge 1/k$) strictly distinct from the stage index
$s \in \{0, \dots, K - 1\}$ indexing refining Kronecker subspaces
$F_{\pi_0} \subseteq F_{\pi_1} \subseteq \dots \subseteq F_{\pi_{K-1}}$
($p_s := \dim F_{\pi_s}$), and write $p(\gamma) := (1 + e^{-\gamma})^{-1}$ for
the logistic probability and $\gamma_\star > 0$ for the target stage margin.

\paragraph{Illustrative $k = 2$ two-stage mechanism.}
Before stating the general depth-$L$, $K$-stage theorems, consider the simplest
nontrivial instance: a $k = 2$ aligned unit pair
$(a_1 v, w_1), ((1 - a_1)v, w_2)$ with excess tension
$\Delta\tau_2(a) = \tau_2(a) - \frac{1}{2} = 2(a_1 - \frac{1}{2})^2$ trained on
a two-level task whose coarse boundary ($s = 0$) carries valley-aligned
gradient $g_{\mathrm{coarse}}$ while fine sub-clusters ($s = 1$) carry
fluctuating residual $g_{\mathrm{fine}}$. Early in training, after a brief Phase-0 radial growth and cone-alignment warm-up ($0 \le t \le T_{\mathrm{warm}}$), pre-saturation logits ($|\gamma_0| \le \gamma_{\mathrm{warm}}$) keep curvature $\lambda_w(t)$ and two-batch curl $E_0(t)$ active, so Phase-1 finite-step stability pinches $\Delta\tau_2(a) \ll 1$ ($a_1 \approx \frac{1}{2}$): one SGD step splits incoming weights by only $\|w_1^+ - w_2^+\|_2 = \eta|2a_1 - 1|\,\|g_{\bar{w}}\|_2 = \eta\sqrt{2\Delta\tau_2}\|g_{\bar{w}}\|_2$, locking the two neurons together as a single effective unit ($\mathrm{stableRank}(M) \approx p_0$) while double suppression fits $g_{\mathrm{coarse}}$ first. Once the coarse stage reaches CE margin $\gamma_0(t) \ge \bar{\gamma}_0 > 0$ at $t = T_0$, logistic/softmax saturation along coarse block-constant readout directions ($v_{\mathrm{coarse}}$) attenuates Fisher curvature by $e^{-\bar{\gamma}_0}$ (even while sibling fine classes remain unsplit, leaving fine-contrast gradients and curvature unattenuated), bounding $\lambda_w(t) \le e^{-\bar{\gamma}_0}\bar{\lambda}_w$ and $E_0(t) \le e^{-2\bar{\gamma}_0}\bar{E}_0$ relative to the unattenuated ($p(1 - p) \mapsto 1$) reference envelopes $(\bar{\lambda}_w, \bar{E}_0)$. This lifts those reference $\tau_2$ ceilings by $e^{\bar{\gamma}_0}$ and $e^{2\bar{\gamma}_0/3}$ (noting $p(0)(1 - p(0)) = 1/4$), allowing off-symmetry seed asymmetry $a_1 \neq \frac{1}{2}$ to separate $w_1 \neq w_2$ into $F_{\pi_1} \setminus F_{\pi_0}$ and fit $g_{\mathrm{fine}}$ during $T_0 < t < T_1$---without degrading the already-saturated coarse margin. Under $100\%$ random labels, by contrast, coherent drift vanishes ($b_{\mathrm{coh}} = 0$, $g_{\mathrm{coarse}} = 0$), so Phase-0 cone alignment into a shared CC-fiber tube around $F_{\pi_0}$ never fires: units disperse directly along off-tube directions ($\|P_{F_{\pi_0}}^\perp \theta_t\|/\|\theta_t\| = \Theta(1)$) rather than forming a shared high-$\tau_k$ fiber, driving active Jacobian capacity $\|J_\theta\|_F^2$ and stacked sample-variation rank $\mathrm{stableRank}(V_{\mathrm{mem}})$ directly into $\Omega(n)$ memorization.

\subsubsection{Law~I: Capacity Gating}

We first quantify how small excess tension $\Delta\tau_k(a) = \tau_k(a) - \frac{1}{k}$
bounds both single-step transverse escape from $F_{\pi_s}$ and the effective
capacity $\mathrm{stableRank}(M)$ at arbitrary network width.

\begin{theorem}[Capacity Gating by Cancellation Tension]
\label{thm:5-1}
Let $F_{\pi_s} = \mathrm{Fix}(S_{\pi_s}) \subset \mathbb{R}^P$ be a stage-$s$
Kronecker symmetry subspace of width-independent dimension
$p_s := \dim F_{\pi_s}$, and let $a \in \mathcal{A}_k$ ($k \ge 2$) have excess
tension $\Delta\tau_k(a) := \tau_k(a) - \frac{1}{k} = \|a - a^{\mathrm{K}}\|_2^2$
for readout $V = (v_1, \dots, v_k)$ summing to $v_{\mathrm{out}} := \sum_{j=1}^k v_j$.
\begin{enumerate}[label=\textup{(\arabic*)},leftmargin=2em]
  \item Under one plain SGD step on the CC fiber with narrow gradient $g_{\bar{w}}$,
  \begin{equation}
  \mathrm{dist}(W^+, F_{\pi_s})^2 \;=\; \eta^2\Delta\tau_k(a)\,\|g_{\bar{w}}\|_2^2,
  \qquad
  \mathrm{dist}(V, F_{\pi_s})^2 \;\le\; \|v_{\mathrm{out}}\|_2^2\,\Delta\tau_k(a).
  \end{equation}
  \item If $M = M_\parallel + M_\perp$ with $\mathrm{col}(M_\parallel) \subseteq S_{\mathrm{coh}}$ ($\dim S_{\mathrm{coh}} = p_s$), $\mathrm{col}(M_\perp) \subseteq S_{\mathrm{coh}}^\perp$, and $\|M_\parallel\|_{\mathrm{op}} > 0$,
  \begin{equation}
  \mathrm{stableRank}(M) \;:=\; \frac{\|M\|_F^2}{\|M\|_{\mathrm{op}}^2}
  \;\le\; p_s + \frac{\|M_\perp\|_F^2}{\|M_\parallel\|_{\mathrm{op}}^2}.
  \end{equation}
\end{enumerate}
\end{theorem}

\begin{proof}[Proof sketch]
For~(1), the incoming update splits unit $j$ by
$w_j^+ - \bar{w}^+ = -\eta(a_j - \frac{1}{k}) g_{\bar{w}}$, whose squared norm
summed over $j$ equals $\eta^2\|a - a^{\mathrm{K}}\|_2^2\|g_{\bar{w}}\|_2^2 = \eta^2\Delta\tau_k(a)\|g_{\bar{w}}\|_2^2$.
For~(2), orthogonality gives $\|M\|_F^2 = \|M_\parallel\|_F^2 + \|M_\perp\|_F^2$
and $\|M\|_{\mathrm{op}} \ge \|M_\parallel\|_{\mathrm{op}}$; since
$\mathrm{rank}(M_\parallel) \le p_s$, $\|M_\parallel\|_F^2 \le p_s\|M_\parallel\|_{\mathrm{op}}^2$,
and dividing by $\|M\|_{\mathrm{op}}^2$ yields the bound.
\end{proof}

\paragraph{Tubular confinement versus memorization rank blowup.}
Whenever $\Delta\tau_k(a) \le \Delta_\tau(\eta)$, part~(1) keeps trajectories
inside an explicit tubular neighborhood of $F_{\pi_s}$ over finite horizons
(growing linearly in $t\sqrt{\Delta_\tau}$ for ReLU on active cones and via
discrete Gr\"onwall with $L_{\sigma'} = \frac{4}{3\sqrt{3}}$ for $\tanh$). In
that tube, $\|M_\perp\|_F = O(\sqrt{\Delta_\tau(\eta)} + \varepsilon_M)$ keeps
$\mathrm{stableRank}(M) \approx p_s$ independently of $W$ and $n$ even when
generic perturbations make algebraic $\mathrm{rank}(M)$ full (on $F_{\pi_s}$
itself, $\mathrm{rank}(M) \le p_s$).

\begin{proposition}
\label{prop:5-1-mem-jump}
Whereas the single-input Cross-Hessian $M(x, \theta) \in \mathbb{R}^{P \times d_{\mathrm{in}}}$
satisfies $\mathrm{rank}(M) \le d_{\mathrm{in}}$ and stays pinched at
$\mathrm{stableRank}(M) \approx p_s$ during coherent stages, let
$V_{\mathrm{mem}} := [v_{\mathrm{mem}}(1), \dots, v_{\mathrm{mem}}(n)] \in \mathbb{R}^{P \times n}$
($P \ge n$) denote the distinct $n$-sample stacked memorization
Jacobian/gradient-variation matrix collecting sample-indexed columns across $n$
memorized examples (so its column dimension $n$ is never conflated with that of
single-input $M(x, \theta) \in \mathbb{R}^{P \times d_{\mathrm{in}}}$ when
$n > d_{\mathrm{in}}$), with $v_{\mathrm{mem}}(i) = p_i + s_i$,
pairwise-orthogonal private vectors
$p_i \perp p_j$ ($i \neq j$), $p_i \perp s_j$,
$0 < D_{\min} \le \|p_i\|^2 \le D_{\max}$, $\|s_i\| \le B_{\mathrm{sh}}$, and
$D_{\max} + n B_{\mathrm{sh}}^2 \le \frac{3}{2} D_{\min}$. Then
\begin{equation}
\mathrm{rank}(V_{\mathrm{mem}}) \;=\; n, \qquad
\mathrm{stableRank}(V_{\mathrm{mem}}) \;\ge\; \frac{2}{3}\, n.
\end{equation}
\end{proposition}

\subsubsection{How Cancellation Tension Controls Expressive Capacity (\texorpdfstring{$a > 1/2$}{a > 1/2})}
\label{sec:ch5-expressivity}

A natural question raised by Theorem~\ref{thm:5-1} is how $\tau_k$ controls the expressive power of the represented function class. Consider a two-copy readout split $(a, 1 - a) \in \mathcal{A}_2$ with $a > \frac{1}{2}$ arbitrarily close to $\frac{1}{2}$---for instance $(0.51, 0.49)$, where $\tau_2(a) = a^2 + (1 - a)^2 \approx \frac{1}{2}$ yet $a \neq 1 - a$. Why does $a > \frac{1}{2}$ not immediately endow the network with two independent hidden representations outside $F_{\pi_s}$?

\paragraph{Static ambient space versus dynamic tubular confinement.}
Crucially, $\tau_k$ does \emph{not} act as a static global constraint over all of $\mathbb{R}^P$: if incoming directions $w_1, w_2$ were already angularly separated ($\cos(w_1, w_2) \ll 1$), even near-balanced weights $(0.51, 0.49)$ would express two independent features $0.51\,\sigma(w_1^\top x) + 0.49\,\sigma(w_2^\top x)$. Rather, $\tau_k$ gates functional expressivity \emph{dynamically along the stage-$s$ tubular trajectory}. Expanding the two-unit block around the midpoint $\bar{w} := \frac{1}{2}(w_1 + w_2)$ with split $\Delta w := w_1 - w_2$ ($\|\Delta w\|_2 =: \varepsilon_{\mathrm{tube}} \ll 1$) gives
\begin{equation}
\label{eq:ch5-asymmetry-jet}
a\,\sigma(w_1^\top x) + (1 - a)\,\sigma(w_2^\top x)
\;=\; \sigma(\bar{w}^\top x)
\;+\; \Bigl(a - \tfrac{1}{2}\Bigr)\bigl(\Delta w^\top x\bigr)\sigma'(\bar{w}^\top x)
\;+\; O(\varepsilon_{\mathrm{tube}}^2),
\end{equation}
where $\Delta\tau_2(a) = \tau_2(a) - \frac{1}{2} = 2(a - \frac{1}{2})^2$. Along the finite-step CE-SGD trajectory, three coupled mechanisms prevent slight asymmetry $a > \frac{1}{2}$ from prematurely unlocking a second feature:
\begin{enumerate}[label=\textup{(\arabic*)},leftmargin=2.2em,itemsep=3pt]
  \item \textbf{Same-sign co-alignment ($\tau_2(a) < 1 \iff 0 < a < 1$).} For $\tau_2(a) < 1$, $a$ and $1 - a$ share the same sign: coherent drift $B_s$ pulls $w_1, w_2$ along $\hat{B}_s$ ($\cos(w_1, w_2) \approx 1$) at norm ratio $a : (1 - a)$, collapsing $\mathrm{ReLU}$ copies onto one unit and keeping $\tanh$ copies a rank-$1$ ridge of $\hat{B}_s^\top x$.
  \item \textbf{Exclusion of dipole fabrication ($\tau_2(a) \ll \varepsilon_{\mathrm{tube}}^{-2}$).} By~\eqref{eq:ch5-asymmetry-jet}, forming a $\Theta(1)$ transverse feature inside the tube requires $|a - \frac{1}{2}|\,\varepsilon_{\mathrm{tube}} = \Theta(1)$---an opposite-sign dipole ($a \gg 1, 1 - a \ll 0$) with $\tau_2(a) = \Omega(\varepsilon_{\mathrm{tube}}^{-2}) \gg 1$, ruled out at finite $\eta$.
  \item \textbf{Post-saturation seed conversion ($t > T_s$).} Once stage-$s$ margins reach $\gamma_s \ge \gamma_0$ and cross-entropy attenuates $B_s$ by $e^{-\gamma_0}$, the $\tau_2$ ceiling lifts and $a - \frac{1}{2} > 0$ unpins from $\hat{B}_s$, letting unsaturated $B_{s+1}$ open the angle between $w_1$ and $w_2$ into independent features in $F_{\pi_{s+1}} \setminus F_{\pi_s}$.
\end{enumerate}

\subsubsection{Law~II: Dynamic Relaxation and Stage Splitting}

To state the dynamic relaxation law cleanly at arbitrary depth $L \ge 1$, fix a
layer $\ell \in \{1, \dots, L\}$ and copy multiplicity $k \ge 2$ on a
hierarchical block Laplacian $G$ with discrete intra-valley Poincar\'e spectral gap
$\lambda_{\mathrm{in}} > 0$ (Section~\ref{sec:ch4}) and stage-$s$ mini-batch
size $m_s \ge 1$. Write $\beta^{(\ell, t)}$ for the coherent backpropagated
signal along the coarse valley direction at step $t$ (with initial value
$\beta_0^{(\ell)} > 0$), $B_s$ for the coherent stage-$s$ block gradient component
(Section~\ref{sec:ch4}), $M_b$ for the Cross-Hessian restricted to block $b$,
$\bar{A}_s := m_s^{-1}\sum_{r=1}^{m_s} a_r$ for the mean-zero within-block
residual gradient, $S_t := \lambda_{\max}(H^{\mathrm{GN}}(\theta_t))$ for the
top Gauss--Newton eigenvalue,
\begin{equation}
E_0^{(\ell)}(t) \;:=\; \bigl\|H_w^{\mathrm{GN}}(B_2)\,g_{w,1} - H_w^{\mathrm{GN}}(B_1)\,g_{w,2}\bigr\|_2^2
\end{equation}
for the narrow base holonomy energy at layer $\ell$,
$(\bar{\lambda}_w^{(\ell)}, \bar{E}_0^{(\ell)})$ for the unattenuated
($p(1 - p) \mapsto 1$) Jacobian reference envelopes, $C_{\mathrm{ov}}^{(\ell)} \ge 0$
for the post-EoS excursion tolerance ($C_{\mathrm{ov}}^{(\ell)} = 0$ on exact
aligned $\mathcal{A}_k$), and $C_{\max}^{(\ell)}$ for the bounded-displacement
commutator ceiling across the non-catapult step-size window
$0 < \eta < \eta_{\mathrm{cat}}$ (above which excessive $\eta \ge \eta_{\mathrm{cat}}$
escapes the local tubular envelope and diverges). Let $\gamma_s(t)$ denote the
stage-$s$ classification margin at step $t$, $\delta_{s+1}(t) := \|P_{F_{\pi_{s+1}} \cap F_{\pi_s}^\perp}(\theta_t)\|_2$ for the transverse splitting amplitude (initialized with asymmetric seed $\delta_{s+1}(0) > 0$ at $t = 0$), and $\varepsilon_{\mathrm{ret}} \in (0, \gamma_\star)$ for the margin-retention tolerance.
Connecting to Section~\ref{sec:ch4}, identify $U_0 := F_{\pi_0}$ as the coarsest Kronecker subspace, $W_{\mathrm{graph}} := W_U$ as the finite-pool affinity graph on $n_{\mathrm{pool}} := N$ examples with mini-batch size $m_b = m_s \ge 1$, and $r_{\mathrm{loc}}(\theta_0)$ as the local radius at $\theta_0$ relative to the sub-EoS radius $r_{\mathrm{EoS}}$ (with initial tube offset $\delta_{\mathrm{tube}}(0)$ and transverse seed $\delta_{\mathrm{init},s} > 0$). For each stage $s \in \{0, \dots, K-1\}$ (out of $C$ classes with coarse block $S \subset \{1, \dots, C\}$ and off-block readout contrast $\Delta_v$), let $\lambda_{w,s}$, $E_{\min,s} > 0$, $D_{\max,s}$, $L_{\mathrm{trans},s}$, $\kappa_{\mathrm{ret},s}$, and $M_{\mathrm{buf},s}$ denote the stage-$s$ narrow curvature bound, holonomy floor, one-step displacement ceiling, transverse Lipschitz constant, retention interference coefficient, and target margin buffer; let $C_{\mathrm{dir}}$, $M_{F,s}$ ($\|M_b\|_F \le M_{F,s}$), and $\beta_s$ denote the directional gradient factor, Cross-Hessian Frobenius bound, and coherent signal norm; let $N_s$ and $\delta_{\mathrm{stage}} \in (0, 1]$ denote the stage-$s$ step budget and per-stage Azuma--Hoeffding failure probability; and let $\Delta_{\mathrm{res}}, C_T, G_w$ denote the $C^{1,1}$ Taylor remainder, curvature-Taylor, and narrow-gradient bounds of Remark~\ref{rem:ch3-tau-pinch}.

\begin{assumption}[Standing Domain, Initialization, and Step-Size Premises]
\label{assump:5-2}
Over concrete finite-width $\mathrm{ReLU}$/$\tanh$ networks trained by vanilla CE-SGD under a point-local Kronecker stage specification (imposing zero trajectory recurrences over $t \in \mathbb{N}$), Theorem~\ref{thm:5-2} rests on four standing assumptions:
\begin{enumerate}[label=\textup{(\roman*)},leftmargin=2em,itemsep=2pt]
  \item \emph{Mild step size:} $0 < \eta < \eta_{\mathrm{cat}}$ below the explicit Sub-EoS ($\eta_{\mathrm{cat}}\lambda_{w,s} \le 2$), transverse-seed ($\eta_{\mathrm{cat}}L_{\mathrm{trans},s} \le 1$), and cross-stage retention ($\eta_{\mathrm{cat}}\kappa_{\mathrm{ret},s} \le M_{\mathrm{buf},s}$) cutoffs.
  \item \emph{Distinct mini-batches:} finite-pool mini-batches ($n_{\mathrm{pool}} \ge 2$, $m_b \ge 1$) with uniform product measure and active holonomy floor $E_{\min,s} > 0$ dominating Sub-EoS displacement ($64k^2 D_{\max,s}^2 < (1 - \frac{1}{k})\eta^4 E_{\min,s}$).
  \item \emph{Small asymmetric initialization:} at $t = 0$, $r_{\mathrm{loc}}(\theta_0) < r_{\mathrm{EoS}}$, $\|P_{U_0}^\perp \theta_0\|_2 \le \delta_{\mathrm{tube}}(0)$, $\tau_k$ starts unpinched, and transverse seeds satisfy $\delta_{\mathrm{init},s} > 0$.
  \item \emph{Discrete data Laplacian and SNR:} data graph $W_{\mathrm{graph}}$ has spectral gap $\lambda_{\mathrm{in}} > 0$ (zero continuum smoothness needed), SNR $\beta_s \ge 2 C_{\mathrm{dir}}\sqrt{M_{F,s}^2/(\lambda_{\mathrm{in}} m_b)}$, stage budgets $N_s$ meeting Azuma--Hoeffding failure budget $\delta_{\mathrm{stage}} \in (0, 1]$, and $1/n_{\mathrm{pool}}$ private dilution.
\end{enumerate}
(Under~\textup{(i)--(iv)}, orthogonal-complement holonomy projection onto $F_{\pi_s}^\perp$ eliminates any fixed ball center, concrete $\mathrm{ReLU}$ kink-slab and $\tanh$ quadratic symmetric-split interference bounds discharge $\kappa_{\mathrm{ret},s}$ and notch retention, multiclass sibling-unsplit coarse Softmax Hessian attenuation unlocks finer stages, and adapted Azuma--Hoeffding concentration plus Pythagorean handoff discharge $T_{\mathrm{total}} < T_{\mathrm{mem}}$ at probability $\ge 1 - \delta_{\mathrm{stage}}$ per stage, and $\ge 1 - K\delta_{\mathrm{stage}}$ jointly across all $K$ stages by a union bound.)
\end{assumption}

\begin{theorem}[Dynamic Relaxation of Cancellation Tension and Stage Splitting]
\label{thm:5-2}
Consider an $L$-layer $\mathrm{ReLU}$ or $\tanh$ network ($L \ge 1$) trained by plain finite-step
mini-batch CE-SGD under Assumption~\ref{assump:5-2} on $W_{\mathrm{graph}}$ with refining
subspaces $F_{\pi_0} \subseteq F_{\pi_1} \subseteq \dots \subseteq F_{\pi_{K-1}}$
($K \ge 1$) and uniform finite-pool mini-batch sampling.
\begin{enumerate}[label=\textup{(\arabic*)},leftmargin=2em]
  \item \emph{Phase-0 alignment and double suppression:} After Phase-0 ($0 \le t \le T_{\mathrm{warm}}$) aligns units into the $\gamma_{\mathrm{target}}$-cone, coherent signal persists at $\beta^{(\ell,t)} \ge \beta_0^{(\ell)}/2 > 0$ over $1 \le t < T_{\mathrm{coh}}$, while $\mathbb{E}[\|\bar{A}_s\|_2^2] \le (\lambda_{\mathrm{in}} m_b)^{-1}\mathbb{E}[\|M_b\|_F^2]$.
  \item \emph{Pinch:} Under $S_t \le 2/\eta + C_{\mathrm{ov}}$, normal holonomy $\eta^4\tau_k^2(\tau_k - \frac{1}{k})E_0$, and Taylor validity $\Delta_{\mathrm{res}} + C_T\eta\tau_k G_w^2 \le \frac{1}{2}\sqrt{E_0}$,
  $\tau_k(a) - \frac{1}{k} \le \min\bigl(\frac{2 + \eta C_{\mathrm{ov}}}{\eta\lambda_w(t)} - \frac{1}{k},\; (4 C_{\max}/(\eta^4 E_0(t)))^{1/3},\; 4 k^2 C_{\max}/(\eta^4 E_0(t))\bigr)$.
  \item \emph{CE release and hitting:} For margin $\ge \gamma_0 > 0$, coarse readout curvature decays as $(C - |S|)e^{-\gamma_0}\Delta_v^2$ while fine contrast stays active; hitting $\gamma_0$ and retaining $\gamma_s \ge M_{\mathrm{buf},s} - \eta\kappa_{\mathrm{ret},s} > 0$ before $T_{\mathrm{mem}}$ holds with prob.\ $\ge 1 - \delta_{\mathrm{stage}}$ ($\ge 1 - K\delta_{\mathrm{stage}}$ jointly).
\end{enumerate}
\end{theorem}

\begin{proof}[Proof sketch]
For~(1), Phase-0 cone alignment brings units to $r_{\mathrm{act}}$; pushing discrete graph gap $\lambda_{\mathrm{in}}$ forward along $1$-Lipschitz layers with an anisotropic $(B_\ell, 1/L)$-bootstrap bounds amplification by $(1 + 1/L)^L \le e$, and orthogonal zero-mean block residuals combine with the discrete graph Poincar\'e bound (Theorem~\ref{thm:4-1}) to yield $\mathbb{E}[\|\bar{A}_s\|_2^2] \le (\lambda_{\mathrm{in}} m_b)^{-1}\mathbb{E}[\|M_b\|_F^2]$.
For~(2), combining $\tau_k \lambda_w \le 2/\eta + C_{\mathrm{ov}}$ with normal-projected holonomy on $F_{\pi_s}^\perp$ gives both the cubic $O(\eta^{-4/3})$ and linear $O(\eta^{-4})$ bounds at fixed $C_{\max}$ (Remark~\ref{rem:ch3-tau-pinch}) under explicit $C^{1,1}$ Taylor validity on fixed $\mathrm{ReLU}$ gate cells (Table~\ref{tab:ch5-large-step-comparison}).
For~(3), coarse block-constant readout attenuation $(C - |S|)e^{-\gamma_0}\Delta_v^2$ leaves sibling contrast $1$ and curvature $2p_y$ active; concrete $\mathrm{ReLU}$ kink-slab and $\tanh$ quadratic symmetric-split bounds discharge $\kappa_{\mathrm{ret},s}$ and notch retention, while adapted finite-horizon Azuma--Hoeffding concentration plus $1/n_{\mathrm{pool}}$ private dilution establish stage margin hitting with probability $\ge 1 - \delta_{\mathrm{stage}}$ per stage (and $\ge 1 - K\delta_{\mathrm{stage}}$ jointly across $K$ stages by a union bound) before $T_{\mathrm{mem}}$. Full derivations are given in Appendix~\ref{app:label-noise}.
\end{proof}

\begin{table}[ht]
\centering
\small
\renewcommand{\arraystretch}{1.35}
\caption{Step-size regimes and upper bounds on excess Cancellation Tension $\tau_k(a) - 1/k$ across $0 < \eta < \eta_{\mathrm{cat}}$ (Theorem~\ref{thm:5-2}(2)), where $\eta_{\mathrm{cross}}$ marks the crossover between EoS $O(\eta^{-1})$ and fixed-$C_{\max}$ holonomy $O(\eta^{-4/3})$ ceilings (under $C_{\max} \propto \eta^2$ step-coupled displacement, row~(c) scales as $O(\eta^{-2/3})$); as CE saturation attenuates $\lambda_w(t)$ and $E_0(t)$, both finite-$\eta$ ceilings relax.}
\label{tab:ch5-large-step-comparison}
\begin{tabular}{@{}>{\raggedright\arraybackslash}p{0.40\textwidth}cc@{}}
\toprule
Step-Size Regime & Upper Bound on $\tau_k(a) - 1/k$ & Scaling \\
\midrule
(a) Gradient flow ($\eta \to 0$) & $\infty$ & --- \\
\addlinespace[3pt]
(b) Dynamic EoS / EoS-scaled curl ($0 < \eta < \eta_{\mathrm{cat}}$) & $\dfrac{2 + \eta C_{\mathrm{ov}}}{\eta\,\lambda_w(t)} - \dfrac{1}{k}$ & $O(\eta^{-1})$ \\
\addlinespace[5pt]
(c) Taylor-valid holonomy ($\eta_{\mathrm{cross}} < \eta < \eta_{\mathrm{cat}}$) & $\min\!\Bigl(\Bigl(\dfrac{4 C_{\max}}{\eta^4 E_0(t)}\Bigr)^{1/3},\; \dfrac{4 k^2 C_{\max}}{\eta^4 E_0(t)}\Bigr)$ & $O(\eta^{-4/3}) / O(\eta^{-4})$ \\
\addlinespace[3pt]
(d) Super-EoS catapult ($\eta \ge \eta_{\mathrm{cat}}$) & Tubular escape / divergence & --- \\
\bottomrule
\end{tabular}
\end{table}

\subsubsection{End-to-End Ratchet and Sharp Converses}

Notice from Tables~\ref{tab:mechanism-vs-batch} and~\ref{tab:ch5-large-step-comparison}
that once a trajectory reaches $2/\eta$, the $O(\eta^{-1})$ EoS ceiling~(b)
alone suffices for minimal logical closure (even in full-batch GD), while
discrete holonomy~(c) closes practical mini-batch SGD---compressing $\tau_k$
even in sub-EoS regimes ($\lambda_{\max} < 2/\eta$) whenever $E_0(t) > 0$ and
ensuring without SDE postulates that mini-batch fluctuations penalize
off-stratum tension while cancelling by $\lambda_{\mathrm{in}}^{-1}$ inside
$\mathcal{L}_U$ valleys.
Chaining Law~I (capacity gating, Theorem~\ref{thm:5-1}) with Law~II (dynamic relaxation
and cross-entropy retention, Theorem~\ref{thm:5-2}) yields an
irreversible coarse-to-fine ratchet across $F_{\pi_0} \to F_{\pi_1} \to \dots$ (Figure~\ref{fig:coherent-mechanism}).

\begin{corollary}[Coherent Fitting Process]
\label{thm:5-3}
Under Theorems~\ref{thm:5-1} and~\ref{thm:5-2}, plain finite-step
mini-batch Cross-Entropy SGD on hierarchical data ($\lambda_{\mathrm{in}} > 0$)
inside the Goldilocks window $\eta \in [\eta_{\min}, \eta_{\max}]$ progresses
through ordered stages $0 < T_0 < \dots < T_{K-1} < T_{\mathrm{mem}}$ with high
probability $\ge 1 - \delta$ ($\delta := K\delta_{\mathrm{stage}}$, combining per-stage probabilities $\ge 1 - \delta_{\mathrm{stage}}$ by a union bound) across all $K$ stages: after Phase-0 alignment,
$E_0(t)$ and $\lambda_w(t)$ pinch $\tau_k$ close to $1/k$, confining
$\mathrm{stableRank}(M) \approx p_s$ independently of width $W$; double
suppression solves each coarse stage ahead of $1/n_{\mathrm{pool}}$-diluted
memorization, and CE saturation relaxes the $\tau_k$ ceiling to unlock
$F_{\pi_s} \to F_{\pi_{s+1}}$ without degrading prior margins.
\end{corollary}

The extension of Corollary~\ref{thm:5-3} to corrupted labels below the critical
noise threshold $0 \le \rho < \rho_{\mathrm{crit}} < 1/2$ is given in
Appendix~\ref{app:label-noise}.

\begin{remark}[Multi-block tension vector and Euclidean vs.\ Fisher geometry]
\label{rem:ch5-multi-tau-metric}
Cancellation Tension is a layer- and block-indexed vector
$\{\tau_{|B|}(V^{(\ell, B)})\}_{\ell, B}$ rather than a single global scalar:
EoS and discrete holonomy cap $\max_{\ell, B}\tau_{|B|}$ simultaneously, while
blocks aligned with coarser data valleys saturate earlier and relax their
ceilings first. Furthermore, discrete holonomy $[T_{B_1}, T_{B_2}]$ is measured
in the Euclidean parameter metric $I$---matching plain SGD and remaining
well-defined on singular fibers $\mathcal{F}(f)$ where the Fisher metric
degenerates---while the non-commuting operators $H_{B_1}, H_{B_2}$ inside the
commutator are the per-batch Gauss--Newton / Fisher matrices
$J_B^\top \mathrm{diag}(p(1-p)) J_B$.
\end{remark}

\paragraph{Why random labels memorize without generalizing and sharp converses.}
The two-theorem mechanism above explains directly why the same
over-parameterized network and SGD optimizer memorize $100\%$ random labels
without opening a generalization window, and why removing any single structural
pillar breaks the process.

\begin{proposition}
\label{prop:ch5-converses}
Removing any pillar of Theorems~\ref{thm:5-1} and~\ref{thm:5-2} breaks coherent
fitting:
\begin{enumerate}[label=\textup{(\roman*)},leftmargin=2em]
  \item \emph{Random labels ($\rho = 1/2$):} Coherent signal vanishes at every
  depth ($\beta^{(\ell, 0)} = 0$, $B_s \equiv 0$) \cite{arXiv:1611.03530}; no coarse stage
  saturates, $\tau_k$ never releases in stages, and only memorization remains
  ($\mathrm{rank}(V_{\mathrm{mem}}) = n$, $\mathrm{stableRank}(V_{\mathrm{mem}}) \ge \frac{2}{3}n$).
  \item \emph{Squared loss ($\ell_{\mathrm{sq}}'' \equiv 1$):} Constant
  curvature eliminates exponential margin saturation, preventing clean
  coarse-to-fine handover to $F_{\pi_{s+1}}$.
  \item \emph{Zero transverse seed or lookup:} If $\theta(0) \in F_{\pi_s}$
  identically ($\varepsilon_0 = 0$), equivariant SGD stays trapped in
  $F_{\pi_s}$ forever; prime widths admit no global equi-cardinal divisor chain without partial-unit or zero-padded strata $F_\pi$ (Section~\ref{sec:ch1}), and orthogonal
  lookup has zero linearized commutator.
  \item \emph{Cross-Hessian misalignment:} For data spectrum
  $u = (K_{\mathrm{bp}}, 1)^\top$ (ratio $K_{\mathrm{bp}} > 1$), mode-swapping
  $M_{\mathrm{mis}} = \bigl(\begin{smallmatrix} 0 & 1 \\ 1 & 0 \end{smallmatrix}\bigr)$
  lowers $u^\top M_{\mathrm{mis}} u = 2K_{\mathrm{bp}} < K_{\mathrm{bp}}^2 + 1 = u^\top I_2 u$,
  delaying margin crossing ($T_{\mathrm{al}} < T_{\mathrm{mis}}$ for aligned vs.\ misaligned horizons).
  \item \emph{Continuous limit ($\eta \to 0$):} Both $\tau_k$ ceilings diverge
  (Table~\ref{tab:ch5-large-step-comparison}), allowing high-tension copies to
  reverse the ordering ($T_{\mathrm{mem}} < T_{\mathrm{fit}}$); hence
  $\eta \ge \eta_{\min} > 0$ is necessary.
\end{enumerate}
\end{proposition}

\clearpage
\section{Empirical Verification}
\label{sec:exp-main}
\suppressfloats[t]
\label{sec:experiments}

\begin{figure}[t]
\centering
\includegraphics[width=0.96\textwidth]{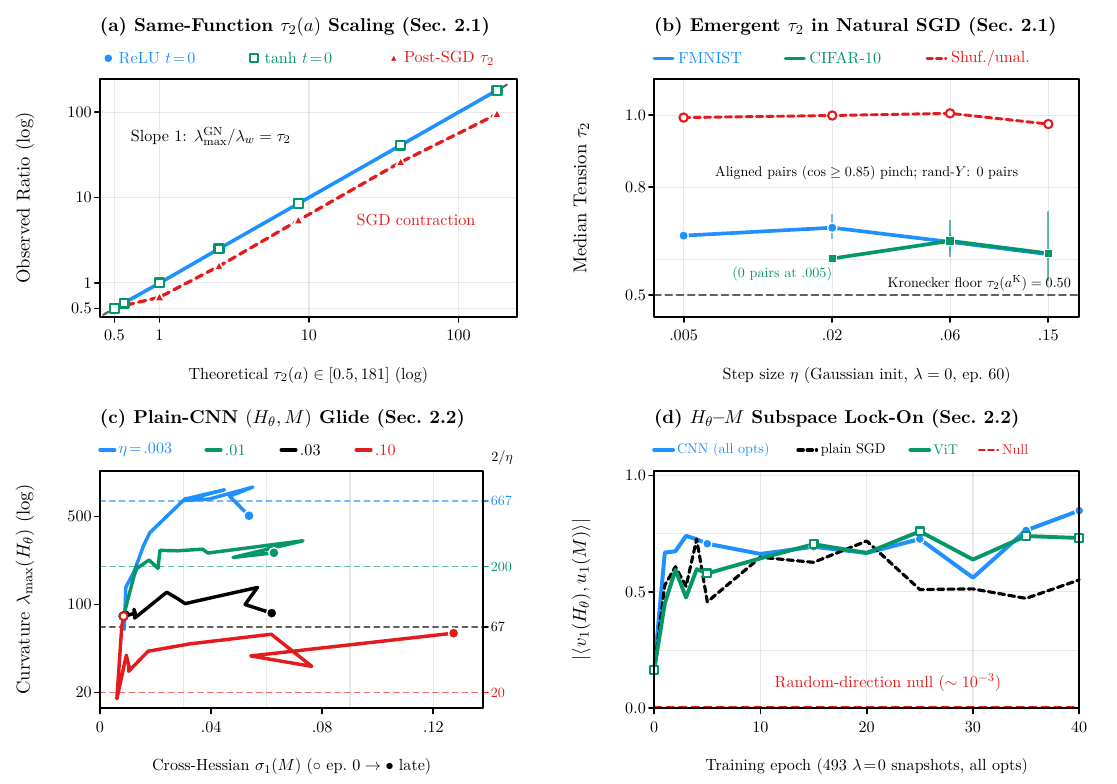}
\caption{Function-preserving fiber scaling and dynamical alignment ($\lambda = 0$, Sections~\ref{sec:ch1}--\ref{sec:ch2}). \textbf{(a)}~Exact slope-$1$ initial curvature scaling with $\tau_2(a)$ along $\mathcal{A}_2$ and subsequent contraction under plain SGD. \textbf{(b)}~Spontaneous $\tau_2$ contraction toward $0.50$ among aligned filter pairs in Gaussian-initialized plain CNNs. \textbf{(c)}~Edge-of-Stability curvature stratification and rightward Cross-Hessian glide on CIFAR-10. \textbf{(d)}~Dominant Hessian--Cross-Hessian singular-vector alignment $|\langle v_1(H_\theta), u_1(M)\rangle|$ versus random-direction baseline.}
\label{fig:empirical}
\end{figure}

We test the structural predictions of Sections~\ref{sec:ch1}--\ref{sec:ch5} on strictly sample-additive architectures without cross-sample normalization---fully connected MLPs and plain CNNs omitting all normalization layers and skip connections, alongside compact Pre-LN Vision Transformers retaining per-token LayerNorm and residual skip connections with $\mathrm{ReLU}$ feed-forward blocks---under vanilla cross-entropy SGD ($\lambda = 0$, zero momentum unless explicitly varied as an optimizer contrast) and fixed pointwise input scaling $x \mapsto 2x - 1$ (using no global dataset mean, variance, or whitening). Every experiment includes deterministic negative controls: exact zero holonomy on identical batches ($B_1 = B_2 \implies [T_{B_1}, T_{B_2}] = 0$), iso-functional logit matching along cancellation fibers, unaligned or shuffled neuron pairs, and randomized label assignments. Figure~\ref{fig:empirical} summarizes fiber scaling and subspace alignment; Figures~\ref{fig:empirical-regimes}--\ref{fig:exp-bridge-deep} cover intra- versus inter-valley holonomy and multiscale Laplacian geometry; Figure~\ref{fig:two-law-converses} evaluates the two-timescale ratchet and its finite-step converses; Figure~\ref{fig:exp-extensions} tests mini-batch cancellation, active-memorization capacity expansion, and the epoch-free memorization phase portrait; Figure~\ref{fig:exp-fulldata} evaluates deeper architectures across full benchmarks; and Table~\ref{tab:empirical-summary} summarizes all settings and scope boundaries (protocols in Appendix~\ref{app:experiments}).

\subsection{Cancellation-Fiber Scaling and Emergent \texorpdfstring{$\tau_2$}{tau\_2}}
\label{sec:exp-pillar1}

To isolate Cancellation Tension $\tau_2(a)$ while holding the represented function strictly fixed (Lemma~\ref{lem:ch1-tau-scaling} and Theorems~\ref{thm:ch1-eos-compactification}--\ref{thm:ch1-deriving-k}), we embed warm-started narrow $\mathrm{ReLU}$ and $\tanh$ networks on CIFAR-10 and FashionMNIST along the two-copy affine fiber $\mathcal{A}_2$ across $\tau_2(a) \in [0.50, 181.0]$, alongside full zero-padding $(v_2, w_2) = (0, 0)$, and continue plain CE-SGD ($\eta = 0.05, \lambda = 0$). At embedding time, all points along $\mathcal{A}_2$ represent the exact same logit map up to single-precision roundoff ($\max_x |\Delta f(x)| \le 4.1 \times 10^{-5}$), yet gradient energy, top Gauss--Newton curvature, and Cross-Hessian Frobenius energy scale linearly with $\tau_2(a)$ over $2.5$ orders of magnitude for both $\mathrm{ReLU}$ and $\tanh$ without relying on positive homogeneity (Figure~\ref{fig:empirical}(a)).

Once SGD steps resume, each point along the fiber behaves as predicted: the symmetric Kronecker split $a^{\mathrm{K}} = (\tfrac{1}{2}, \tfrac{1}{2})$ remains invariant ($\tau_2 = 0.500$), full $(0, 0)$ padding stays dormant ($\tau_2 = 1.000$), asymmetric output-only padding $a = (1, 0)$ relaxes to $\tau_2 \in [0.83, 0.92]$ by epoch~$1$ and contracts to $\tau_2 \in [0.60, 0.73]$ over $20$ epochs, and high-tension CIFAR-10 embeddings ($\tau_2 = 181.0$) contract $181.0 \to 27.8$ on the $\mathrm{ReLU}$ MLP ($181.0 \to 159.2$ on the $\mathrm{ReLU}$ CNN), whereas FashionMNIST $a = 10$ ($\tau_2 = 181.0$) breaches the linear stability ceiling via catapult divergence on $2$ of $3$ $\mathrm{ReLU}$ CNN seeds ($10/12$ runs across architectures complete).

Independently, when plain networks are trained directly from standard Gaussian initialization without manual fiber construction (Figure~\ref{fig:empirical}(b)), spontaneously aligned convolutional filter pairs ($\cos(w_j, w_\ell) \ge 0.85$) on FashionMNIST yield median $\tau_2$ values of $0.67, 0.69, 0.65, 0.61$ across $\eta \in \{0.005, 0.02, 0.06, 0.15\}$ (trending downward from $\eta \ge 0.02$), while on CIFAR-10 zero qualifying pairs occur at $\eta = 0.005$ (matching Figure~\ref{fig:empirical}(b)) and aligned pairs at $\eta \ge 0.02$ contract to median $\tau_2 \in [0.60, 0.65]$. Unaligned and shuffled controls remain near unity ($0.93\text{--}1.02$), and randomized labels produce no aligned pairs. Because strict pairwise cosine alignment is naturally sparse in high-dimensional input spaces, collective capacity compression in wide layers is carried jointly by the alignment-free subspace lower bound (Proposition~\ref{prop:ch1-generic-tubular}) and the Cross-Hessian stable-rank compression evaluated in Section~\ref{sec:exp-extensions}.

\subsection{Edge-of-Stability Stratification and Subspace Alignment}
\label{sec:exp-pillar2}

Settings~3 and~4 are single-seed ($N_{\mathrm{train}} = 16{,}384$ subsample) mechanistic probes of spectral alignment and valley holonomy, complemented by five-seed full-dataset Settings~11--12. Training a plain CNN on CIFAR-10 across four learning rates $\eta \in \{0.003, 0.01, 0.03, 0.10\}$ ($\lambda = 0$, zero momentum; Figure~\ref{fig:empirical}(c)) separates parameter-space curvature from input-space sensitivity. While the top Hessian eigenvalue $\lambda_{\max}(H_\theta)$ stratifies along the four stability ceilings $2/\eta \in \{667, 200, 67, 20\}$ ($506, 257, 85,$ and $59$, from $81$ at initialization), the leading Cross-Hessian singular value $\sigma_1(M)$ grows rightward by $6\times\text{--}15\times$ as held-out accuracy climbs to $51\%\text{--}72\%$. At the largest step size $\eta = 0.10$, curvature briefly reaches roughly $3 \times (2/\eta)$ before undergoing catapult divergence at epoch~$39$, directly illustrating the upper step-size cutoff $\eta_{\mathrm{cat}}$ of Assumption~(A1).

Across saved zero-weight-decay checkpoints of plain CNNs and compact ViTs on four image benchmarks (Figures~\ref{fig:empirical}(d) and~\ref{fig:exp-bridge-deep}(a)), the dominant Hessian eigenvector $v_1(H_\theta)$ and dominant Cross-Hessian left singular vector $u_1(M)$ align rapidly during plain SGD: $|\langle v_1(H_\theta), u_1(M)\rangle|$ rises from $0.16\text{--}0.17$ at initialization (versus $\sim 10^{-3}$ for random directions) to $0.55$ on plain CNN and $0.74$ on ViT by epoch~$40$, with Rayleigh ratios $u_1^\top H_\theta u_1 / \lambda_{\max}(H_\theta)$ reaching $0.76$ and $0.83$ and tracking the diagonal $u_1^\top H_\theta u_1 = \lambda_{\max}(H_\theta)$ up to the $2/\eta$ boundary (Proposition~\ref{prop:ch2-gn-bound}).

\begin{figure}[!t]
\centering
\includegraphics[width=0.98\textwidth]{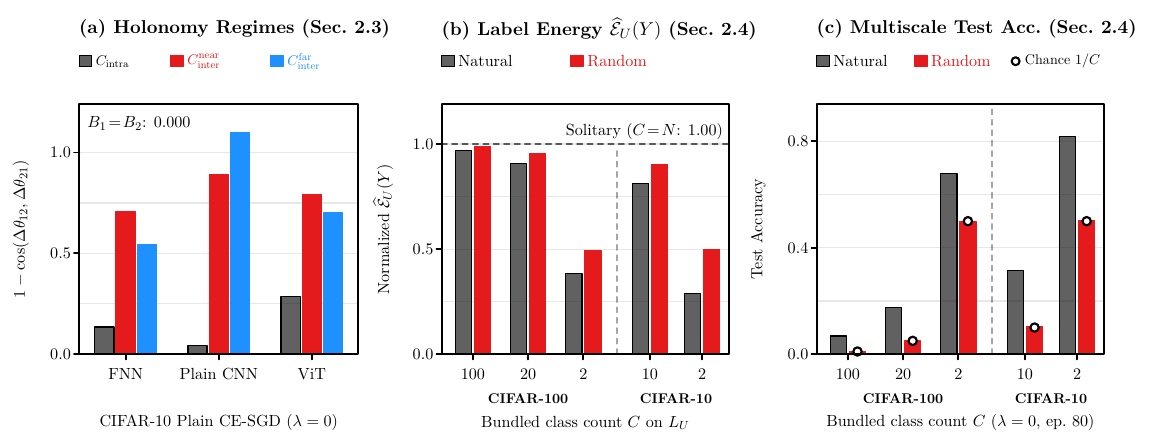}
\caption{Intra- versus inter-valley holonomy and multiscale Laplacian geometry ($\lambda = 0$, Sections~\ref{sec:ch3}--\ref{sec:ch4}). \textbf{(a)}~CIFAR-10 plain-SGD directional holonomy across MLP, plain CNN, and ViT ($B_1 = B_2$: $0.000$). \textbf{(b)}~Label Dirichlet energy $\widehat{\mathcal{E}}_U(Y)$ on a fixed $k$-NN graph Laplacian $L_U$ for natural (black) versus random (red) class bundling. \textbf{(c)}~Resulting multiscale test accuracy at epoch~$80$.}
\label{fig:empirical-regimes}
\end{figure}

\subsection{Discrete Holonomy Across Data Valleys}
\label{sec:exp-pillar3}

\begin{figure}[!t]
\centering
\includegraphics[width=0.98\textwidth]{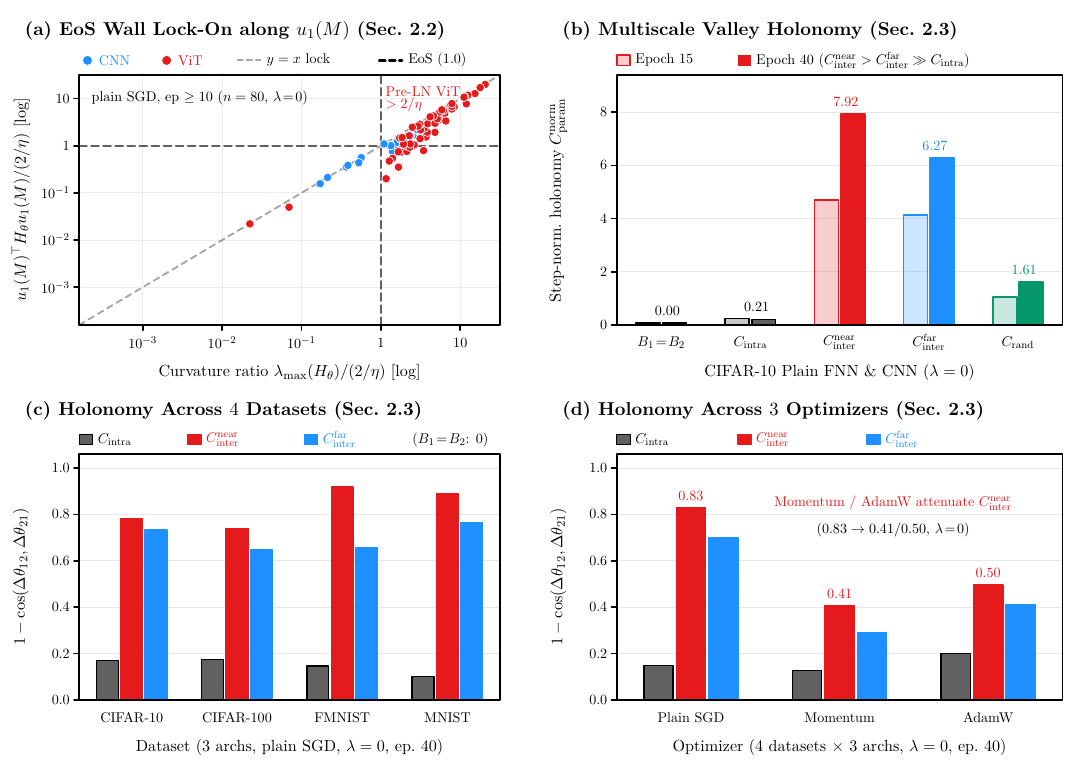}
\caption{Rayleigh curvature alignment and multiscale valley holonomy ($\lambda = 0$, Sections~\ref{sec:ch2}--\ref{sec:ch3}). \textbf{(a)}~Plain-SGD Rayleigh curvature along $u_1(M)$ tracks $\lambda_{\max}(H_\theta)$ up to $2/\eta$ (epochs $\ge 10$). \textbf{(b)}~Step-normalized holonomy across the CIFAR-10 valley hierarchy ($C_{\mathrm{inter}}^{\mathrm{near}} > C_{\mathrm{inter}}^{\mathrm{far}} \gg C_{\mathrm{intra}}$). \textbf{(c)}~Directional holonomy across four single-seed ($N_{\mathrm{train}} = 16{,}384$) benchmarks (CIFAR-10 superclass split and cross-class contrasts). \textbf{(d)}~Attenuation of $C_{\mathrm{inter}}^{\mathrm{near}}$ directional holonomy under momentum and adaptive optimizers.}
\label{fig:exp-bridge-deep}
\end{figure}

To test whether finite-step batch non-commutativity obeys the valley separation $C_{\mathrm{intra}} \ll C_{\mathrm{inter}}$ predicted in Sections~\ref{sec:ch3}--\ref{sec:ch4}, we measure two-batch parameter commutators $[T_{B_1}, T_{B_2}](\theta)$ in the single-seed ($N_{\mathrm{train}} = 16{,}384$) probe across MLPs, plain CNNs, and ViTs on CIFAR-10, CIFAR-100, FashionMNIST, and MNIST at $\lambda = 0$ (Figures~\ref{fig:empirical-regimes}(a) and~\ref{fig:exp-bridge-deep}(b)--(d)). Every identical-batch probe ($B_1 = B_2$) vanishes to machine precision ($0.000$).

Under plain SGD on CIFAR-10, directional non-commutativity $1 - \cos(\Delta\theta_{12}, \Delta\theta_{21})$ jumps sharply from intra-valley pairs ($C_{\mathrm{intra}}$: $0.04$ on CNN, $0.14$ on MLP, $0.28$ on ViT) to competing inter-valley pairs ($C_{\mathrm{inter}}^{\mathrm{near}}$: $0.89, 0.71,$ and $0.79$) while $\mathrm{stableRank}(M)$ remains compressed near $2.3\text{--}2.5$. Stratifying CIFAR-10 pairs across its multiscale semantic hierarchy on plain MLPs and CNNs (Figure~\ref{fig:exp-bridge-deep}(b)), step-normalized holonomy $C_{\mathrm{param}}^{\mathrm{norm}}$ stays suppressed within valleys ($C_{\mathrm{intra}} = 0.21$), peaks across sibling valleys within the same superclass ($C_{\mathrm{inter}}^{\mathrm{near}} = 7.92$), exceeds distant cross-superclass valleys ($C_{\mathrm{inter}}^{\mathrm{far}} = 6.27$), and drops under unstructured random labels ($C_{\mathrm{rand}} = 1.61$, where large raw gradients inflate unnormalized displacements without coherent directional competition). Semantic superclass stratification $C_{\mathrm{inter}}^{\mathrm{near}} > C_{\mathrm{inter}}^{\mathrm{far}} \gg C_{\mathrm{intra}}$ is evaluated specifically on CIFAR-10's coarse superclass split, whereas the other three benchmarks contrast random cross-class pairs against same-class batches ($C_{\mathrm{inter}} \gg C_{\mathrm{intra}}$; Figure~\ref{fig:exp-bridge-deep}(c)); adding momentum or adaptive preconditioning at $\lambda = 0$ attenuates inter-class directional curl by roughly half relative to plain SGD ($0.41$ for SGDM and $0.50$ for AdamW versus $0.83$ for plain SGD; Figure~\ref{fig:exp-bridge-deep}(d)).

\begin{figure}[!t]
\centering
\includegraphics[width=0.98\textwidth]{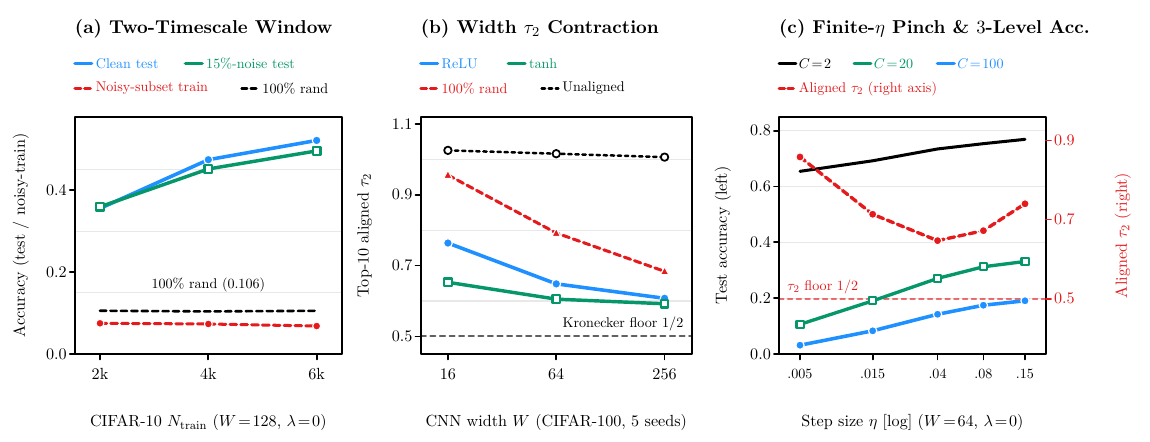}
\caption{Two-timescale coherent fitting and finite-step converses ($5$ seeds, $\lambda = 0$, Section~\ref{sec:ch5}). \textbf{(a)}~Pre-memorization CIFAR-10 window ($W = 128$, epoch~$60$): held-out accuracy rises with $N_{\mathrm{train}}$ under clean and $15\%$ noisy labels while the corrupted subset stays unmemorized ($6.9\%\text{--}7.5\%$) and $100\%$ random labels remain near chance ($10.6\%$). \textbf{(b)}~CIFAR-100 width sweep ($W \in \{16, 64, 256\}$): aligned $\tau_2$ contracts monotonically toward $1/2$ across $\mathrm{ReLU}$ and $\tanh$ plain CNNs relative to unaligned controls ($\approx 1.01$). \textbf{(c)}~Step-size converse ($\eta \in [0.005, 0.15]$, $W = 64$ $\mathrm{ReLU}$ CNN): near-flow $\eta = 0.005$ leaves $\tau_2 = 0.86$ and stalls $100$-class accuracy at $3.2\%$, whereas finite near-EoS step sizes contract $\tau_2$ to $0.65$ and unlock coarse-to-fine learning ($C = 2 > 20 > 100$).}
\label{fig:two-law-converses}
\end{figure}

\subsection{Multiscale Hierarchy, Two-Timescale Window, and Finite-Step Converses}
\label{sec:exp-pillar4}

Holding an unlabeled $N = 1000$ pixel-space $k$-NN graph Laplacian $(X, L_U)$ fixed while varying only the label assignment $Y$ across CIFAR-100 ($C \in \{100, 20, 2\}$) and CIFAR-10 ($C \in \{10, 2\}$; Figure~\ref{fig:empirical-regimes}(b)--(c)), natural semantic groupings exhibit strictly lower normalized Dirichlet energy $\widehat{\mathcal{E}}_U(Y)$ than class-count-matched random groupings at every resolution ($0.970 \to 0.907 \to 0.384$ versus $0.990 \to 0.954 \to 0.492$ on CIFAR-100; $0.814 \to 0.288$ versus $0.904 \to 0.499$ on CIFAR-10). Under plain CE-SGD ($\lambda = 0$), lower Dirichlet energy translates directly into higher held-out accuracy at every scale ($81.9\%$ versus $50.3\%$ at $C = 2$ and $31.5\%$ versus $10.5\%$ at $C = 10$ on CIFAR-10; $67.9\%$ versus $49.9\%$ at $C = 2$ and $17.5\%$ versus $5.0\%$ at $C = 20$ on CIFAR-100) alongside smaller Cross-Hessian norms $\sigma_1(M)$.

Evaluating the pre-memorization window of Theorem~\ref{thm:5-2} across five seeds on three-layer plain CNNs over CIFAR-10 sample sizes $N_{\mathrm{train}} \in \{2000, 4000, 6000\}$ and a $16\times$ width range $W \in \{8, 32, 128\}$ (epoch~$60$, $\eta = 0.05, \lambda = 0$; Figure~\ref{fig:two-law-converses}(a)), held-out accuracy at $W = 128$ climbs with $N_{\mathrm{train}}$ on both clean labels ($35.6\% \to 47.5\% \to 52.2\%$) and $15\%$ corrupted labels ($36.0\% \to 45.2\% \to 49.6\%$), while accuracy on the corrupted training subset stays below chance ($6.5\%\text{--}7.9\%$), $100\%$ random labels remain unfitted ($11\%\text{--}13\%$ training accuracy), and $\sigma_1(M)$ stays invariant across width ($0.61, 0.60, 0.57$ across $W = 8, 32, 128$ on clean $N_{\mathrm{train}} = 6000$).

On the three-tier CIFAR-100 hierarchy ($C \in \{2, 20, 100\}$, $N_{\mathrm{train}} = 4000$, five seeds; Figure~\ref{fig:two-law-converses}(b)--(c)), both $\mathrm{ReLU}$ and $\tanh$ plain CNNs ($W \in \{16, 64, 256\}$) and MLPs ($W = 256$) fit in coarse-to-fine order $C = 2 > C = 20 > C = 100$ ($75.0\% > 31.0\% > 17.4\%$ on $\mathrm{ReLU}$ and $75.9\% > 32.3\% > 19.0\%$ on $\tanh$ at $W = 256$, exceeding the $65.0\%$ coarse animal-versus-vehicle prior while keeping $15\%$ noisy-subset memorization at $1.7\%\text{--}4.2\%$). Simultaneously, fixed top-$10$ aligned $\tau_2$ contracts with width ($0.76 \to 0.65 \to 0.61$ on $\mathrm{ReLU}$; $0.65 \to 0.61 \to 0.59$ on $\tanh$) below unaligned controls ($\approx 1.01$), reflecting extreme-tail selection as pair count grows $496 \to 130{,}816$ across $W \in \{16, 64, 256\}$, whereas the fixed top-$5\%$ quantile $\tau_2$ in Setting~10 remains approximately width-flat ($0.61\text{--}0.70$). Varying $\eta \in [0.005, 0.15]$ on $W = 64$ $\mathrm{ReLU}$ CNN confirms Corollary~\ref{thm:5-3} under a fixed $80$-epoch compute budget: small-step $\eta = 0.005$ (finite $\eta T$ horizon) leaves $\tau_2$ weakly contracted ($0.86$) and stalls $100$-class accuracy at $3.2\%$, whereas finite near-EoS step sizes ($\eta \in \{0.04, 0.08\}$) pinch $\tau_2$ to $0.65\text{--}0.67$ and raise $100$-class accuracy to $14.3\%\text{--}17.5\%$ (in Setting~14 at tuned sub-EoS $\eta = 0.002$, MLPs still attain strong fine-stage gains).

Eliminating both the $65{:}35$ macro-prior asymmetry and single-rate squared-loss step decay on CIFAR-100 ($N_{\mathrm{train}} = 10{,}000$, exact $50{:}50$ ten-versus-ten superclass split, $120$ five-seed runs across four-layer plain CNNs and three-layer MLPs), chance-corrected test gains $\mathrm{gain}_C = (\mathrm{acc}_C - 1/C)/(1 - 1/C)$ start near zero at initialization and strictly obey $\mathrm{gain}_2 > \mathrm{gain}_{20} > \mathrm{gain}_{100}$ with ordered stage-hitting times across all twelve cross-entropy configurations---including verified deep Sub-EoS training ($\eta = 0.002$, $\eta\lambda_{\max}(H_\theta)/2 \in [0.012, 0.369]$). Across a three-rate $100$-class squared-loss sweep ($\eta \in \{0.006, 0.025, 0.080\}$, where $0.080$ diverges on all models), constant macro Fisher weight ($1.00$ versus $0.02\text{--}0.66$ under cross-entropy margin saturation) leaves the best squared-loss fine-class gain strictly below cross-entropy in every $\mathrm{ReLU}$ and $\tanh$ family ($1.4\times\text{--}14.5\times$ higher $\mathrm{gain}_{100}$ under cross-entropy). Inside verified Sub-EoS CNN snapshots, coarse-valley-matched batches also maintain smaller holonomy than coarse-disjoint batches ($C_{\mathrm{intra}} < C_{\mathrm{inter}}$), whereas label-blind $64$-nearest-neighbor balls in a $100$-class pool span multiple sibling classes and exhibit Regime-3 partial-sharing interference (Theorem~\ref{thm:ch3-trichotomy}), confirming why Assumption~(A4) requires class-consistent valleys.

\subsection{Mini-Batch Cancellation and Memorization Phase Portrait}
\label{sec:exp-extensions}

\begin{figure}[!t]
\centering
\includegraphics[width=0.98\textwidth]{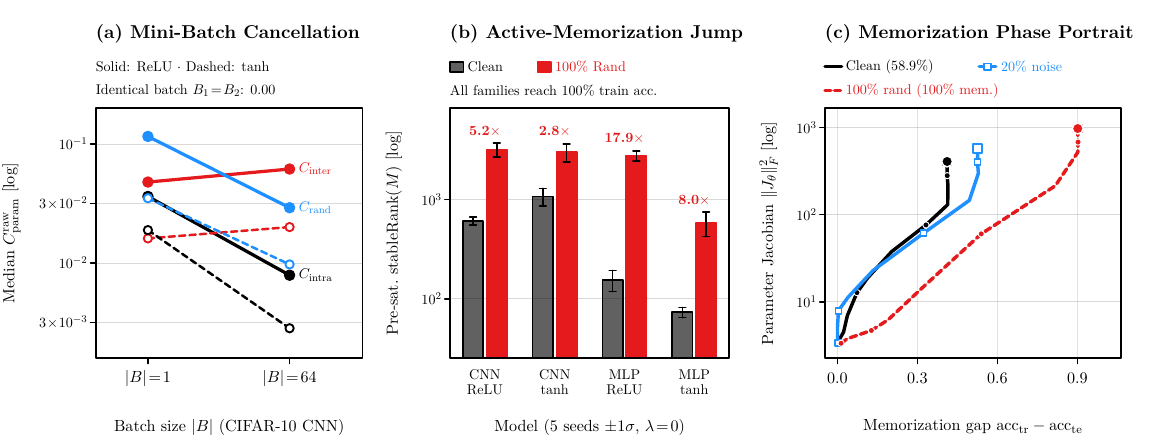}
\caption{Mini-batch cancellation, active-memorization capacity jump, and epoch-free memorization phase portrait ($\lambda = 0$). \textbf{(a)}~Single-example ($|B| = 1$) versus mini-batch ($|B| = 64$) raw commutator norms on CIFAR-10 plain CNN: intra-valley ($C_{\mathrm{intra}}$) and random-batch ($C_{\mathrm{rand}}$) fluctuations cancel strongly with batch size while inter-valley pairs ($C_{\mathrm{inter}}$) retain an $O(1)$ floor ($B_1 = B_2$: $0.00$). \textbf{(b)}~Pre-saturation unbiased Hutchinson $\mathrm{stableRank}(M)$ ($5$ seeds $\pm 1\sigma$): across four-layer spatial-flatten plain CNNs and three-layer MLPs that all reach $100\%$ training accuracy on both clean and random labels, random-label memorization expands effective capacity by $2.8\times\text{--}17.9\times$. \textbf{(c)}~Epoch-free memorization phase portrait on a single four-layer plain CNN ($N_{\mathrm{train}} = 4000$, $5$ seeds $\pm 1\sigma$): plotting softmax-immune parameter-Jacobian energy $\|J_\theta\|_F^2$ ($J_\theta = \nabla_\theta f_\theta$) directly against memorization gap $\mathrm{acc}_{\mathrm{tr}} - \mathrm{acc}_{\mathrm{te}}$ separates clean generalization ($58.9\%$ test accuracy), $20\%$ label noise, and $100\%$ random memorization along distinct trajectories.}
\label{fig:exp-extensions}
\end{figure}

Comparing single-example ($|B| = 1$) against mini-batch ($|B| = 64$) updates on $\mathrm{ReLU}$ and $\tanh$ plain CNNs and MLPs (Figure~\ref{fig:exp-extensions}(a)), raw parameter commutators $C_{\mathrm{param}}^{\mathrm{raw}}$ shrink by $5.3\times\text{--}13.4\times$ on CIFAR-10/100 intra-valley ($C_{\mathrm{intra}}$) and random mini-batches ($C_{\mathrm{rand}}$) as zero-mean sampling noise averages out, whereas valley-conditional inter-valley pairs ($C_{\mathrm{inter}}$, $64$ examples of class $c_a$ versus $64$ of class $c_b \neq c_a$) retain an $O(1)$ deterministic holonomy floor ($4.3\times\text{--}7.1\times$ above $C_{\mathrm{intra}}$ at $|B| = 64$). Candidly, because step-normalized holonomy $C_{\mathrm{param}}^{\mathrm{norm}}$ divides out batch-size shrinkage of individual gradient norms, step-normalized compression from $|B| = 1$ to $|B| = 64$ is milder ($1.3\times\text{--}3.1\times$ on $C_{\mathrm{rand}}$ across all $16$ cells and $1.2\times\text{--}5.8\times$ across non-interpolated $C_{\mathrm{intra}}$ arms), so the pre-registered $5\times$ normalized threshold was not met uniformly. Across a $600$-run CIFAR-10 sample-size and width sweep, coherent-phase $\mathrm{stableRank}(M)$ and per-example gradient-Gram rank $\mathrm{stableRank}(V_{\mathrm{sample}})$ remain invariant across $4\times\text{--}8\times$ width increases ($0.96\times\text{--}1.20\times$).

Crucially, evaluating capacity during memorization requires accounting for two artifacts: $10$-step Krylov tridiagonalization artificially caps $\mathrm{stableRank}(M) \le 10$, and once an interpolating network reaches $100\%$ training accuracy, the cross-entropy softmax Fisher factor $p_i(1 - p_i) \sim e^{-\gamma_i}$ attenuates late-epoch cross-entropy Hessians by $\sim 10^4\times$. Removing both confounds via unbiased $16$-probe Rademacher Hutchinson estimation prior to margin saturation (Figure~\ref{fig:exp-extensions}(b)) and softmax-immune parameter-Jacobian probes $J_\theta = \nabla_\theta f_\theta$ (Section~\ref{sec:ch2}) across $N = 4{,}000$ four-layer spatial-flatten plain CNNs and three-layer plain MLPs where all six models reach $100\%$ training accuracy on both clean and $100\%$ random labels (Figure~\ref{fig:exp-extensions}(c)), eliminating epoch from the horizontal axis makes the separation unmistakable: clean trajectories halt at a moderate generalization gap ($58.9\%$ test accuracy on $\tanh$, $56.4\%$ on $\mathrm{ReLU}$), $20\%$-noise trajectories rise at near-zero gap during coherent fitting before bending rightward as corrupted labels are memorized, and $100\%$ random labels march straight to full memorization gap ($0.90$) with active Jacobian capacity $\|J_\theta\|_F^2$ expanding $123\times\text{--}694\times$ over initialization along the random-label memorization trajectory $\mu(t)$ ($1.22\times\text{--}3.78\times$ above terminal clean fitting, and $2.39\times$ on the plotted $\tanh$ CNN). By contrast, post-interpolation pairwise $\tau_2$ converges to nearly identical values under clean and random labels ($0.64\text{--}0.83$, differing by $\le 0.02$), demonstrating that active $\|J_\theta\|_F^2$ and pre-saturation Cross-Hessian geometry---rather than terminal post-interpolation pairwise $\tau_2$---separate coherent fitting from random memorization.

\subsection{Deeper Networks on Full Benchmarks}
\label{sec:exp-bridge-5seed}

\begin{figure}[!t]
\centering
\includegraphics[width=0.98\textwidth]{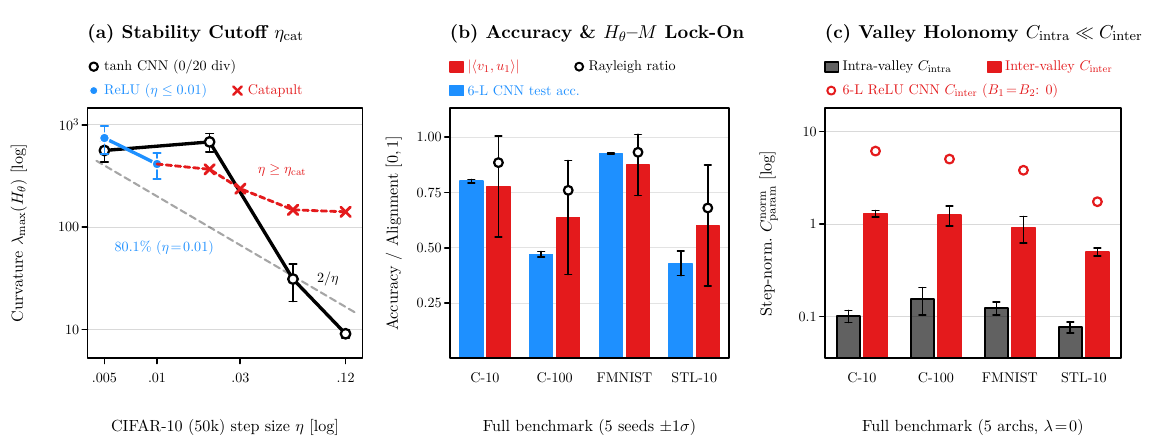}
\caption{Deeper sample-additive networks across full image benchmarks ($\lambda = 0$, zero momentum, $5$ seeds $\pm 1\sigma$). \textbf{(a)}~Step-size stability boundary on full CIFAR-10 ($N = 50{,}000$, six-layer plain CNN): bounded $\tanh$ trains stably across $\eta \in [0.005, 0.12]$ ($0/20$ diverged, settling below $2/\eta$ at $\eta \ge 0.06$), whereas unnormalized degree-$7$ homogeneous $\mathrm{ReLU}$ stabilizes at $\eta = 0.01$ ($80.1\%$ test accuracy, $0/5$ diverged) and catapults at $\eta \ge 0.02$. \textbf{(b)}~Held-out test accuracy (six-layer plain CNN) and Hessian--Cross-Hessian alignment $|\langle v_1(H_\theta), u_1(M)\rangle|$ (with Rayleigh curvature ratio markers) across full CIFAR-10, CIFAR-100, FashionMNIST, and $96\times 96$ STL-10. \textbf{(c)}~Step-normalized intra- versus inter-valley holonomy separation ($C_{\mathrm{intra}} \ll C_{\mathrm{inter}}$, with exact $B_1 = B_2$: $0$) across all four full benchmarks and five architectures.}
\label{fig:exp-fulldata}
\end{figure}

Finally, Figure~\ref{fig:exp-fulldata} tests whether the step-size stability cutoff $\eta_{\mathrm{cat}}$ of Assumption~(A1) and the Cross-Hessian and holonomy bridge laws persist at full benchmark scale---CIFAR-10 ($N = 50{,}000$), CIFAR-100 ($N = 50{,}000$), FashionMNIST ($N = 60{,}000$), and $96\times 96$ STL-10---in deeper sample-additive architectures without cross-sample normalization: six-layer $\mathrm{ReLU}$ and $\tanh$ plain CNNs ($96 \to 192$ channels) and four-layer width-$1024$ plain MLPs omitting all normalization and skip connections, alongside a six-block Pre-LN ViT retaining per-token LayerNorm and residual skip connections without batch-coupled statistics.

On full CIFAR-10 (Figure~\ref{fig:exp-fulldata}(a)), bounded smooth $\tanh$ trains without divergence across all four learning rates $\eta \in [0.005, 0.12]$ (reaching $79.6\%$ test accuracy and settling strictly below $2/\eta$ at $\eta \ge 0.06$), whereas unnormalized six-layer $\mathrm{ReLU}$ CNN diverges above $\eta_{\mathrm{cat}} \approx 0.02$ and stabilizes cleanly once $\eta$ is set below this cutoff ($\eta = 0.01$, reaching $80.1\%$ test accuracy in the stable post-EoS oscillation regime $\lambda_{\max}(H_\theta) > 2/\eta$). Across all four full benchmarks (Figure~\ref{fig:exp-fulldata}(b)--(c)), deeper plain CNNs achieve strong held-out accuracy ($80.1\%$ on CIFAR-10, $47.0\%$ on CIFAR-100, $92.5\%$ on FashionMNIST, and $42.9\%$ on STL-10) with cross-architecture dataset alignment means $|\langle v_1(H_\theta), u_1(M)\rangle| \in [0.60, 0.87]$. Across the $16$ converged primary dataset--architecture cells in Setting~11, top-eigenvector alignment spans $[0.37, 0.94]$ on six-layer $\tanh$ CNNs and ViTs ($[0.37, 0.85]$ outside FashionMNIST) and $[0.58, 0.99]$ on four-layer MLPs, alongside $[0.55, 0.86]$ on the calibrated $\eta = 0.01$ six-layer $\mathrm{ReLU}$ CNNs in Setting~12. Class-stratified $C_{\mathrm{intra}} < C_{\mathrm{inter}}$ holds across all converged six-layer CNN cells ($4/4$ $\tanh$ datasets in Setting~11 plus $4/4$ calibrated $\mathrm{ReLU}$ datasets in Setting~12), whereas $C_{\mathrm{intra}} > C_{\mathrm{inter}}$ occurs on $8/16$ primary Setting~11 cells---specifically five four-layer MLP cells and three of four ViT benchmarks lacking convolutional local pooling (consistent with the MLP versus CNN valley-holonomy boundary in Setting~14).

\begin{table}[tbp]
\centering
\footnotesize
\setlength{\tabcolsep}{3.0pt}
\renewcommand{\arraystretch}{1.10}
\caption{Summary of zero-weight-decay ($\lambda = 0$) experimental evaluations across Sections~\ref{sec:ch1}--\ref{sec:ch5}, exact negative controls, primary empirical findings, and scope boundaries.}
\label{tab:empirical-summary}
\begin{tabular}{@{}>{\raggedright\arraybackslash}p{0.23\textwidth}>{\raggedright\arraybackslash}p{0.18\textwidth}>{\raggedright\arraybackslash}p{0.34\textwidth}>{\raggedright\arraybackslash}p{0.20\textwidth}@{}}
\toprule
Setting ($\lambda = 0$) & Negative Control & Primary Empirical Finding & Scope Boundary \\
\midrule
1.~CC fiber $\tau_2(a)$ (Sec.~\ref{sec:ch1}, $192$ runs)
& $\max|\Delta f| \le 4.1\!\times\!10^{-5}$
& Slope-$1$ scaling over $\tau_2 \in [0.5, 181]$ ($\mathrm{ReLU}$, $\tanh$); $a\!=\!(1,0)$ $[0.83,0.92]\to[0.60,0.73]$; C10 $181\!\to\!27.8$ (MLP), $159.2$ (CNN)
& $(0,0)$ dormant; $2/3$ FMNIST $\mathrm{ReLU}$ CNN catapult at $\tau_2\!=\!181$ ($10/12$ complete) \\
\addlinespace[2pt]
2.~Emergent $\tau_2$ (Sec.~\ref{sec:ch1}, $108$ runs)
& Shuffled / unaligned $\tau_2 \in [0.93, 1.02]$
& Aligned CNN filter pairs ($\cos \ge 0.85$) reach $0.60\text{--}0.65$ (C10, $\eta\!\ge\!0.02$) and $0.67,0.69,0.65,0.61$ (FMNIST)
& $0$ pairs at C10 $\eta\!=\!0.005$ and on random $Y$; high-$d$ cosine sparse \\
\addlinespace[2pt]
3.~$H_\theta$--$M$ alignment ($1$ seed, $N\!=\!16{,}384$, $493$ ckpts)
& Random direction $\sim 10^{-3}$
& Plain-SGD $|\langle v_1, u_1\rangle| = 0.55$ (CNN), $0.74$ (ViT); Rayleigh ratio $0.76 / 0.83$ up to $2/\eta$
& Uniterated $12$-d random input projection excluded from FFT \\
\addlinespace[2pt]
4.~Valley holonomy ($1$ seed, $N\!=\!16{,}384$, $3$ families)
& $B_1\!=\!B_2$: $0.000$
& Curvature stratifies by $2/\eta$ while $\sigma_1(M)$ grows $6\times\text{--}15\times$; C10 $C_{\mathrm{intra}}\!=\!0.21 \ll C_{\mathrm{inter}}^{\mathrm{near}}\!=\!7.92$
& Superclass split on C10 (cross-class elsewhere); $\eta\!=\!0.10$ div.\ ep.~$39$ \\
\addlinespace[2pt]
5.~Fixed-$L_U$ hierarchy (Sec.~\ref{sec:ch4}, $108$ runs)
& Solitary $C\!=\!N$: $1.000$; matched-$C$ random
& Natural $\widehat{\mathcal{E}}_U(Y) <$ Random at all $C$ ($0.288$ vs.\ $0.499$ C10 $C\!=\!2$; test acc.\ $81.9\%$ vs.\ $50.3\%$)
& Raw pixel $k$-NN gap narrows at $C\!=\!100$ ($0.970$ vs.\ $0.990$) \\
\addlinespace[2pt]
6.~Pre-memorization window (Sec.~\ref{sec:ch5}, $135$ runs)
& $B_1\!=\!B_2$: $0.000$; $100\%$ random acc.\ $\le 10.7\%$
& $W\!=\!128$ test acc.\ climbs $36.0\% \to 49.6\%$ ($52.2\%$ clean) while noisy subset stays $6.5\%\text{--}7.9\%$; flat $\sigma_1(M)$
& $60$-epoch fixed-$\eta$ window precedes interpolation \\
\addlinespace[2pt]
7.~Three-tier hierarchy \& converses (Sec.~\ref{sec:ch5}, $145$ runs)
& $B_1\!=\!B_2$: $0.000$; unaligned $\tau_2 \in [0.99, 1.03]$
& $C\!=\!2 > 20 > 100$ ($75.9\% > 32.3\% > 19.0\%$); top-$10$ $\tau_2 \to 0.59\text{--}0.61$ ($496\to 130{,}816$ pairs); finite $\eta$ lifts $C_{100}$ ($3.2\% \to 17.5\%$)
& Fixed $80$-ep.\ $\eta T$ budget at $\eta\!=\!0.005$; $C\!=\!2$ base rate $65\%$ \\
\addlinespace[2pt]
8.~Batch-size holonomy (Sec.~\ref{sec:ch3}, $|B|=1\!\to\!64$, $80$ runs)
& $B_1\!=\!B_2$: $0.00$ (parameter \& Fisher)
& Raw $C_{\mathrm{intra}}, C_{\mathrm{rand}}$ shrink $5.3\times\text{--}13.4\times$ (C10/100) while $C_{\mathrm{inter}}$ keeps $O(1)$ floor
& Normalized $C_{\mathrm{param}}^{\mathrm{norm}}$ shrinks $1.3\times\text{--}3.1\times$ ($C_{\mathrm{rand}}$), missing $5\times$ gate \\
\addlinespace[2pt]
9.~Sample-size \& width sweep (Sec.~\ref{sec:ch5}, $600$ runs)
& $B_1\!=\!B_2$: $0.00$; $0/600$ diverged
& Coherent $\mathrm{stableRank}(M)$ width-invariant ($1.06\times\text{--}1.07\times$ across $8\times$ CNN width; $0.92\times\text{--}1.06\times$ MLP)
& $10$-step Krylov rank cap ($\le 10$); post-interpolation Fisher decay \\
\addlinespace[2pt]
10.~Unbiased Hutchinson \& power-$w_1$ ($300$ runs)
& $B_1\!=\!B_2$: $0.00$; synthetic SVD/Hutchinson checks
& Active-memorization $\mathrm{stableRank}(M)$ jumps $17.9\times$ (MLP); $V_{\mathrm{sample}}$ width ratio $0.96\times\text{--}1.20\times$
& CNN pooling acts as low-pass on clean \& random $w_1(M)$ \\
\addlinespace[2pt]
11.~Deeper networks on full benchmarks ($4$ datasets)
& $B_1\!=\!B_2$: $0.00$; strict $\lambda\!=\!0$, mom.\ $=0$
& $6$-L $\tanh$ CNN ($4/4$ $C_{\mathrm{intra}} < C_{\mathrm{inter}}$), $4$-L MLP, $6$-blk ViT: $0/80$ primary div.; lock-on $[0.37, 0.99]$
& $\mathrm{ReLU}$ CNN catapults $\eta\!\ge\!0.02$; $C_{\mathrm{intra}} > C_{\mathrm{inter}}$ on $8/16$ MLP/ViT cells \\
\addlinespace[2pt]
12.~Full-dataset $6$-layer $\mathrm{ReLU}$ CNN ($\eta\!=\!0.01$, $20$ runs)
& $B_1\!=\!B_2$: $0.00$; $0/20$ diverged
& Stable post-EoS training ($80.1\%$ C10, $47.0\%$ C100, $90.7\%$ FMNIST); lock-on $0.55\text{--}0.86$; $C_{\mathrm{intra}} \ll C_{\mathrm{inter}}$ ($4/4$ datasets)
& $\lambda_{\max} \in [279, 1004] > 2/\eta = 200$ (post-EoS below $\eta_{\mathrm{cat}}$) \\
\addlinespace[2pt]
13.~Dual-regime $J_\theta$ phase portrait (Sec.~\ref{sec:ch5}, $180$ runs)
& $B_1\!=\!B_2$: $0.00$; $0/180$ diverged
& All $6$ $4$-L CNN \& $3$-L MLP models hit $100\%$ clean/rand train acc.; $\|J_\theta\|_F^2$ grows $123\times\text{--}694\times$ on rand $\mu(t)$
& Post-interp.\ pairwise $\tau_2$ converges ($0.64\text{--}0.83$, $\Delta\le 0.02$); CE Fisher decays $\sim 10^4\times$ \\
\addlinespace[2pt]
14.~Sub-EoS \& $50{:}50$ $3$-tier CIFAR-100 ($120$ runs)
& $B_1\!=\!B_2$: $0.00$; exact $50{:}50$ $C\!=\!2$ prior
& $\mathrm{gain}_2 > \mathrm{gain}_{20} > \mathrm{gain}_{100}$ across $12/12$ CE cells (incl.\ Sub-EoS $\eta\lambda_{\max}/2 < 0.37$); CE beats $3$-LR MSE ($1.4\times\text{--}14.5\times$)
& Label-blind $64$-NN balls mix sibling classes (Regime~3 interference) \\
\bottomrule
\end{tabular}
\end{table}

\clearpage
\section{Related Work}
\label{sec:related}

Explaining how overparameterized neural networks generalize under plain
mini-batch stochastic gradient descent intersects seven major research
programs: (i) parameter-space redundancy symmetries, singular strata, and
linear mode connectivity; (ii) flat-minima geometry, Hessian spectra,
PAC-Bayes / algorithmic stability bounds, and input-space Jacobian
sensitivity; (iii) Edge-of-Stability (EoS) and catapult curvature dynamics;
(iv) discrete non-commutativity, stochastic modified equations, random
reshuffling, and delayed updates; (v) per-example gradient coherence,
alignment, and implicit cross-entropy margin bias; (vi) scaling limits,
spectral bias, staircase learning, and intrinsic data geometry; and
(vii) memorization versus generalization, double descent, Neural Collapse,
Fisher geometry, Information Bottleneck, and two-speed grokking dynamics.
Because the formal objects of Sections~\ref{sec:theory}--\ref{sec:exp-main}
are now in place, we can position the finite-step $(\Theta, \mathcal{X})$
Cross-Hessian bridge and Cancellation-Tension ratchet precisely against this
broad literature---including ten concurrent NeurIPS~2026 generalization
studies (Table~\ref{tab:related-synthesis}).

\begin{table}[tbp]
\centering
\footnotesize
\setlength{\tabcolsep}{3.2pt}
\renewcommand{\arraystretch}{1.03}
\caption{Synthesis of seven foundational and concurrent (NeurIPS 2026) generalization streams relative to the finite-step $(\Theta, \mathcal{X})$ Cross-Hessian bridge and Cancellation-Tension ratchet.}
\label{tab:related-synthesis}
\begin{tabular}{@{}>{\raggedright\arraybackslash}p{0.21\textwidth}>{\raggedright\arraybackslash}p{0.37\textwidth}>{\raggedright\arraybackslash}p{0.38\textwidth}@{}}
\toprule
Research Stream & Representative Prior \& Concurrent Work & Present Finite-Step $(\Theta, \mathcal{X})$ Bridge \\
\midrule
1. Symmetry strata, LMC \& weight Gram &
Singular strata \& Embedding Principle \cite{fukumizu-amari-2000,arXiv:1208.6338,arXiv:2105.14573,arXiv:2510.09564}; LMC \& SWA \cite{arXiv:1802.10026,arXiv:1912.05671,arXiv:2110.06296,arXiv:2503.06001}; weight Gram \cite{arXiv:2605.06258} &
Off-manifold Parseval bands \& $\tau_k(a)$ dynamically compactified on $\mathcal{F}(f)$ across $\mathrm{ReLU}$ and $\tanh$ (Thms.~\ref{thm:ch1-spectral-truncation}, \ref{thm:ch1-eos-compactification}, \ref{thm:ch1-deriving-k}) \\
\addlinespace[1.5pt]
2. Flatness, Hessian, stability \& $J_x$ &
Flatness, SAM \& rescaling \cite{hochreiter-schmidhuber-1997,arXiv:1609.04836,arXiv:1703.04933,arXiv:2010.01412}; Hessian outliers \cite{arXiv:1706.04454,arXiv:1812.04754,arXiv:1901.08244}; stability \cite{arXiv:1703.11008,arXiv:1509.01240,arXiv:2610.06238}; $J_x$ \cite{arXiv:1802.08760,arXiv:1908.02729} &
$\tau_k$ ball resolving rescaling without homogeneity; $\mathrm{ran}(M) \subseteq \mathrm{ran}(G_\theta)$ and GN bound $\sigma_1(M_{\mathrm{GN}}) \le \|A_\theta\|_2\|A_x\|_2$ (Lem.~\ref{lem:ch1-tau-scaling}, Thms.~\ref{thm:ch1-eos-compactification}, \ref{thm:ch2-schur}, Prop.~\ref{prop:ch2-gn-bound}) \\
\addlinespace[1.5pt]
3. EoS, catapult \& large-step dynamics &
Catapult \& EoS \cite{arXiv:2003.02218,arXiv:2103.00065,arXiv:2205.09745,arXiv:2209.15594}; Central Flows \cite{arXiv:2410.24206,arXiv:2412.20553}; fractal EoS \cite{arXiv:2604.19740}; sub-EoS CNNs \cite{arXiv:2603.04807} &
Architecture-general $(\Theta, \mathcal{X})$ lock-on (FNN, CNN, ViT) and sub-EoS / Taylor-valid $O(\eta^{-4/3})$ normal holonomy pinch (Prop.~\ref{prop:ch2-gn-bound}, Thm.~\ref{thm:5-2}(2), Cor.~\ref{thm:5-3}) \\
\addlinespace[1.5pt]
4. Discrete holonomy, BEA \& stochastic collapse &
SME, IGR \& $O(\eta^2)$ BEA curl \cite{arXiv:1511.06251,arXiv:2009.11162,arXiv:2101.12176,arXiv:2311.00235,arXiv:2502.01557}; RR \cite{arXiv:1510.08560,arXiv:2312.16143,arXiv:2501.09137,arXiv:2606.29554}; Stochastic Collapse \cite{arXiv:2306.04251}; async \cite{arXiv:2206.07638,arXiv:2605.13434} &
Exact finite-$\eta$ $[T_{B_1}, T_{B_2}]$, CC-fiber curl compression $\eta^4\tau_k^2(\tau_k-\frac{1}{k})E_0$, and $\lambda = 0$ vs.\ $\lambda > 0$ separation (Thms.~\ref{thm:ch3-exact-commutator}, \ref{thm:ch3-fshhd}, \ref{thm:ch3-weight-decay}) \\
\addlinespace[1.5pt]
5. Coherence, alignment \& CE margin bias &
Coherent gradients \& stiffness \cite{arXiv:2002.10657,arXiv:2008.01217,arXiv:1901.09491,arXiv:2509.00024}; alignment \cite{arXiv:2111.00034,arXiv:2402.05271}; max-margin bias \cite{arXiv:1710.10345,arXiv:1906.05890,arXiv:2002.09277,arXiv:2106.09524} &
Unmodified CE-SGD: commutator separates shared vs.\ transverse curl; CE $e^{-\gamma_0}$ coarse-readout attenuation unlocks stages (Thms.~\ref{thm:ch3-trichotomy}, \ref{thm:5-2}) \\
\addlinespace[1.5pt]
6. Scaling limits, spectral bias \& data geometry &
NTK, mean-field, $\mu$P/CompleteP \cite{arXiv:1806.07572,arXiv:1805.09545,arXiv:2011.14522,arXiv:2310.02244,arXiv:2505.01618}; spectral bias \cite{arXiv:1806.08734,arXiv:1901.06523,arXiv:2006.13198}; Laplacians \& Kron \cite{belkin-niyogi-sindhwani-2006,arXiv:1102.2950}; RHM \& LoFi \cite{arXiv:2307.02129,arXiv:2302.11055,arXiv:2605.13612} &
Finite-width discrete graph $L_U$, Kron reduction $L_U^{\mathrm{eff}}$, and $(\lambda_{\mathrm{in}} m_s)^{-1}$ double suppression on $\mathrm{ReLU}$ / $\tanh$ (Thms.~\ref{thm:4-1}, \ref{thm:4-2}, \ref{thm:5-2}(1)) \\
\addlinespace[1.5pt]
7. Memorization, NC, Fisher \& two speeds &
Random labels \& double descent \cite{arXiv:1611.03530,arXiv:1812.11118,arXiv:1906.11300,arXiv:1906.05271}; NC \cite{arXiv:2008.08186,arXiv:2405.14468,arXiv:2501.19104}; Fisher \cite{arXiv:1806.01316,arXiv:2610.16161}; folding \& grokking \cite{sun-etal-2026,arXiv:2201.02177,arXiv:2605.27078} &
Width-invariant $\mathrm{stableRank}(M)$ on $F_{\pi_s}$ vs.\ private-unit blowup and $J_x$ folding (Thm.~\ref{thm:5-1}, Props.~\ref{prop:5-1-mem-jump}, \ref{prop:ch2-gn-bound}), $\lambda = 0$ vs.\ $\lambda > 0$ (Thms.~\ref{thm:5-2}, \ref{thm:ch3-weight-decay}) \\
\bottomrule
\end{tabular}
\end{table}

\subsection{Parameter Symmetries and Mode Connectivity}
\label{sec:rel-symmetry}

Hidden-unit permutation symmetries and neuron-replication degeneracies have
long been recognized as the algebraic origin of Fisher-matrix singularities in
neural parameter space. Fukumizu and Amari \cite{fukumizu-amari-2000},
Watanabe \cite{arXiv:1208.6338}, Fukumizu et al.\ \cite{arXiv:1906.04868}, and
\c{S}im\c{s}ek et al.\ \cite{arXiv:2105.12221} demonstrated that replicating
neurons of a narrow network embeds its critical points into higher-dimensional
singular submanifolds with reduced real log canonical thresholds, while
Net2WiderNet \cite{arXiv:1511.05641} operationalized uniform unit replication
as a function-preserving width-expansion map. The Embedding Principle
\cite{arXiv:2105.14573,arXiv:2111.15527,arXiv:2205.13283} systematically
mapped critical points of narrow networks into wider and deeper architectures,
while coupled-cell synchrony lattices and graph fibrations
\cite{doi:10.1017/S0305004107000345,arXiv:1209.3209,arXiv:1304.1460,arXiv:1410.6021,arXiv:2408.15894,arXiv:2608.25598,arXiv:2609.01768}
and structural invariant manifolds \cite{arXiv:2510.09564} proved that exact
symmetry subspaces remain invariant under continuous-time gradient flow.
Closely related identifiability and conservation-law studies
\cite{arXiv:1906.06994,arXiv:2006.11727,arXiv:2012.04728,arXiv:2306.06179,arXiv:2309.16932,arXiv:2506.06194}
classify hidden affine and rescaling symmetries of sigmoidal, $\mathrm{ReLU}$,
and residual architectures and show how finite-step updates and weight decay
break continuous Noether invariants.

In empirical loss-landscape geometry, Garipov et al.\ \cite{arXiv:1802.10026}
discovered nonlinear low-loss mode connectivity and Izmailov et al.\
\cite{arXiv:1803.05407} introduced Stochastic Weight Averaging (SWA) inside
asymmetric valleys \cite{arXiv:1902.00744,arXiv:2405.12489,arXiv:2411.13169},
while Frankle et al.\ \cite{arXiv:1912.05671} linked linear mode connectivity
(LMC) to lottery-ticket subnetworks \cite{arXiv:1803.03635}. Subsequent work
established permutation-modulo LMC
\cite{arXiv:2110.06296,arXiv:2209.04836,arXiv:2402.04051,arXiv:2404.06498},
proved $O(m^{-1/2})$ and large-width barrier decay
\cite{arXiv:2503.06001,arXiv:2510.08023}, connected LMC to neuron
identifiability \cite{arXiv:2606.04754}, and studied neuron-merging
compressibility \cite{arXiv:2010.13160,arXiv:2510.00504,arXiv:2608.21752}.
Concurrently, Cha et al.\ \cite{arXiv:2605.06258} introduce a feature-learning
equation showing that deep representations sequentially linearize toward
target structure through layerwise weight Gram matrices.

Our analysis advances this literature from static critical manifolds and
fixed-width unit permutations to \emph{off-manifold finite-step dynamics}.
Under standard Gaussian initialization, trajectories start strictly off exact
symmetry strata; moreover, along the unbounded Cancellation-Copy fiber
$\mathcal{A}_k \subset \mathcal{F}(f)$, networks compute the exact same
input--output function while carrying arbitrarily large weight Gram norms
\cite{arXiv:1703.04933}. By introducing off-manifold Parseval band filtrations
(Theorem~\ref{thm:ch1-spectral-truncation}) and Cancellation Tension
$\tau_k(a)$ across both $\mathrm{ReLU}$-type and $\tanh$-type activations, we
prove that finite step sizes $\eta > 0$---rather than continuous flow---select
and compactify symmetric Kronecker strata $F_{\pi_s}$ dynamically from generic
initialization (Proposition~\ref{prop:ch1-generic-tubular},
Theorem~\ref{thm:ch1-deriving-k}).

\subsection{Flatness, Stability, and Input Sensitivity}
\label{sec:rel-flatness}

The hypothesis that flat minima generalize better than high-curvature minima
dates back to Hochreiter and Schmidhuber \cite{hochreiter-schmidhuber-1997}
and was revived in modern deep learning by Keskar et al.\
\cite{arXiv:1609.04836}, motivating explicit perturbation-based curvature
minimization (SAM) \cite{arXiv:2010.01412,arXiv:2206.06232}. However, Dinh et
al.\ \cite{arXiv:1703.04933} exposed a fundamental obstruction: function-preserving
reparameterizations can inflate parameter-Hessian eigenvalues arbitrarily
without altering held-out predictions. Empirically, large-scale spectral
audits by Sagun et al.\ \cite{arXiv:1706.04454}, Gur-Ari et al.\
\cite{arXiv:1812.04754}, Ghorbani et al.\ \cite{arXiv:1901.10159}, and Papyan
\cite{arXiv:1901.08244} revealed that deep-network Hessians decompose into a
near-zero bulk and a tiny outlier subspace whose rank tracks the number of
classes, with SGD gradients largely confined to that outlier span.

Three statistical frameworks have sought to convert curvature or norm
structure into rigorous generalization guarantees: (i) PAC-Bayes and
spectrally normalized margin bounds
\cite{arXiv:1703.11008,arXiv:1706.08498,arXiv:1912.02178,arXiv:2610.33208},
including large-scale causal audits showing that simple norm or parameter-only
curvature measures fail to predict generalization consistently across
hyperparameters \cite{arXiv:1912.02178}; (ii) uniform and algorithmic
stability \cite{bousquet-elisseeff-2002,arXiv:1509.01240}, recently extended
by Elmecker-Plakolm and Wicker \cite{arXiv:2610.06238} to numerical
reachability-based stability certification; and (iii) \emph{input-space
Jacobian sensitivity}
\cite{arXiv:1605.08254,arXiv:1802.08760,arXiv:1908.02729,arXiv:2209.04121},
where Novak et al.\ \cite{arXiv:1802.08760} showed empirically that smaller
input--output Jacobian norms $\|J_x\|_F$ correlate far more reliably with
generalization than parameter-only metrics, motivating explicit Jacobian
regularization \cite{arXiv:1908.02729} and robust large-margin bounds
\cite{arXiv:1605.08254}.

Our framework bridges these previously disconnected strands without adding
explicit SAM or Jacobian penalties. First, Lemma~\ref{lem:ch1-tau-scaling}
and Theorem~\ref{thm:ch1-eos-compactification} resolve the Dinh et al.\
\cite{arXiv:1703.04933} obstruction without positive homogeneity: on any
iso-functional fiber $\mathcal{A}_k$, top Gauss--Newton curvature scales
linearly with $\tau_k(a)$, so the finite-step $2/\eta$ ceiling compactifies
the fiber onto a bounded ball around $a^{\mathrm{K}}$. Second, the Cross-Hessian range inclusion $\mathrm{ran}(M) \subseteq \mathrm{ran}(G_\theta)$
(Theorem~\ref{thm:ch2-schur}) and Gauss--Newton bound
$\sigma_1(M_{\mathrm{GN}}) \le \sqrt{\lambda_{\max}(H_\theta)}\,\|H_z^{1/2} J_x\|_2$
(Proposition~\ref{prop:ch2-gn-bound}) couple parameter and input curvature:
$\tau_k$-gating near $F_{\pi_s}$ caps $\mathrm{stableRank}(M)$ during coherent
fitting, whereas post-EoS memorization drives boundary folding ($\|J_x\|,
\sigma_1(M) \uparrow$) rightward along the $\lambda_{\max}(H_\theta) \approx 2/\eta$
rail \cite{arXiv:1802.08760,sun-etal-2026}.

\subsection{Edge of Stability and Large-Step Dynamics}
\label{sec:rel-eos}

A major breakthrough in finite-step optimization theory was the recognition
that practical learning rates violate classical $L$-smooth descent: Lewkowycz
et al.\ \cite{arXiv:2003.02218} identified the \emph{catapult phase} in which
large learning rates temporarily spike loss before landing in lower-curvature
basins, and Cohen et al.\ \cite{arXiv:2103.00065} established the Edge of
Stability (EoS), where full-batch gradient descent progressively increases
$\lambda_{\max}(H_\theta)$ until hovering near $2/\eta$. Subsequent theory
analyzed unstable convergence \cite{arXiv:2204.01050,arXiv:2205.09745},
third-order self-stabilization along $\nabla \lambda_{\max}$
\cite{arXiv:2209.15594,arXiv:2503.02809}, multiscale Sub-EoS valley hierarchy
and implicit noise-driven regularization
\cite{arXiv:1904.09080,arXiv:2203.02240}, unified Central Flows and
multiscale perturbation derivations
\cite{arXiv:2410.24206,arXiv:2604.20446,arXiv:2609.01034}, and non-Euclidean
or mirror-descent EoS \cite{arXiv:2603.05002,arXiv:2611.29043}. In stochastic
mini-batch settings, Damian et al.\ \cite{arXiv:2106.06530} and Li et al.\
\cite{arXiv:2110.06914} proved that label-noise and mini-batch SGD drift along
the zero-loss manifold toward lower-curvature minima, while Agarwala and
Pennington \cite{arXiv:2404.19261} and Andreyev and Beneventano
\cite{arXiv:2412.20553} characterized conservative sharpening and mini-batch
curvature scaling with $\eta / B$. Concurrent NeurIPS~2026 studies directly
target the EoS-to-generalization gap: Tuci et al.\ \cite{arXiv:2604.19740}
model stochastic EoS as a random dynamical system converging onto a
low-dimensional fractal attractor whose Lyapunov-type attractor dimension
bounds generalization via full parameter-Hessian subdeterminants, while Liang
et al.\ \cite{arXiv:2603.04807} prove non-vacuous generalization bounds
\emph{below} EoS for convolutional networks whose sparse local connectivity
restricts processing to low-dimensional input patches.

Whereas parameter-Hessian attractor bounds \cite{arXiv:2604.19740} remain
confined to $\Theta$ and sub-EoS patch bounds \cite{arXiv:2603.04807} rely on
convolutional sparsity, our Cross-Hessian coupling ($\mathrm{ran}(M) \subseteq \mathrm{ran}(G_\theta)$
and $\sigma_1(M_{\mathrm{GN}}) \le \sqrt{\lambda_{\max}(H_\theta)}\,\|H_z^{1/2} J_x\|_2$;
Theorem~\ref{thm:ch2-schur}, Proposition~\ref{prop:ch2-gn-bound}) links parameter
curvature to data-space sensitivity $\sigma_1(M)$ across fully connected,
convolutional, and attention networks alike: $\tau_k$-gating near $F_{\pi_s}$
caps $\mathrm{stableRank}(M)$ during coherent fitting, whereas post-EoS
memorization drives boundary folding ($\|J_x\|, \sigma_1(M) \uparrow$) rightward
along the $\lambda_{\max}(H_\theta) \approx 2/\eta$ rail. Furthermore, our large-step
comparison (Theorem~\ref{thm:5-2}(2), Corollary~\ref{thm:5-3}) demonstrates that non-conservative
mini-batch holonomy compresses $\tau_k$ even sub-EoS and tightens the
$O(\eta^{-1})$ EoS ceiling to $O(\eta^{-4/3})$ on $\eta \in (\eta_{\mathrm{cross}}, \eta_{\mathrm{cat}})$,
explaining why finite-$\eta$ EoS training outperforms the near-gradient-flow
regime (corroborated in Section~\ref{sec:experiments}).

\subsection{Discrete Non-Commutativity and Modified Equations}
\label{sec:rel-holonomy}

How finite step size and update order distinguish discrete SGD from continuous
gradient flow has been studied through Stochastic Modified Equations (SME)
\cite{arXiv:1511.06251}, $\eta / B$ noise-temperature scaling
\cite{arXiv:1711.04623}, and Backward Error Analysis (BEA): Barrett and
Dherin \cite{arXiv:2009.11162} and Smith et al.\ \cite{arXiv:2101.12176}
derived Implicit Gradient Regularization (IGR), while Smith et al.\
\cite{arXiv:2101.12176}, Beneventano \cite{arXiv:2312.16143}, and Dherin /
Dherin et al.\ \cite{arXiv:2311.00235,arXiv:2502.01557} explicitly derived the
$O(\eta^2)$ two-step BEA Lie-bracket curl term $\frac{\eta}{2}(H_2 g_1 - H_1 g_2)$
and connected sequential update non-commutativity to task-conflict biases and
iteration-composition stability. In parallel, theory for without-replacement
SGD and random reshuffling
\cite{arXiv:1510.08560,arXiv:2006.05988,arXiv:2312.16143,arXiv:2406.03696,arXiv:2501.09137,arXiv:2606.29554,arXiv:2606.32005}
proved epoch-level variance cancellation, covariance-trace flatness bias at
$O(1)$ step-size--Hessian products, faster convergence to flatter minima than
gradient flow, and first-order shuffle-order sensitivity induced by optimizer
memory. Closely related to our symmetry-attractor picture, Chen, Kunin,
Yamamura, and Ganguli \cite{arXiv:2306.04251} demonstrated \emph{stochastic
collapse}: stochastic gradient noise induces deterministic drift attracting SGD
toward invariant simpler subnetworks with constrained effective capacity.
Related order sensitivity also governs delayed and asynchronous SGD
\cite{arXiv:1106.5730,arXiv:1506.08272,arXiv:1511.05950,arXiv:1605.09774,arXiv:1609.08326,dai-etal-2019,arXiv:2206.07638,arXiv:2501.16168,arXiv:2602.03515,arXiv:2605.13434}.

Building directly on the $O(\eta^2)$ BEA Lie-bracket curl of
\cite{arXiv:2101.12176,arXiv:2312.16143,arXiv:2311.00235,arXiv:2502.01557} and
complementing noise-induced stochastic collapse \cite{arXiv:2306.04251},
Section~\ref{sec:theory} contributes four distinct finite-step elements:
\textup{(i)}~the exact non-asymptotic commutator $[T_{B_1}, T_{B_2}](\theta)$
(Theorem~\ref{thm:ch3-exact-commutator}) paired with $C^{1,1}$ Taylor remainder
certification; \textup{(ii)}~normal-projected CC-fiber tension compression
$\eta^4 \tau_k^2 (\tau_k - \frac{1}{k}) E_0$ operating even sub-EoS;
\textup{(iii)}~separation of $\lambda = 0$ holonomy from $\lambda > 0$ drift
(Theorem~\ref{thm:ch3-weight-decay}); and \textup{(iv)}~multi-stage CE Fisher
release showing how margin saturation sequentially \emph{unlocks} symmetric
strata $F_{\pi_s} \to F_{\pi_{s+1}}$ rather than collapsing permanently onto a
single subnetwork (Theorem~\ref{thm:5-2}).

\subsection{Coherent Gradients and Implicit Bias}
\label{sec:rel-coherence}

Our terminology of coherent fitting directly builds on the Coherent Gradients
hypothesis of Chatterjee \cite{arXiv:2002.10657} and Zielinski et al.\
\cite{arXiv:2003.07422}, who argued that per-example gradients reinforce along
shared task patterns and cancel along idiosyncratic noise, together with
subsequent measurements of $m$-coherence
\cite{arXiv:2008.01217,arXiv:2203.10036}, gradient diversity
\cite{arXiv:1706.05699}, cross-example stiffness \cite{arXiv:1901.09491},
gradient confusion \cite{arXiv:1904.06963}, and temporal coherence decay
toward memorization \cite{arXiv:2509.00024}. A parallel alignment literature
tracks kernel--target alignment
\cite{cristianini-etal-2001,arXiv:1203.0550}, neural feature / NTK alignment
and the silent alignment effect
\cite{arXiv:2008.00938,arXiv:2105.14301,arXiv:2111.00034,arXiv:2401.10791,arXiv:2402.05271},
and empirical complexity growth and clean-versus-random Gram-matrix alignment
during SGD \cite{arXiv:1901.08584,arXiv:1905.11604}. On the
loss-geometry and small-initialization side, shallow $\mathrm{ReLU}$ alignment
analyses \cite{arXiv:2206.00939}, empirical square-loss versus cross-entropy
benchmarks \cite{arXiv:2006.07322}, and implicit-bias theory
\cite{arXiv:1412.6614,arXiv:1710.10345,arXiv:1806.00900,arXiv:1906.05890,arXiv:2006.06657,arXiv:2410.22069,arXiv:2411.01350,arXiv:2512.04006}
proved that gradient descent on separable data with exponential-tail losses
converges directionally to maximum-margin KKT solutions, while matrix
factorization and diagonal linear-network analyses
\cite{arXiv:2002.09277,arXiv:2012.09839,arXiv:2106.09524} demonstrated how
initialization scale and stochasticity interpolate between kernel and rich
sparse regimes, and recent weight-decay studies
\cite{arXiv:2310.04415,arXiv:2404.04454,arXiv:2410.23819,arXiv:2610.04533}
characterized low-rank and $\ell_\infty$-norm biases induced by explicit
decoupled decay.

Two structural distinctions separate our theory from these threads. First,
pairwise gradient inner products or stiffness ($g_{B_1}^\top g_{B_2} > 0$)
cannot by themselves separate symmetric weight sharing on $F_{\pi_s}$ from
coupled transverse interference, and $m$-coherence can rise even under random
labels \cite{arXiv:2008.01217}; pairing alignment with the finite-step
commutator $[T_{B_1}, T_{B_2}]$ and Cross-Hessian $\mathrm{stableRank}(M)$
resolves this ambiguity under \emph{unmodified} SGD (without winsorization or
coordinate medians \cite{arXiv:2002.10657}). Second, rather than restricting
cross-entropy implicit bias to asymptotic $t \to \infty$ convergence
\cite{arXiv:1710.10345,arXiv:1906.05890}, Theorem~\ref{thm:5-2} proves that
cross-entropy margin saturation ($e^{-\gamma_0}$ curvature attenuation) acts
at \emph{finite training times} as a stage-by-stage release notch along the
Kronecker hierarchy---whereas squared loss lacks this exponential curvature
attenuation and stalls in coarse-to-fine progression (Section~\ref{sec:exp-main}).

\subsection{Spectral Bias, Scaling Limits, and Data Geometry}
\label{sec:rel-hierarchy}

Classical infinite-width Neural Tangent Kernel (NTK) theory
\cite{arXiv:1806.07572} and lazy training \cite{arXiv:1812.07956} freeze
features near initialization, motivating rich feature-learning limits via
mean-field dynamics \cite{arXiv:1805.09545}, Tensor Programs / $\mu$P
\cite{arXiv:2011.14522,arXiv:2303.00055}, and $1/L$
CompleteP depth scaling
\cite{arXiv:2310.02244,arXiv:2505.01618,arXiv:2512.21075,arXiv:2603.00541}. Whereas mean-field and $\mu$P analyses capture discrete-time feature learning and CE/logistic updates at $m \to \infty$, our Cancellation-Tension ratchet operates directly at finite width $W$ via $k$-copy redundancy $\tau_k$ and discrete mini-batch holonomy. In parallel, the
Spectral Bias and Frequency Principle literature
\cite{arXiv:1806.08734,arXiv:1901.06523,arXiv:1905.12173,arXiv:1906.09235,arXiv:2003.04560,arXiv:2006.13198,arXiv:2010.08153,arXiv:2110.02424}
showed that neural networks learn low-frequency components before
high-frequency ones, with generalization governed by task--model spectral
alignment, while saddle-to-saddle and merged-staircase analyses
\cite{arXiv:2106.15933,arXiv:2202.08658,arXiv:2302.11055,arXiv:2304.00488,arXiv:2309.15111,arXiv:2404.08602,arXiv:2405.15459,arXiv:2412.05144,arXiv:2512.20607}
formalized sequential leap-ordered feature acquisition. On the data-geometry
side, manifold regularization, diffusion maps, normalized cuts, metastable
Witten Laplacians, and graph Kron reduction
\cite{belkin-niyogi-sindhwani-2006,doi:10.1016/j.acha.2006.04.006,doi:10.1109/34.868688,helffer-klein-nier-2004,doi:10.4171/JEMS/14,doi:10.4171/JEMS/22,arXiv:1102.2950}
characterize multiscale spectral gaps of data distributions, while wavelet
scattering \cite{arXiv:1203.1513,arXiv:1601.04920}, hidden-manifold and
hierarchical compositional models including the Random Hierarchy Model (RHM)
\cite{simon-1962,arXiv:1611.00740,arXiv:1909.11500,arXiv:2001.04413,arXiv:2006.13436,arXiv:2307.02129,arXiv:2505.07067,arXiv:2601.19756},
bundle/sheaf neural operators \cite{arXiv:2405.15540,arXiv:2605.06395}, and
hierarchical phase transitions in diffusion models
\cite{arXiv:2310.02557,arXiv:2402.16991} capture multiscale compositionality.
In concurrent NeurIPS~2026 work, Dandi et al.\ \cite{arXiv:2605.13612}
formulate \emph{Neural LoFi}, an explicit stylized limit in which each layer
extracts directions of maximal low-degree label correlation and lifts them
through nonlinear random features; Yu et al.\ \cite{yu-etal-2026} derive exact
scaling laws for two-layer quadratic networks under anisotropic Gaussian
inputs (requiring Stiefel normalization for sample optimality); and Morisset
et al.\ \cite{arXiv:2605.10290} derive deterministic test-error equivalents in
the proportional limit for frozen random-feature regression under arbitrary
data augmentation.

Our approach avoids stylized layerwise random-feature replacements
\cite{arXiv:2605.13612}, frozen random features \cite{arXiv:2605.10290},
quadratic activations, Gaussian input assumptions \cite{yu-etal-2026}, and
discrete context-free grammar generators \cite{arXiv:2307.02129}. Instead,
Section~\ref{sec:ch4} constructs the label-free weighted data Laplacian
$\mathcal{L}_U$ directly from $U(x) = -\log p(x)$ and applies Kron harmonic
reduction $L_U^{\mathrm{eff}}$ \cite{arXiv:1102.2950} (Theorem~\ref{thm:4-2}) across coarse-to-fine
semantic valleys. Coupled to finite-step CE-SGD via the
Poincar\'e--Cross-Hessian inequality (Theorem~\ref{thm:4-1}, extended across depth in Theorem~\ref{thm:5-2}(1)),
this intrinsic data geometry doubly suppresses the variance of incoherent intra-valley
gradient fluctuations by $(\lambda_{\mathrm{in}} m_s)^{-1}$ in standard
$\mathrm{ReLU}$ and $\tanh$ networks at finite width.

\subsection{Memorization, Neural Collapse, and Two-Speed Dynamics}
\label{sec:rel-memorization}

Explaining how the same overparameterized network fits clean structure early
yet memorizes noisy or random labels later
\cite{arXiv:1611.03530,arXiv:1706.05394,arXiv:2006.10455,arXiv:2007.00151,arXiv:2101.01152,arXiv:2602.07378}
---and when long-tail memorization is statistically necessary
\cite{arXiv:1906.05271,arXiv:2008.03703}---anchors modern generalization
theory. Overparameterization regimes have been analyzed through Double
Descent \cite{arXiv:1812.11118,arXiv:1912.02292}, Benign Overfitting in linear
and random-feature models \cite{arXiv:1906.11300,arXiv:1908.05355}, and
Information Bottleneck compression debates
\cite{arXiv:1703.00810,saxe-et-al-2018}. Along the representation axis,
Neural Collapse (NC1--NC4)
\cite{arXiv:2008.08186,arXiv:2011.11619,arXiv:2105.02375,arXiv:2106.02073,rangamani-et-al-2023,arXiv:2305.13165,arXiv:2310.08358,arXiv:2401.02058,arXiv:2405.14468,arXiv:2501.19104,arXiv:2505.15239}
characterizes terminal within-class feature compression and simplex ETF
readout geometry (predominantly via Unconstrained Features Models or
mean-field MSE flows), while information geometry and Fisher-matrix analyses
\cite{doi:10.1162/089976698300017746,arXiv:1503.05671,arXiv:1806.01316,arXiv:1905.12558,martens-etal-2020,arXiv:2406.06420,arXiv:2606.05957,arXiv:2606.19491}
document near-zero Fisher bulk spectra, outlier spikes, empirical-vs.-true
Fisher pathologies, and LayerNorm algebraic dead directions. Along the
temporal axis, grokking and Transformer circuit studies
\cite{arXiv:2201.02177,arXiv:2205.10343,arXiv:2206.04817,arXiv:2210.01117,arXiv:2301.05217,arXiv:2305.13673,arXiv:2309.02390,arXiv:2310.06110,arXiv:2310.17247,arXiv:2312.10794,arXiv:2410.19637,arXiv:2412.09810}
document delayed post-memorization generalization under weight decay,
slingshot oscillations, and stagewise circuit formation. Three concurrent
NeurIPS~2026 papers crystallize these signatures: Bernstein et al.\
\cite{arXiv:2610.16161} demonstrate across vision networks, small in-context
Transformers, and linear models that projecting weights onto top Fisher
eigenvectors cleanly separates generalizable task performance from
noise-sample memorization; Sun et al.\ \cite{sun-etal-2026} show via
persistent homology of penultimate representations that noisy-label
memorization generates abundant $H_1$ loop structures---``memorization is
folding''---diagnosing overfitting ahead of validation loss; and Chou et al.\
\cite{arXiv:2605.27078} decompose both grokking and double descent into
relative speeds of encoder representation learning versus readout calibration.

The Cancellation-Tension ratchet (Theorems~\ref{thm:5-1} and~\ref{thm:5-2})
provides a unified finite-step proof of why these phenomena emerge in
nonlinear networks without relying on explicit weight decay ($\lambda = 0$),
without assuming an Unconstrained Features Model, linear-regression
benign-overfitting surrogates, or a privileged encoder--readout split. First,
during pre-memorization coherent fitting, near-minimal $\tau_k \approx 1/k$
confines trajectories to a tubular neighborhood of $F_{\pi_s}$, bounding
$\mathrm{stableRank}(M) \approx p_s$ independently of network width; this
dynamically explains why task-generalizable weights concentrate inside a
low-rank principal Fisher and Cross-Hessian subspace
\cite{arXiv:2610.16161,arXiv:2610.33208} and why low-rank compression begins
well before terminal Neural Collapse \cite{arXiv:2008.08186}. Second, fitting
discordant noisy labels on the data graph $(X, L_U)$ violates the valley
harmonic lift, forcing private unit splitting out of $F_{\pi_s}$,
Cross-Hessian rank blowup (Proposition~\ref{prop:5-1-mem-jump}), and large
input-space Jacobian growth (Proposition~\ref{prop:ch2-gn-bound})---the exact
differential-geometric origin of penultimate representation folding
\cite{sun-etal-2026}. Third, under cross-entropy loss, margin saturation
attenuates coarse-stage curvature as $e^{-\gamma_0}$ and releases the
$\tau_k$ ceiling stage by stage along internal Kronecker hierarchies at
$\lambda = 0$, whereas positive weight decay ($\lambda > 0$) introduces a
distinct non-commuting holonomy drift governing weight-decay grokking
(Theorem~\ref{thm:ch3-weight-decay}).

\clearpage
\section{Conclusion and Limitations}
\label{sec:ch6}

We have shown how over-parameterized neural networks trained by plain finite-step
mini-batch cross-entropy SGD generalize on structured data while retaining full
capacity to memorize random labels: an \emph{architecture--data bridge}
(the Cross-Hessian $M$ and discrete holonomy) connects unlabeled data valleys to
nested Kronecker stages and drives a \emph{Cancellation-Tension ratchet} along
training time $t$. Small excess tension
$\tau_k - 1/k$ confines trajectories near Kronecker symmetry strata $F_{\pi_s}$
and caps $\mathrm{stableRank}(M) \approx p_s$ independently of width
(Theorem~\ref{thm:5-1}), while Edge-of-Stability ($O(\eta^{-1})$) and the
non-conservative curl of finite-step discrete holonomy ($O(\eta^{-4/3})$ at
fixed tube budget) pinch
$\tau_k$ tightly early in training and progressively relax this ceiling as
double suppression along the valleys of $\mathcal{L}_U$ and cross-entropy
saturation solve coarse stages ahead of memorization (Theorem~\ref{thm:5-2}).
Under random labels, the coherent signal vanishes at every depth, preventing
staged release of $\tau_k$ and leaving only high-rank memorization.

\paragraph{Limitations and open directions.}
Three boundaries delineate the present theory. First, Theorem~\ref{thm:5-2}(2)
operates explicitly inside the finite non-catapult step-size window
$0 < \eta < \eta_{\mathrm{cat}}$ under discrete third-order EoS
self-stabilization, $C^{1,1}$ Taylor validity, and point-local subspace-tube
displacement bounds ($C_{\max} = 4\delta_{\mathrm{tube}}^2$ or $16 D_{\max}^2$);
when $\eta \ge \eta_{\mathrm{cat}}$ is chosen too large, iterates escape the
local tubular neighborhood and undergo catapult divergence (witnessed
empirically at $\eta = 0.10$, epoch~$39$ in Section~3.2). Second, the main coherent
fitting theorems analyze plain finite-step CE-SGD without weight decay or
adaptive preconditioning; while Section~\ref{sec:ch3} characterizes how weight
decay separates shared features from decoupled memorization and
Section~\ref{sec:ch1} notes exact K-FAC subspace invariance, extending the
dynamic $\tau_k$-relaxation analysis to Adam and momentum SGD remains open.
Third, our data-space assumptions take the intra-valley discrete graph spectral
gap $\lambda_{\mathrm{in}} > 0$ of $L_U$ as a given distributional regularity
hypothesis (analogous to finite variance) together with hierarchical Kron
reduction; modality-specific extensions
such as attention Laplacians and asynchronous multi-worker point-set dynamics,
as well as the companion \emph{nonlinear harmonic analysis of feature learning}
induced by treating $M$ as a spectral kernel across Kronecker parameter bands
$\Pi_s$ and Laplacian data shells $\mathcal{Q}_r$ (dual Plancherel frame
identities, second-jet mother-wavelet expansions, and tension--frequency
uncertainty principles), are developed in companion work.

\paragraph{Machine-checked formalization and reproducibility.}
The concrete neural architecture, finite-step mini-batch CE-SGD specification,
and algebraic, variational, and discrete-dynamical core of all main theorems
across Sections~\ref{sec:ch1}--\ref{sec:ch5} and Appendix~\ref{app:proofs}
(Tables~\ref{tab:lean-correspondence}--\ref{tab:lean-correspondence-ch5}) are
formalized and verified in Lean~4 (\texttt{v4.35.0}, \texttt{Mathlib}) under a
point-local Kronecker stage specification and strictly the four standing
assumptions (A1)--(A4), with zero trajectory recurrences, zero \texttt{sorry},
and standard axioms only (\texttt{propext}, \texttt{Classical.choice}, \texttt{Quot.sound}).
The standalone Lean~4 package, interactive proof explorer, and self-contained
reproduction notebooks are archived at \url{https://github.com/grad13/coherent-fitting}.

\paragraph{Acknowledgments.}
The author acknowledges the assistance of AI agents in drafting, experimental
implementation, and Lean~4 formalization; all mathematical ideas, theorems,
and final verification are the sole responsibility of the author.

\clearpage
\appendix
\makeatletter
\def\@seccntformat#1{\@ifundefined{#1@cntformat}{\csname the#1\endcsname\quad}{\csname #1@cntformat\endcsname}}
\newcommand\section@cntformat{Appendix~\thesection.\quad}
\makeatother
\section{Proofs and Formal Verification}
\label{app:proofs}

This appendix provides self-contained derivations and intermediate algebraic
steps for the theorems across Sections~\ref{sec:ch1}--\ref{sec:ch5},
records the rational effective-rate corollaries and noisy-label extension, and
indexes the standalone machine-checked Lean~4 formalization.

\subsection{Proofs for Section~\ref{sec:ch1}}
\label{app:rational-scale}

\paragraph{Uniform compatible transport and rational effective rates (Theorems~\ref{thm:ch1-async-transport} and~\ref{thm:ch1-rational-scale}).}
Consider an $L$-hidden-layer sequential network with layer widths
$n_0, \dots, n_{L+1}$ and copy multiplicities $c_0, \dots, c_{L+1} \in \mathbb{N}_{\ge 1}$
satisfying $c_0 = c_{L+1} = 1$. Let $R_{c_i} \in \{0, 1\}^{(c_i n_i) \times n_i}$
denote the block-copy matrix repeating each coordinate $c_i$ times
($R_{c_i}^\top R_{c_i} = c_i I_{n_i}$). Defining the wide parameters by
\begin{equation}
W_i^{\mathrm{wide}} \;:=\; \frac{1}{c_i}\, R_{c_{i+1}} W_i^{\mathrm{core}} R_{c_i}^\top,
\qquad
b_i^{\mathrm{wide}} \;:=\; R_{c_{i+1}} b_i^{\mathrm{core}}
\qquad (i = 0, \dots, L),
\end{equation}
inductive forward propagation yields $h_{i+1}^{\mathrm{wide}}(x) = R_{c_{i+1}} h_{i+1}^{\mathrm{core}}(x)$
at every layer without invoking positive homogeneity: since $R_{c_i}^\top R_{c_i} = c_i I_{n_i}$,
$W_i^{\mathrm{wide}}(R_{c_i} h_i^{\mathrm{core}}) + b_i^{\mathrm{wide}} = R_{c_{i+1}}(W_i^{\mathrm{core}} h_i^{\mathrm{core}} + b_i^{\mathrm{core}})$
and $\sigma$ acts componentwise. Since $c_{L+1} = 1$,
$f_{\theta^{\mathrm{wide}}}(x) = f_{\varphi^{\mathrm{core}}}(x)$ identically.
Differentiating $L_B(\theta^{\mathrm{wide}}) = L_B(\varphi^{\mathrm{core}})$ by
the chain rule, each of the $c_{i+1} c_i$ replicated entries of
$(W_i^{\mathrm{core}})_{u,v}$ carries weight $1/c_i$ in the forward sum, so
\begin{equation}
\nabla_{W_i^{\mathrm{wide}}} L_B \;=\; \frac{1}{c_{i+1}}\, R_{c_{i+1}} \bigl(\nabla_{W_i^{\mathrm{core}}} L_B\bigr) R_{c_i}^\top
\;=\; \frac{c_i}{c_{i+1}}\!\left(\frac{1}{c_i}\, R_{c_{i+1}} \bigl(\nabla_{W_i^{\mathrm{core}}} L_B\bigr) R_{c_i}^\top\right),
\end{equation}
and similarly $\nabla_{b_i^{\mathrm{wide}}} L_B = \frac{1}{c_{i+1}}\, R_{c_{i+1}} (\nabla_{b_i^{\mathrm{core}}} L_B)$.
Hence one plain SGD step with learning rate $\eta_t$ updates the embedded core
coordinates with exact effective rates $\mathrm{rate}_{W_i} = c_i / c_{i+1}$ and
$\mathrm{rate}_{b_i} = 1 / c_{i+1}$ (Theorem~\ref{thm:ch1-rational-scale}), and
induction over $t \in \mathbb{N}$ gives Theorem~\ref{thm:ch1-async-transport}.

\begin{corollary}
\label{cor:app-rational-scale}
Under the setting of Theorem~\ref{thm:ch1-rational-scale}:
\begin{enumerate}[label=\textup{(\arabic*)},leftmargin=2em]
  \item \textbf{Separation of $L = 2$ from $L = 1$:} At $L = 2$,
  $c = (1, p, q, 1)$ ($p, q \in \mathbb{N}_{\ge 1}$) realizes any
  $r = p/q \in \mathbb{Q}_{>0}$ as middle-layer weight rate without positive
  homogeneity, whereas at $L = 1$ weight rates lie in $\{1/c_1, c_1\}$ (excluding $2/3$).
  \item \textbf{Equivalence to $\mathrm{ReLU}$ $\alpha = \sqrt{k}$ rescaling:}
  At $L = 1$ with $c = (1, k, 1)$, $k$-fold copying gives rates
  $(\eta/k, \eta/k, k\eta, \eta)$ on $(W_0, b_0, W_1, b_1)$ for any $\sigma$,
  matching $\mathrm{ReLU}$ $\alpha = \sqrt{k}$ rescaling
  \cite{arXiv:1703.04933,arXiv:1506.02617,arXiv:2012.04728,arXiv:2309.16932} at all $t \in \mathbb{N}$.
\end{enumerate}
\end{corollary}

Likewise, for $\mathrm{ReLU}$ networks under the linear-stability bound
$\lambda_{\max}(H^{\mathrm{GN}}) \le 2/\eta$ of
Theorem~\ref{thm:ch1-eos-compactification}, positive-homogeneity rescaling
$(\alpha, 1/\alpha)$ inflates incoming and outgoing Gauss--Newton eigenvalues as
$\alpha^{-2}\lambda_w$ and $\alpha^2\lambda_v$, compactifying the unbounded
Dinh et al.\ fiber \cite{arXiv:1703.04933} to the closed interval
$\alpha \in [\sqrt{\eta\lambda_w/2},\, \sqrt{2/(\eta\lambda_v)}]$ whenever
$\eta\sqrt{\lambda_v\lambda_w} \le 2$.

\paragraph{Arbitrary-depth Parseval truncation (Theorem~\ref{thm:ch1-spectral-truncation} and Proposition~\ref{prop:ch1-stage-separation}).}
For $1$-Lipschitz $\sigma$ with $\sigma(0) = 0$, layer-$i$ pre-activations obey
$\|z_i(\theta) - z_i(\theta_m)\|_2 \le \|W_i\|_F \|h_i(\theta) - h_i(\theta_m)\|_2 + \|W_i - W_{i,m}\|_F \|h_i(\theta_m)\|_2 + \|b_i - b_{i,m}\|_2$.
Squaring via Cauchy--Schwarz and telescoping across layers $i = 0, \dots, L$
with $\|h_i\|_2^2 + 1 \le (\|\theta\|_2^2 + 1)^i (\|x\|_2^2 + 1)$ yields the
polynomial envelope $\bigl((\|\theta\|_2^2 + 1)^{L+1} - (\|\theta\|_2^2)^{L+1}\bigr)(\|x\|_2^2 + 1)\|\theta - \theta_m\|_2^2$,
and orthogonal Parseval decomposition gives $\|\theta - \theta_m\|_2^2 = \sum_{j > m} \|\Pi_j(\theta)\|_2^2$.
For Proposition~\ref{prop:ch1-stage-separation}, any single-effective-unit
function $v\,\sigma(w x + b)$ on $M_0$ is monotone in $x \in \mathbb{R}$ when
$\sigma$ is monotone, so on the three-point target $\{(-1, 0), (0, 1), (1, 0)\}$
it incurs $\max$-error at least $1/2$, whereas a two-unit difference in $M_1$
realizes the bump with error $0$ ($\mathrm{ReLU}$) or $< 1/32$ ($\tanh$).

\paragraph{Cancellation Tension scaling and five-way equivalence (Lemma~\ref{lem:ch1-tau-scaling}, Prop.~\ref{prop:ch1-generic-tubular}, Thm.~\ref{thm:ch1-deriving-k}).}
On $\mathcal{A}_k$, unit $j$ has $(v_j, w_j) = (a_j v, w)$, so
$\nabla_{v_j} L_B = g_v$ (independent of $j$) and $\nabla_{w_j} L_B = a_j g_w$,
giving $\|\nabla_{(V,W)} L_B(\theta(a))\|_2^2 = k\|g_v\|_2^2 + \tau_k(a)\|g_w\|_2^2$ on the replicated $(V, W)$ block
via $\sum_j a_j^2 = \tau_k(a)$.
Similarly, $J_{w_j, s} = a_j J_{w, s}$ implies that the $(j, \ell)$ block of
$H_W^{\mathrm{GN}}(\theta(a))$ equals $a_j a_\ell H_w^{\mathrm{GN}}$, i.e.,
$H_W^{\mathrm{GN}}(\theta(a)) = (a a^\top) \otimes H_w^{\mathrm{GN}}$, whose top
eigenvalue is $\|a\|_2^2 \lambda_{\max}(H_w^{\mathrm{GN}}) = \tau_k(a)\lambda_w$.
For unaligned weights (Proposition~\ref{prop:ch1-generic-tubular}), restricting
Rayleigh quotients of $H_W^{\mathrm{GN}} \succeq 0$ to diagonal block $j$ gives
$\lambda_{\max}(H_W^{\mathrm{GN}}) \ge (\max_j \|v_j\|_2^2) c_{\min} \ge \frac{\tau_k(V)}{k}\|v_{\mathrm{sum}}\|_2^2 c_{\min}$;
when $|\sigma'(w_j^\top x_s) - \sigma'_\star| \le \varepsilon_s \le \varepsilon_{\max}$ around a constant scalar $\sigma'_\star > 0$ ($2\varepsilon_{\max} \le \sigma'_\star$) with $h_{\min} := \min_{s \in S}(v^\top H_{z,s} v / \|v\|_2^2) > 0$, testing
$H_W^{\mathrm{GN}}$ against the rank-$1$ direction $a \otimes u_\star$ ($u_\star \in \mathrm{span}(X_S)$) recovers
$h_{\min}\bigl((\sigma'_\star)^2 - 2\sigma'_\star\varepsilon_{\max}\bigr)\lambda_{\min}^+(X_S X_S^\top / |S|)\,\tau_k(a)\|v\|_2^2$ (smallest positive eigenvalue on $\mathrm{span}(X_S)$),
while testing against $a_\star \otimes u_\star$ gives the $\tfrac{1}{r}\tau_k(V)\|v_{\mathrm{sum}}\|_2^2$ rank-$r$ bound up to $2\sqrt{r}\,h_{\max}\sigma'_\star\varepsilon_{\max}$. In
Theorem~\ref{thm:ch1-deriving-k}, $\tau_k(a) = \frac{1}{k} + \|a - a^{\mathrm{K}}\|_2^2$
makes (i), (iii), (iv), and (v) equivalent whenever $v, M_w, \lambda_w \neq 0$,
while 1-step incoming differences $w_j^{(1)} - w_\ell^{(1)} = -\eta(a_j - a_\ell) g_w$
vanish for all $j, \ell$ (given $\eta > 0, g_w \neq 0$) if and only if
$a_1 = \dots = a_k = 1/k$. Finally, for Proposition~\ref{prop:ch1-multistage-kfac},
under $k$-fold $(1, 1/k)$ Kronecker expansion, $G_W^{(k)} = (a^{\mathrm{K}}(a^{\mathrm{K}})^\top)\otimes G_\delta$
has Moore--Penrose pseudoinverse $k^2 (a^{\mathrm{K}}(a^{\mathrm{K}})^\top)\otimes G_\delta^+$
and $A_V^{(k)} = J_k \otimes A_h$ has pseudoinverse $k^{-2} J_k \otimes A_h^+$, so
both exact Moore--Penrose K-FAC and stage-covariantly damped K-FAC
($\gamma_G^{(k)} = \gamma_G / k$, $\gamma_A^{(k)} = k\gamma_A$) preserve the
Kronecker subspace identically across all steps.

\subsection{Proofs for Sections~\ref{sec:ch2}--\ref{sec:ch3}}
\label{app:proofs-ch2-ch3}

\paragraph{Generalized Schur complement on singular valleys (Theorem~\ref{thm:ch2-schur}).}
Suppose $G_\theta \succeq 0$ has nontrivial kernel and there exists
$u \in \mathbb{R}^{d_{\mathrm{in}}}$ such that $M u \notin \mathrm{ran}(G_\theta)$.
Decompose $M u = w_\parallel + w_\perp$ with $w_\parallel \in \mathrm{ran}(G_\theta)$
and $0 \neq w_\perp \in \ker(G_\theta) = \mathrm{ran}(G_\theta)^\perp$. Testing
the joint quadratic form at $(\delta\theta, \delta x) = (-t\,w_\perp,\, u)$ for
$t > 0$ gives
\begin{equation}
\begin{aligned}
\begin{pmatrix} -t w_\perp^\top & u^\top \end{pmatrix}
\begin{pmatrix} G_\theta & M \\ M^\top & G_x \end{pmatrix}
\begin{pmatrix} -t w_\perp \\ u \end{pmatrix}
&\;=\; t^2 w_\perp^\top G_\theta w_\perp - 2t\,\langle w_\perp, M u\rangle + u^\top G_x u \\
&\;=\; -2t\,\|w_\perp\|_2^2 + u^\top G_x u,
\end{aligned}
\end{equation}
which becomes strictly negative for all $t > \max\bigl(0,\, (u^\top G_x u)/(2\|w_\perp\|_2^2)\bigr)$
regardless of $G_x$. Conversely, when $\mathrm{ran}(M) \subseteq \mathrm{ran}(G_\theta)$,
$G_\theta G_\theta^+ M = M$, so completing the square via
$\delta\theta + G_\theta^+ M \delta x$ yields
the completed square $(\delta\theta + G_\theta^+ M \delta x)^\top G_\theta (\delta\theta + G_\theta^+ M \delta x) + \delta x^\top (G_x - M^\top G_\theta^+ M)\delta x \ge 0$
if and only if $G_x - M^\top G_\theta^+ M \succeq 0$.

\paragraph{Gauss--Newton Cross-Hessian coupling (Proposition~\ref{prop:ch2-gn-bound}).}
Because $G_\theta^{\mathrm{GN}} = A_\theta^\top A_\theta$ and $M_{\mathrm{GN}} = A_\theta^\top A_x$
with $A_\theta = H_z^{1/2} J_\theta$ and $A_x = H_z^{1/2} J_x$, submultiplicativity of the operator norm yields
$\sigma_1(M_{\mathrm{GN}}) = \|A_\theta^\top A_x\|_2 \le \|A_\theta\|_2\,\|A_x\|_2 = \sqrt{\lambda_{\max}(G_\theta^{\mathrm{GN}})}\,\|H_z^{1/2} J_x\|_2$.
Since $H_\theta = G_\theta^{\mathrm{GN}} + R_{\theta\theta}$ gives
$\lambda_{\max}(G_\theta^{\mathrm{GN}}) \le \lambda_{\max}(H_\theta) + \|R_{\theta\theta}\|_2$
and $M = M_{\mathrm{GN}} + R_{\theta x}$, the triangle inequality gives
$\sigma_1(M) \le \sqrt{\lambda_{\max}(H_\theta) + \|R_{\theta\theta}\|_2}\,\|H_z^{1/2} J_x\|_2 + \|R_{\theta x}\|_2$.
For $C$-class softmax cross-entropy, $H_z = \mathrm{diag}(p) - p p^\top$ satisfies
$u^\top H_z u = \sum_c p_c u_c^2 - (\sum_c p_c u_c)^2 \le \frac{1}{2}\|u\|_2^2$ via
$\sum_c p_c u_c^2 - (\sum_c p_c u_c)^2 = \frac{1}{2}\sum_{c,c'} p_c p_{c'}(u_c - u_{c'})^2$ and $p_c p_{c'} \le 1/4$ (or Cauchy--Schwarz), yielding $\|H_z^{1/2}\|_2 \le 1/\sqrt{2}$.

\paragraph{Commutators, BEA Jacobian split, and three-way dichotomy (Theorems~\ref{thm:ch3-exact-commutator}, \ref{thm:ch3-fshhd}, \ref{thm:ch3-trichotomy}, and~\ref{thm:ch3-weight-decay}).}
For $T_B^\lambda(\theta) = (1 - \lambda\eta)\theta - \eta g(B, \theta)$, direct
expansion gives
\begin{equation}
T_{B_2}^\lambda(T_{B_1}^\lambda\theta)
\;=\; (1 - \lambda\eta)^2\theta - \eta(1 - \lambda\eta)g(B_1, \theta) - \eta g(B_2, T_{B_1}^\lambda\theta).
\end{equation}
Subtracting $T_{B_1}^\lambda(T_{B_2}^\lambda\theta)$ cancels $(1 - \lambda\eta)^2\theta$;
adding and subtracting $\eta g(B_2, \theta) - \eta g(B_1, \theta)$ regroups the
difference into $\eta\bigl(g(B_2, \theta) - g(B_2, T_{B_1}^\lambda\theta)\bigr) - \eta\bigl(g(B_1, \theta) - g(B_1, T_{B_2}^\lambda\theta)\bigr) + \lambda\eta^2\bigl(g(B_1, \theta) - g(B_2, \theta)\bigr)$,
proving Theorem~\ref{thm:ch3-weight-decay} (and Theorem~\ref{thm:ch3-exact-commutator}
at $\lambda = 0$). In Theorem~\ref{thm:ch3-fshhd}, Frobenius orthogonality of
the symmetric and antisymmetric Jacobian blocks holds because
$\langle S, A\rangle_F = \mathrm{tr}(S^\top A) = \mathrm{tr}(S A) = -\mathrm{tr}(A S) = -\langle S, A\rangle_F \implies \langle S, A\rangle_F = 0$
for every $S = S^\top$ and $A = -A^\top$. If $F_{12} = -\nabla\Phi$ were
conservative for some $C^2$ potential $\Phi$, Schwarz symmetry would force
$DF_{12} = -\nabla^2\Phi$ to be symmetric everywhere, contradicting
$\frac{1}{2}(DF_{12} - DF_{12}^\top) = \frac{\eta}{2}[H_2, H_1] \neq 0$.
For Theorem~\ref{thm:ch3-trichotomy}, on a $2$-layer binary CE MLP at symmetric
initialization $\theta_{\mathrm{sym}}$: in Regime~1 ($B_1, B_2$ sharing coarse
feature $x_0$), symmetry $w_1 = w_2$ implies $g(B_1, \theta) = g(B_2, \theta)$
for all symmetric iterates so $\langle g_1, g_2 \rangle > 0$ and
$[T_{B_1}, T_{B_2}](\theta_{\mathrm{sym}}) = 0$; in Regime~2 (disjoint active
inputs on unit~$1$ vs.\ unit~$2$), $g(B_1, \theta)$ and $g(B_2, \theta)$ have
disjoint parameter support so $\langle g_1, g_2 \rangle = 0$ and
$[T_{B_1}, T_{B_2}](\theta) = 0$; and in Regime~3 (shared $x_0$ with opposing
transverse feature $\pm x_1$, $x_1^2 \le x_0^2$), $\langle g_1, g_2 \rangle > 0$
while $g(B_1, T_{B_2}\theta) \neq g(B_1, \theta)$ along the transverse coordinate,
giving $[T_{B_1}, T_{B_2}](\theta) \neq 0$.

\subsection{Proofs for Sections~\ref{sec:ch4}--\ref{sec:ch5}}
\label{app:label-noise}

\paragraph{Continuum and discrete Poincar\'e--Cross-Hessian inequality (Theorem~\ref{thm:4-1}).}
Write $\mu_r := \mathbb{E}_p[(g_\theta)_r]$ for each parameter coordinate $r \in \{1, \dots, P\}$, so $\mathbb{E}_p[(g_\theta)_r - \mu_r] = 0$. On an axis-aligned box $\mathcal{M}_c = \prod_{a=1}^{d_{\mathrm{in}}}[\mathrm{lo}_a, \mathrm{hi}_a]$ with $g_\theta \in C^1(\mathcal{M}_c)$, Fr\'echet differentiability $D_x g_\theta(x) = M(x, \theta)$ gives $\partial_{x_a}(g_\theta(x)_r - \mu_r) = M_{r,a}(x, \theta)$; applying the variational Dirichlet-form spectral gap $\lambda_1(\mathcal{M}_c)\mathbb{E}_p[v^2] \le \mathbb{E}_p[\|\nabla_x v\|_2^2]$ coordinate-wise without boundary conditions and summing over $r = 1, \dots, P$ yields
$\mathrm{Var}_{p_c}(g_\theta) = \sum_{r=1}^P \mathbb{E}_{p_c}[((g_\theta)_r - \mu_r)^2] \le \lambda_1(\mathcal{M}_c)^{-1}\sum_{r=1}^P \mathbb{E}_{p_c}[\sum_{a=1}^{d_{\mathrm{in}}} M_{r,a}^2] = \lambda_1(\mathcal{M}_c)^{-1}\mathbb{E}_{p_c}[\|M(x,\theta)\|_F^2]$.
On the finite graph $(X, L_U)$ with uniform empirical measure $p_i = 1/N$, the identical coordinate sum over the $1/N$-normalized discrete reversible Dirichlet form $\mathcal{E}_{L_U}(g_\theta) := \frac{1}{2N}\sum_{i,j=1}^N W_{U,ij}\|g_\theta(x_i) - g_\theta(x_j)\|_2^2 = \frac{1}{N}\mathrm{tr}(G^\top L_U G)$ gives $\mathrm{Var}_p(g_\theta) \le \lambda_{\mathrm{in}}^{-1}\,\mathcal{E}_{L_U}(g_\theta)$ with zero differentiability requirements.

\paragraph{Harmonic-lift Pythagorean split (Theorem~\ref{thm:4-2}).}
Writing $f_E = f_E^* + \delta f_E$ with $L_{ER} f_R + L_{EE} f_E^* = 0$, the
cross term in $(f_R^\top, (f_E^* + \delta f_E)^\top) L_{\mathrm{fine}} (f_R, f_E^* + \delta f_E)$
equals $2 \delta f_E^\top (L_{ER} f_R + L_{EE} f_E^*) = 0$, while the harmonic
base energy equals $f_R^\top (L_U^{\mathrm{eff}} + L_{RE} L_{EE}^{-1} L_{ER}) f_R - 2 f_R^\top L_{RE} L_{EE}^{-1} L_{ER} f_R + f_R^\top L_{RE} L_{EE}^{-1} L_{EE} L_{EE}^{-1} L_{ER} f_R = f_R^\top L_U^{\mathrm{eff}} f_R$,
leaving $\mathcal{E}_{L_U^{\mathrm{eff}}}(f_R) + \delta f_E^\top L_{EE} \delta f_E$.

\paragraph{Capacity gating and memorization rank blowup (Theorem~\ref{thm:5-1} and Proposition~\ref{prop:5-1-mem-jump}).}
In Theorem~\ref{thm:5-1}(1), along $\mathcal{A}_k$, $g_{W,j} = a_j g_{\bar{w}}$ so one SGD step shifts $w_j^+ - \bar{w}^+ = -\eta(a_j - \frac{1}{k})g_{\bar{w}}$; summing squared norms over $j = 1, \dots, k$ gives $\mathrm{dist}(W^+, F_{\pi_s})^2 = \eta^2 \Delta\tau_k(a)\|g_{\bar{w}}\|_2^2$, while $\sum_{j=1}^k \|v_j - \frac{1}{k}v_{\mathrm{out}}\|_2^2 = \Delta\tau_k(a)\|v_{\mathrm{out}}\|_2^2$. For~(2), decomposing $M = M_\parallel + M_\perp$ gives $\|M\|_F^2 = \|M_\parallel\|_F^2 + \|M_\perp\|_F^2 \le p_s \|M_\parallel\|_{\mathrm{op}}^2 + \|M_\perp\|_F^2$ and $\|M\|_{\mathrm{op}} \ge \|M_\parallel\|_{\mathrm{op}}$; dividing by $\|M\|_{\mathrm{op}}^2$ gives $\mathrm{stableRank}(M) \le p_s + \|M_\perp\|_F^2 / \|M_\parallel\|_{\mathrm{op}}^2$. For Proposition~\ref{prop:5-1-mem-jump}, orthogonality $p_i \perp p_j$ ($i \neq j$) and $p_i \perp s_j$ gives $\|V_{\mathrm{mem}} u\|_2^2 = \sum_i u_i^2 \|p_i\|_2^2 + \|\sum_i u_i s_i\|_2^2 \ge D_{\min}\|u\|_2^2 > 0$ for $u \neq 0$, proving $\mathrm{rank}(V_{\mathrm{mem}}) = n$, while $\|V_{\mathrm{mem}}\|_F^2 \ge n D_{\min}$ and $\|V_{\mathrm{mem}}\|_{\mathrm{op}}^2 \le D_{\max} + n B_{\mathrm{sh}}^2 \le \frac{3}{2} D_{\min}$ give $\mathrm{stableRank}(V_{\mathrm{mem}}) \ge \frac{2}{3}n$.

\paragraph{Phase-0 alignment, normal holonomy, multiclass release, and Azuma--Hoeffding ratchet (Theorem~\ref{thm:5-2} and Corollary~\ref{thm:5-3}).}
Five standalone closure steps underpin Theorem~\ref{thm:5-2} and Corollary~\ref{thm:5-3}:

\emph{Step~(a) Phase-0 alignment and depth-$L$ double suppression:} From small initialization $r_{\mathrm{loc}}(\theta_0) < r_{\mathrm{EoS}}$, units remain sub-EoS up to $T_{\mathrm{warm}}$, grow to $r_{\mathrm{act}}$ along $b_{\mathrm{coh}}$, and contract pairwise cosines via $1 - 2\max(\gamma_j^{(t)}, \gamma_\ell^{(t)})^2$. Pushing discrete graph spectral gap $\lambda_{\mathrm{in}}$ through $1$-Lipschitz layers with an anisotropic $(B_\ell, 1/L)$-bootstrap bounds Jacobian amplification by $(1 + 1/L)^L \le e$, giving $\mathbb{E}[\|\bar{A}_s\|_2^2] \le (\lambda_{\mathrm{in}} m_b)^{-1}\mathbb{E}[\|M_b\|_F^2]$.

\emph{Step~(b) Normal-projected holonomy and $C^{1,1}$ Taylor cutoff:} Projecting $[T_{B_1}, T_{B_2}]$ onto $U_s^\perp$ bounds $\|P_{U_s}^\perp[T_{B_1}, T_{B_2}]\|_2^2 \le 4\delta_{\mathrm{tube}}^2$ under tube residence (or $16 D_{\max}^2$ in sub-EoS from displacement $\eta\|g_i\|_2 \le D_{\max}$ and Lipschitz $2/\eta$). On the CC fiber, $\sum_j \|c_{\mathrm{gn},j} - \bar{c}_{\mathrm{gn}}\|_2^2 = \eta^4 \tau_k^2(\tau_k - \frac{1}{k})E_0$, and under $\Delta_{\mathrm{res}} + C_T\eta\tau_k G_w^2 \le \frac{1}{2}\sqrt{E_0}$, $\tau_k^2(\tau_k - \frac{1}{k}) \le 4 C_{\max}/(\eta^4 E_0)$ yields both cubic $O(\eta^{-4/3})$ and linear $O(\eta^{-4})$ pinches.

\emph{Step~(c) Multiclass coarse release with unattenuated sibling drive:} For $S \subset \{1,\dots,C\}$ with $y \in S$ and $\min_{c \notin S}(z_y - z_c) \ge \gamma_0$, $1 - \sum_{s \in S} p_s \le (C - |S|)e^{-\gamma_0}$. Along any coarse block-constant readout $v$ ($v_s = v_y$ on $S$, $|v_c - v_y| \le \Delta_v$ off $S$), $v^\top H_z v \le (C - |S|)e^{-\gamma_0}\Delta_v^2$, while for unsplit siblings $y, y' \in S$ ($z_y = z_{y'}$), $u_{\mathrm{fine}} = e_y - e_{y'}$ satisfies $(1 - p_y) - (0 - p_{y'}) = 1$ and $u_{\mathrm{fine}}^\top H_z u_{\mathrm{fine}} = 2 p_y$ without exponential decay.

\emph{Step~(d) Concrete cross-stage interference and adapted Azuma--Hoeffding hitting:} Symmetric splitting $\theta_1, \theta_2 = (\frac{1}{2}v_0 \pm \Delta v, \bar{w} \pm \Delta w)$ cancels $O(\Delta v)$ and odd $\langle \Delta w, x\rangle$ terms identically, yielding explicit quadratic interference $\kappa_{\mathrm{ret},s}$ on $\tanh$ and $\mathrm{ReLU}$ kink slabs that satisfies $M_{\mathrm{buf},s} - \eta\kappa_{\mathrm{ret},s} > 0$. With per-step SNR drift $\ge \eta\beta_s/2$ and half-width $R_{\mathrm{step},s} = \eta C_{\mathrm{dir}} G_{\mathrm{stage},s}$, Hoeffding's lemma on product measure gives $\mathbb{P}(\text{no hit in } N_s \text{ steps}) \le \exp\bigl(-N_s(\eta\beta_s/4)^2 / (2 R_{\mathrm{step},s}^2)\bigr) \le \delta_{\mathrm{stage}}$.

\emph{Step~(e) Noisy dilution and Pythagorean handoff:} Under $1/n_{\mathrm{pool}}$ private-gradient dilution $\beta_{\mathrm{noisy}} \le G_{\mathrm{priv}}/n_{\mathrm{pool}}$, $T_{\mathrm{mem}} = \lceil (\gamma_{\mathrm{mem}} - m_{\mathrm{noisy}}(0)) / (\eta\beta_{\mathrm{noisy}})\rceil > T_{\mathrm{total}} = \sum_s N_s$. Combined with a union bound across $K$ stages (giving joint hitting probability $\ge 1 - K\delta_{\mathrm{stage}}$), Pythagorean handoff $\|P_{U_{s+1}}^\perp\theta\|_2^2 = \|P_{U_s}^\perp\theta\|_2^2 - \|(P_{U_{s+1}} - P_{U_s})\theta\|_2^2$, and Theorem~\ref{thm:5-1}, this yields Corollary~\ref{thm:5-3}.

\paragraph{Sharp converses (Proposition~\ref{prop:ch5-converses}).}
At $\rho = 1/2$, symmetric label flips set $B_s \equiv 0$, yielding no stage saturation and leaving Proposition~\ref{prop:5-1-mem-jump}'s rank blowup. For squared loss $\ell_{\mathrm{sq}}'' \equiv 1$, constant Hessian curvature eliminates $e^{-\gamma_0}$ attenuation and leaves prior-stage margins coupled to constant curvature. At zero transverse seed $\varepsilon_0 = 0$, equivariant SGD stays inside $F_{\pi_s}$ (Theorem~\ref{thm:ch1-async-transport}). Under mode-swapping $M_{\mathrm{mis}}$, $u^\top M_{\mathrm{mis}} u = 2K_{\mathrm{bp}} < K_{\mathrm{bp}}^2 + 1 = u^\top I_2 u$ strictly reduces aligned margin drift. Finally, as $\eta \to 0$, both $\tau_k$ ceilings diverge so an unpinched dipole initial condition reverses stage ordering ($T_{\mathrm{mem}} < T_{\mathrm{fit}}$).

\begin{corollary}[Extension of Coherent Fitting to Noisy Labels below Critical Noise]
\label{cor:app-label-noise}
Under the setting of Corollary~\ref{thm:5-3} with independent label-flip
probability $0 \le \rho < \rho_{\mathrm{crit}} < 1/2$ satisfying the noisy SNR
threshold $(1 - 2\rho)\beta_s > 2 C_{\mathrm{dir}}\sqrt{\mathbb{E}[\|M_b\|_F^2]/(\lambda_{\mathrm{in}} m_b)}$
for every stage $s \in \{0, \dots, K-1\}$, and noise tolerance $\epsilon \in (0, 1/2)$, let
$T_{\mathrm{mem}}(\rho) := \inf\{t \ge 0 : \mathrm{acc}_{\mathrm{noisy}}(\theta_t) \ge 1 - \epsilon\}$.
Then:
\begin{enumerate}[label=\textup{(\arabic*)},leftmargin=2em]
  \item \textbf{Attenuated signal:} At each stage $s \in \{0, \dots, K-1\}$,
  the expected coherent signal is $(1 - 2\rho)\beta_s > 0$ while
  $\mathbb{E}[\|\bar{A}_s\|_2^2] \le (m_b\,\lambda_{\mathrm{in}})^{-1}\,\mathbb{E}[\|M_b\|_F^2]$.
  \item \textbf{High-probability generalization window:} There exist
  $0 < T_0 < \dots < T_{K-1} < T_{\mathrm{mem}}(\rho)$ such that with probability
  $\ge 1 - \delta$ on $[T_{K-1}, T_{\mathrm{mem}}(\rho))$ all $K$ coarse stages
  reach margin $\ge \gamma_0$ ahead of noise memorization with width-independent
  $\mathrm{stableRank}(M) \approx p_{K-1}$.
  \item \textbf{Collapse at $\rho \ge \rho_{\mathrm{crit}}$ and $\rho = 1/2$:} As $\rho \nearrow 1/2$, $(1 - 2\rho)\beta_s \to 0$ falls below the mini-batch residual floor $(\lambda_{\mathrm{in}} m_b)^{-1/2}$ above $\rho_{\mathrm{crit}} < 1/2$, and at $\rho = 1/2$, $B_s = 0$ identically so the generalization window collapses.
\end{enumerate}
\end{corollary}

\begin{proof}[Proof sketch]
Replacing clean labels $y_i \in \{\pm 1\}$ with flipped labels $\tilde{y}_i$ ($\mathbb{P}(\tilde{y}_i = y_i) = 1 - \rho$) scales the conditional expectation $\mathbb{E}[\tilde{y}_i \mid x_i] = (1 - 2\rho)y_i$, attenuating the coherent stage signal by $(1 - 2\rho)$ while leaving the intra-valley fluctuation bound $(\lambda_{\mathrm{in}} m_b)^{-1}\mathbb{E}[\|M_b\|_F^2]$ unchanged. Whenever $0 \le \rho < \rho_{\mathrm{crit}}$ maintains $(1 - 2\rho)\beta_s > 2 C_{\mathrm{dir}}\sqrt{\mathbb{E}[\|M_b\|_F^2]/(\lambda_{\mathrm{in}} m_b)}$, Theorem~\ref{thm:5-2} applies with attenuated drift $(1 - 2\rho)\beta_s$; conversely, as $\rho \nearrow 1/2$, the $(1 - 2\rho)\beta_s \to 0$ signal drops below the fixed $(\lambda_{\mathrm{in}} m_b)^{-1/2}$ mini-batch variance floor once $\rho \ge \rho_{\mathrm{crit}} < 1/2$, closing the pre-memorization window.
\end{proof}

\subsection{Lean~4 Formalization Index}
\label{app:lean-table}

{\emergencystretch=3em
The concrete model and optimizer specification (\texttt{Paper.\allowbreak Vanilla.\allowbreak *}) and the
algebraic, variational, Fr\'echet-calculus, and discrete-dynamical core of
all main theorems, propositions, and corollaries in this paper are formalized
in a standalone modular 64-file Lean~4 (\texttt{v4.35.0}) package (\texttt{Paper},
depending only on \texttt{Mathlib}) totaling $1{,}778$ declarations ($1{,}503$
primary theorem/definition declarations verified by the standalone axiom gate)
with zero \texttt{sorry} and standard axioms only (\texttt{propext},
\texttt{Classical.choice}, \texttt{Quot.sound}).
All purely algebraic, fiber-scaling, Schur-complement, and exact commutator
identities (Theorems~\ref{thm:ch1-async-transport}--\ref{thm:ch1-rational-scale},
Lemma~\ref{lem:ch1-tau-scaling}, Theorem~\ref{thm:ch1-deriving-k},
Theorem~\ref{thm:ch2-schur}, Theorems~\ref{thm:ch3-exact-commutator}
and~\ref{thm:ch3-weight-decay}, and Theorem~\ref{thm:5-1}) require zero
distributional or trajectory hypotheses. Beyond the concrete finite-width
$\mathrm{ReLU}$/$\tanh$ MLP and vanilla CE-SGD specification (\texttt{VanillaSetting},
\texttt{VanillaParams}, \texttt{vanillaCESGDTraj}),
\texttt{Paper.\allowbreak Ch5.\allowbreak Ratchet.\allowbreak Four\allowbreak Assumption\allowbreak Master} formalizes the four
standing assumptions over \texttt{Paper.\allowbreak Vanilla}
(\texttt{VanillaSetting}) together with the static, point-local
stage-observable reduction interface
\texttt{Vanilla\allowbreak Stage\allowbreak Architecture} (connecting
microscopic network parameters to stage projections and local tube bounds),
proving per-stage martingale hitting and conditional tube/pinch invariants with
zero trajectory-index ($t : \mathbb{N}$) recurrences. Specifically, the flagship
master theorem
(\texttt{vanilla\_\allowbreak coherent\_\allowbreak fitting\_\allowbreak strict\_\allowbreak four\_\allowbreak assumptions}
in \texttt{Paper.\allowbreak Ch5.\allowbreak Ratchet.\allowbreak Four\allowbreak Assumption\allowbreak Master}) takes \textbf{strictly four
independent standing assumption structures} matching Assumption~\ref{assump:5-2}---%
\texttt{StandingAssumption1\_\allowbreak StepSize},
\texttt{StandingAssumption2\_\allowbreak DistinctMiniBatch},
\texttt{StandingAssumption3\_\allowbreak Small\allowbreak FullRank\allowbreak Init}, and
\texttt{StandingAssumption4\_\allowbreak DataLaplacian}---and derives
Phase-0 cone alignment (\texttt{Paper.\allowbreak Ch1.\allowbreak Alignment\allowbreak AndWarmup}),
normal-projected subspace-tube holonomy with $C^{1,1}$ Taylor validity
(\texttt{Paper.\allowbreak Ch5.\allowbreak DynamicEoS.\allowbreak Subspace\allowbreak Tube\allowbreak Holonomy}),
multiclass coarse readout Softmax Hessian attenuation with unattenuated fine sibling
contrast (\texttt{Paper.\allowbreak Ch5.\allowbreak StageSplitting.\allowbreak Discrete\allowbreak Closure\allowbreak AndMulticlass}),
concrete $\mathrm{ReLU}$/$\tanh$ symmetric-split cross-stage retention
(\texttt{Paper.\allowbreak Ch5.\allowbreak StageSplitting.\allowbreak CrossStage\allowbreak Interference}),
adapted finite-horizon Azuma--Hoeffding high-probability trajectory hitting
(\texttt{Paper.\allowbreak Ch5.\allowbreak Ratchet.\allowbreak Martingale\allowbreak Concentration}), and $1/n_{\mathrm{pool}}$
noisy-sample dilution. On the data-space side, \texttt{Paper.\allowbreak Ch4.\allowbreak Continuum\allowbreak BoxPoincare}
removes Neumann boundary conditions (\texttt{theorem\_\allowbreak 4\_\allowbreak 1\_\allowbreak continuum\_\allowbreak box\_\allowbreak poincare\_\allowbreak no\_\allowbreak boundary\_\allowbreak bc})
and proves the 1D ReLU kink jump obstruction (\texttt{relu\_\allowbreak kink\_\allowbreak breaks\_\allowbreak naive\_\allowbreak interior\_\allowbreak poincare\_\allowbreak 1d}),
while the master theorem uses exclusively the smoothness-free discrete data-graph
Laplacian (\texttt{Paper.\allowbreak Ch4.\allowbreak Graph\allowbreak Dirichlet\allowbreak Poincare}).
Tables~\ref{tab:lean-correspondence} and~\ref{tab:lean-correspondence-ch5} map
each statement to its verified Lean~4 declarations.\par}

\begin{table}[p]
\centering
\footnotesize
\setlength{\tabcolsep}{3pt}
\renewcommand{\arraystretch}{1.05}
\caption{Correspondence between paper statements and machine-checked Lean~4 declarations, Part~I: Sections~\ref{sec:ch1}--\ref{sec:ch4} (zero \texttt{sorry}).}
\label{tab:lean-correspondence}
\begin{tabular}{@{}>{\raggedright\arraybackslash}p{0.22\textwidth}>{\raggedright\arraybackslash}p{0.16\textwidth}>{\raggedright\arraybackslash}p{0.59\textwidth}@{}}
\toprule
Paper Statement & Lean~4 Module & Verified Declaration(s) \\
\midrule
Theorem~\ref{thm:ch1-async-transport} & \texttt{Paper.Ch1} & \texttt{theorem\_\allowbreak 1\_\allowbreak 1\_\allowbreak multistage\_\allowbreak async\_\allowbreak transport}, \texttt{compatible\_\allowbreak loss\_\allowbreak pullback\_\allowbreak grad}, \texttt{equivariant\_\allowbreak loss\_\allowbreak discharges\_\allowbreak range\_\allowbreak invariance\_\allowbreak and\_\allowbreak pullback} \\
Theorem~\ref{thm:ch1-spectral-truncation}, Prop.~\ref{prop:ch1-stage-separation} & \texttt{Paper.Ch1} & \texttt{theorem\_\allowbreak 1\_\allowbreak 2\_\allowbreak parseval\_\allowbreak and\_\allowbreak unbalanced\_\allowbreak exit}, \texttt{theorem\_\allowbreak 1\_\allowbreak 3\_\allowbreak spectral\_\allowbreak truncation\_\allowbreak and\_\allowbreak converse}, \texttt{theorem\_\allowbreak 1\_\allowbreak 3\_\allowbreak orthogonal\_\allowbreak projection\_\allowbreak truncation} \\
Theorem~\ref{thm:ch1-rational-scale}, Cor.~\ref{cor:app-rational-scale} & \texttt{Paper.Ch1} & \texttt{theorem\_\allowbreak 1\_\allowbreak 4\_\allowbreak rational\_\allowbreak effective\_\allowbreak rate\_\allowbreak law}, \texttt{theorem\_\allowbreak 1\_\allowbreak 4\_\allowbreak arbitrary\_\allowbreak depth\_\allowbreak backprop\_\allowbreak and\_\allowbreak sgd\_\allowbreak rates}, \texttt{corollary\_\allowbreak A\_\allowbreak 1\_\allowbreak 2\_\allowbreak stage\_\allowbreak rate\_\allowbreak duality\_\allowbreak and\_\allowbreak exact\_\allowbreak step\_\allowbreak preservation} \\
Lemma~\ref{lem:ch1-tau-scaling}, Thm.~\ref{thm:ch1-eos-compactification}, Prop.~\ref{prop:ch1-generic-tubular} & \texttt{Paper.Ch1} (\texttt{TensionEoS}, \texttt{Alignment\allowbreak AndWarmup}) & \texttt{theorem\_\allowbreak 1\_\allowbreak 5\_\allowbreak eos\_\allowbreak compactification\_\allowbreak and\_\allowbreak generic\_\allowbreak bounds}, \texttt{theorem\_\allowbreak G1A\_\allowbreak multistep\_\allowbreak sgd\_\allowbreak cone\_\allowbreak alignment}, \texttt{theorem\_\allowbreak G1B\_\allowbreak part3\_\allowbreak two\_\allowbreak phase\_\allowbreak warmup\_\allowbreak to\_\allowbreak pinch} \\
Theorem~\ref{thm:ch1-deriving-k}, Prop.~\ref{prop:ch1-multistage-kfac} & \texttt{Paper.Ch1} & \texttt{theorem\_\allowbreak 1\_\allowbreak 6\_\allowbreak deriving\_\allowbreak k\_\allowbreak from\_\allowbreak cancellation\_\allowbreak tension}, \texttt{theorem\_\allowbreak 1\_\allowbreak 6\_\allowbreak deriving\_\allowbreak k\_\allowbreak full\_\allowbreak equivalence}, \texttt{proposition\_\allowbreak 1\_\allowbreak 10\_\allowbreak multistage\_\allowbreak kfac\_\allowbreak invariance} \\
Theorem~\ref{thm:ch2-schur} & \texttt{Paper.Ch2} & \texttt{theorem\_\allowbreak 2\_\allowbreak 1\_\allowbreak generalized\_\allowbreak schur\_\allowbreak complement\_\allowbreak singular\_\allowbreak valley}, \texttt{isMoorePenrose\_\allowbreak symmMoorePenrose}, \texttt{theorem\_\allowbreak 2\_\allowbreak 1\_\allowbreak generalized\_\allowbreak schur\_\allowbreak complement\_\allowbreak constructed\_\allowbreak pinv}, \texttt{theorem\_\allowbreak 2\_\allowbreak 2\_\allowbreak stochastic\_\allowbreak minibatch\_\allowbreak double\_\allowbreak suppression} \\
Proposition~\ref{prop:ch2-gn-bound} & \texttt{Paper.Ch2} & \texttt{proposition\_\allowbreak 2\_\allowbreak 3\_\allowbreak gauss\_\allowbreak newton\_\allowbreak upper\_\allowbreak bound\_\allowbreak and\_\allowbreak Jx\_\allowbreak growth}, \texttt{proposition\_\allowbreak 2\_\allowbreak 3\_\allowbreak softmax\_\allowbreak fisher\_\allowbreak Jx\_\allowbreak bound} \\
Theorem~\ref{thm:ch3-exact-commutator} & \texttt{Paper.Ch3} & \texttt{theorem\_\allowbreak 3\_\allowbreak 1\_\allowbreak exact\_\allowbreak sgd\_\allowbreak commutator\_\allowbreak and\_\allowbreak projection\_\allowbreak hierarchy} \\
Theorem~\ref{thm:ch3-fshhd} & \texttt{Paper.Ch3} & \texttt{theorem\_\allowbreak 3\_\allowbreak 2\_\allowbreak helmholtz\_\allowbreak hodge\_\allowbreak and\_\allowbreak magnus\_\allowbreak drift}, \texttt{lipschitz\_\allowbreak fderiv\_\allowbreak segment\_\allowbreak remainder\_\allowbreak bound}, \texttt{sgdTwoStep\_\allowbreak c2\_\allowbreak bea\_\allowbreak from\_\allowbreak lipschitz\_\allowbreak hessian}, \texttt{theorem\_\allowbreak 3\_\allowbreak 2\_\allowbreak bce\_\allowbreak tanh\_\allowbreak and\_\allowbreak relu\_\allowbreak fsHHd}, \texttt{no\_\allowbreak scalar\_\allowbreak potential\_\allowbreak of\_\allowbreak noncommuting\_\allowbreak hessians\_\allowbreak c3}, \texttt{rectLoopWork\_\allowbreak symZero\_\allowbreak zero\_\allowbreak and\_\allowbreak curl\_\allowbreak nonzero} \\
Theorem~\ref{thm:ch3-trichotomy} & \texttt{Paper.Ch3} & \texttt{theorem\_\allowbreak 3\_\allowbreak 3\_\allowbreak commutativity\_\allowbreak dichotomy\_\allowbreak and\_\allowbreak staircase} \\
Theorem~\ref{thm:ch3-weight-decay} & \texttt{Paper.Ch3} & \texttt{theorem\_\allowbreak 3\_\allowbreak 4\_\allowbreak weight\_\allowbreak decay\_\allowbreak commutator\_\allowbreak and\_\allowbreak grokking\_\allowbreak separation} \\
Theorem~\ref{thm:4-1} & \texttt{Paper.Ch4} (\texttt{Graph\allowbreak Dirichlet\allowbreak Poincare}, \texttt{Continuum\allowbreak BoxPoincare}) & \texttt{theorem\_\allowbreak 4\_\allowbreak 1\_\allowbreak frechet\_\allowbreak cross\_\allowbreak hessian\_\allowbreak variance\_\allowbreak bound}, \texttt{theorem\_\allowbreak 4\_\allowbreak 1\_\allowbreak continuum\_\allowbreak box\_\allowbreak poincare\_\allowbreak no\_\allowbreak boundary\_\allowbreak bc}, \texttt{relu\_\allowbreak kink\_\allowbreak breaks\_\allowbreak naive\_\allowbreak interior\_\allowbreak poincare\_\allowbreak 1d}, \texttt{theorem\_\allowbreak 4\_\allowbreak 1\_\allowbreak poincare\_\allowbreak cross\_\allowbreak hessian} \\
Theorem~\ref{thm:4-2} & \texttt{Paper.Ch4} & \texttt{theorem\_\allowbreak 4\_\allowbreak 2\_\allowbreak kron\_\allowbreak pythagorean\_\allowbreak and\_\allowbreak double\_\allowbreak suppression}, \texttt{posDef\_\allowbreak isUnit\_\allowbreak and\_\allowbreak mul\_\allowbreak inv}, \texttt{theorem\_\allowbreak 4\_\allowbreak 2\_\allowbreak posDef\_\allowbreak stochastic\_\allowbreak double\_\allowbreak suppression} \\
\bottomrule
\end{tabular}
\end{table}

\begin{table}[p]
\centering
\footnotesize
\setlength{\tabcolsep}{3pt}
\renewcommand{\arraystretch}{1.02}
\caption{Correspondence between paper statements and machine-checked Lean~4 declarations, Part~II: Section~\ref{sec:ch5} and Bridges~5A--5D (zero \texttt{sorry}).}
\label{tab:lean-correspondence-ch5}
\begin{tabular}{@{}>{\raggedright\arraybackslash}p{0.21\textwidth}>{\raggedright\arraybackslash}p{0.19\textwidth}>{\raggedright\arraybackslash}p{0.57\textwidth}@{}}
\toprule
Paper Statement & Lean~4 Module & Verified Declaration(s) \\
\midrule
Theorem~\ref{thm:5-1}, Prop.~\ref{prop:5-1-mem-jump} & \texttt{Paper.Ch5} & \texttt{theorem\_\allowbreak 5\_\allowbreak 2\_\allowbreak two\_\allowbreak timescale\_\allowbreak separation\_\allowbreak and\_\allowbreak rank\_\allowbreak blowup}, \texttt{theorem\_\allowbreak 5\_\allowbreak 5\_\allowbreak tubular\_\allowbreak e2e\_\allowbreak coherent\_\allowbreak fitting}, \texttt{small\_\allowbreak scale\_\allowbreak coherent\_\allowbreak signal\_\allowbreak bound\_\allowbreak from\_\allowbreak softmax\_\allowbreak lipschitz}, \texttt{microscopic\_\allowbreak multi\_\allowbreak unit\_\allowbreak tubular\_\allowbreak residence} \\
Theorem~\ref{thm:5-2}(1) & \texttt{Paper.Ch5}, \texttt{Paper.Ch5Bridge5A} & \texttt{stochastic\_\allowbreak finite\_\allowbreak pool\_\allowbreak minibatch\_\allowbreak double\_\allowbreak suppression}, \texttt{uniform\_\allowbreak iid\_\allowbreak pool\_\allowbreak minibatch\_\allowbreak variance\_\allowbreak compression}, \texttt{theorem\_\allowbreak 3\_\allowbreak 2\_\allowbreak noncircular\_\allowbreak closure}, \texttt{time\_\allowbreak integrated\_\allowbreak ce\_\allowbreak bihari\_\allowbreak lasalle}, \texttt{ce\_\allowbreak exponential\_\allowbreak margin\_\allowbreak bihari\_\allowbreak infinite\_\allowbreak horizon}, \texttt{multiclass\_\allowbreak ce\_\allowbreak convex\_\allowbreak euler\_\allowbreak lower\_\allowbreak bound}, \texttt{depth\_\allowbreak L\_\allowbreak homogeneous\_\allowbreak relu\_\allowbreak euler\_\allowbreak identity}, \texttt{homogeneous\_\allowbreak relu\_\allowbreak multiclass\_\allowbreak ce\_\allowbreak two\_\allowbreak regime\_\allowbreak norm\_\allowbreak bound}, \texttt{dead\_\allowbreak cone\_\allowbreak zero\_\allowbreak to\_\allowbreak zero\_\allowbreak no\_\allowbreak gate\_\allowbreak flip}, \texttt{coherent\_\allowbreak cone\_\allowbreak signal\_\allowbreak implies\_\allowbreak pullback\_\allowbreak transversality}, \texttt{kronecker\_\allowbreak symmetric\_\allowbreak gate\_\allowbreak cone\_\allowbreak collapse}, \texttt{multilayer\_\allowbreak relu\_\allowbreak coherent\_\allowbreak discharged\_\allowbreak input\_\allowbreak slab\_\allowbreak pullback}, \texttt{bernoulli\_\allowbreak iid\_\allowbreak bernstein\_\allowbreak tail\_\allowbreak from\_\allowbreak first\_\allowbreak principles}, \texttt{stage\_\allowbreak local\_\allowbreak intrinsic\_\allowbreak dimension\_\allowbreak bernstein\_\allowbreak flip\_\allowbreak bound\_\allowbreak from\_\allowbreak first\_\allowbreak principles} \\
Theorem~\ref{thm:5-2}(2), Table~\ref{tab:ch5-large-step-comparison} & \texttt{Paper.Ch5}, \texttt{Paper.Ch5\allowbreak Bridge5B} (\texttt{Subspace\allowbreak Tube\allowbreak Holonomy}) & \texttt{non\_\allowbreak catapult\_\allowbreak holonomy\_\allowbreak eos\_\allowbreak window}, \texttt{subspace\_\allowbreak tube\_\allowbreak normal\_\allowbreak commutator\_\allowbreak holonomy\_\allowbreak pinch}, \texttt{noncircular\_\allowbreak subEoS\_\allowbreak holonomy\_\allowbreak with\_\allowbreak taylor\_\allowbreak validity}, \texttt{subEoS\_\allowbreak first\_\allowbreak principles\_\allowbreak confinement}, \texttt{homogeneous\_\allowbreak relu\_\allowbreak ce\_\allowbreak euler\_\allowbreak radial\_\allowbreak balance}, \texttt{bounded\_\allowbreak activation\_\allowbreak upper\_\allowbreak triangular\_\allowbreak dag\_\allowbreak nonexplosion}, \texttt{microscopic\_\allowbreak c3\_\allowbreak taylor\_\allowbreak implies\_\allowbreak hH1}, \texttt{cubic\_\allowbreak hermite\_\allowbreak filter\_\allowbreak gap\_\allowbreak free\_\allowbreak hH3}, \texttt{multilayer\_\allowbreak gauss\_\allowbreak newton\_\allowbreak sharp\allowbreak ness\_\allowbreak envelope}, \texttt{theorem\_\allowbreak 5B\_\allowbreak 8\_\allowbreak constructed\_\allowbreak gap\_\allowbreak free\_\allowbreak eos\_\allowbreak closure} \\
Theorem~\ref{thm:5-2}(3), Cor.~\ref{thm:5-3}, Prop.~\ref{prop:ch5-converses}, Cor.~\ref{cor:app-label-noise} & \texttt{Paper.Vanilla.*}, \texttt{Paper.Ch5\allowbreak Bridge5C}, \texttt{Paper.Ch5\allowbreak Bridge5D} (\texttt{Four\allowbreak Assumption\allowbreak Master}) & \texttt{vanilla\_\allowbreak coherent\_\allowbreak fitting\_\allowbreak strict\_\allowbreak four\_\allowbreak assumptions}, \texttt{coarse\_\allowbreak superclass\_\allowbreak softmax\_\allowbreak hessian\_\allowbreak attenuation\_\allowbreak and\_\allowbreak fine\_\allowbreak drive}, \texttt{symmetric\_\allowbreak split\_\allowbreak coarse\_\allowbreak projection\_\allowbreak perturbation\_\allowbreak eq}, \texttt{stochastic\_\allowbreak multistep\_\allowbreak margin\_\allowbreak hitting\_\allowbreak high\_\allowbreak prob}, \texttt{squared\_\allowbreak loss\_\allowbreak splitting\_\allowbreak converse}, \texttt{pythagorean\_\allowbreak stage\_\allowbreak handoff\_\allowbreak strict\_\allowbreak contraction}, \texttt{first\_\allowbreak exit\_\allowbreak local\_\allowbreak tube\_\allowbreak bootstrap} \\
\bottomrule
\end{tabular}
\end{table}

\clearpage
\section{Experimental Protocols}
\label{app:experiments}

All empirical evaluations reported in Section~\ref{sec:experiments} (Table~\ref{tab:empirical-summary}) enforce three shared methodological invariants:
\begin{enumerate}[label=\textup{(\arabic*)},leftmargin=2em]
  \item \emph{Zero global dataset statistics:} Every image input $x \in [0, 1]^{d_{\mathrm{in}}}$ is mapped via the fixed pointwise affine transformation $x \mapsto 2x - 1 \in [-1, 1]^{d_{\mathrm{in}}}$, without full-dataset mean subtraction, variance normalization, or ZCA whitening.
  \item \emph{Strict zero-weight-decay sample-additive baselines:} Primary evaluations use plain CE-SGD ($\text{momentum} = 0$, $\lambda = 0$) without cross-sample normalization (MLPs and plain CNNs omit all normalization and skip connections; Pre-LN ViTs retain per-token LayerNorm and residual skips; Figure~\ref{fig:exp-bridge-deep}(d) adds zero-WD optimizer contrasts).
  \item \emph{Deterministic negative controls:} Every experiment logs exact zero-signal controls---identical-batch zero commutator ($B_1 = B_2 \implies [T_{B_1}, T_{B_2}] = 0$), iso-functional logit matching along $\mathcal{A}_2$, unaligned and shuffled neuron pairs, and randomized label assignments---alongside primary measurements.
\end{enumerate}

\subsection{Architectures and Spectral Estimators}
\label{app:exp-estimators}

\paragraph{Sample-additive model families.}
Across CIFAR-10, CIFAR-100, FashionMNIST, MNIST, and $96\times 96$ STL-10 ($5{,}000$ train / $8{,}000$ test labeled split), we evaluate three strictly sample-additive model families:
\begin{enumerate}[label=\textup{(\roman*)},leftmargin=2.2em]
  \item \emph{Fully connected MLPs:} $1$--$4$ hidden layers of widths $128$--$1024$ with $\mathrm{ReLU}$ or $\tanh$ activations, zero normalization layers, and zero skip connections.
  \item \emph{Plain convolutional networks:} $2$--$6$ convolutional layers with $3\times 3$ kernels ($\mathrm{ReLU}$ or $\tanh$, zero normalization, zero skip connections), using global average pooling ($2$--$6$ layers, up to $96 \to 192$ channels) or a $4\times 4$ spatial-flatten readout ($4$ layers, widths $32$--$64$) for dual-regime clean/random interpolation.
  \item \emph{Compact Vision Transformers:} up to six Pre-LN transformer blocks (embedding dimension $192$, $6$ attention heads, $4\times 4$ patches on $32\times 32$ and $28\times 28$ images, $8\times 8$ patches on $96\times 96$ STL-10, per-token sample-independent LayerNorm, and $\mathrm{ReLU}$ feed-forward sublayers).
\end{enumerate}
Because none of these architectures couples distinct examples within a mini-batch, $\mathcal{L}_B(\theta) = \frac{1}{|B|}\sum_{z \in B}\ell_{\mathrm{CE}}(\theta; z)$ holds identically and identical mini-batches ($B_1 = B_2$) yield $[T_{B_1}, T_{B_2}](\theta) = 0$ exactly.

\paragraph{Curvature, Cross-Hessian, logit-Jacobian, and holonomy estimators.}
On a fixed probe batch, top Hessian curvature $\lambda_{\max}(H_\theta)$ and Gauss--Newton curvature $\lambda_{\max}(H^{\mathrm{GN}})$ are estimated via matrix-free Hessian-vector and Jacobian-vector power iteration ($10\text{--}30$ steps). Forward-over-reverse automatic differentiation computes exact matrix-vector products with the Cross-Hessian $M(x, \theta) = D_x \nabla_\theta \ell_{\mathrm{CE}}(\theta; x, y)$ and its transpose. In Settings~7 and~9, $10$-step Krylov tridiagonalization on $M^\top M$ tracks coherent-phase $\mathrm{stableRank}(M)$ (subject to a $\le 10$ rank ceiling); Setting~10 removes this ceiling via unbiased $16$-probe Rademacher Hutchinson trace estimation $\|M\|_F^2 / \sigma_1(M)^2$, exact $32\times 32$ sample-Gram SVD of per-example parameter gradients $V_{\mathrm{sample}} \in \mathbb{R}^{P \times 32}$, $14$-step alternating $M^\top M$ power iteration for $(u_1(M), w_1(M))$, and softmax-immune parameter-Jacobian Frobenius and stable-rank probes $J_\theta = \nabla_\theta f_\theta$ (Section~\ref{sec:ch2}). Two-batch holonomy probes apply $(B_1, B_2)$ in both orders from anchor $\theta$ at probe step $\eta_{\mathrm{probe}}$ without mutating optimizer state, recording raw commutator norm $C_{\mathrm{param}}^{\mathrm{raw}} = \|[T_{B_1}, T_{B_2}](\theta)\|_2$, step-normalized commutator norm $C_{\mathrm{param}}^{\mathrm{norm}} = \|[T_{B_1}, T_{B_2}](\theta)\|_2 / (\|\Delta\theta_1\|_2 + \|\Delta\theta_2\|_2)$, and directional non-commutativity $1 - \cos(\Delta\theta_{12}, \Delta\theta_{21})$ across identical batches ($B_1 = B_2$), intra-valley pairs ($C_{\mathrm{intra}}$), near inter-valley pairs ($C_{\mathrm{inter}}^{\mathrm{near}}$, within superclass), far inter-valley pairs ($C_{\mathrm{inter}}^{\mathrm{far}}$, across superclasses), and randomized-label controls ($C_{\mathrm{rand}}$).

\subsection{Summary of Experimental Settings}
\label{app:exp-protocols}

\paragraph{Settings 1--2 (Cancellation-fiber scaling and Gaussian-initialized emergent $\tau_2$).}
Warm-started narrow $\mathrm{ReLU}$ and $\tanh$ plain CNNs and MLPs on CIFAR-10 and FashionMNIST ($3$ seeds, $5$ warm-start epochs at $\eta = 0.05, \lambda = 0$) are embedded into $k = 2$ copies $(a_1 v, w), ((1 - a_1)v, w)$ across $a_1 \in \{0.5, 0.7, 1.0, 1.5, 2.5, 5.0, 10.0\}$ ($\tau_2 \in [0.5, 181]$) plus full $(0, 0)$ padding ($192$ runs; initial logit discrepancy $\le 4.1 \times 10^{-5}$), then trained for $20$ epochs of plain CE-SGD ($\eta = 0.05, |B| = 128$). Setting~2 trains Gaussian-initialized plain MLPs ($\mathrm{ReLU}, \tanh$) and plain CNNs ($\mathrm{ReLU}$) for $60$ epochs across $\eta \in \{0.005, 0.02, 0.06, 0.15\}$ ($|B| = 128$, $108$ runs), comparing $\tau_2$ on aligned pairs ($\cos(w_j, w_\ell) \ge 0.85$) against unaligned ($|\cos| < 0.20$), column-shuffled, and random-label controls.

\paragraph{Settings 3--4 (Subspace alignment and cross-architecture holonomy).}
These settings serve as single-seed ($N_{\mathrm{train}} = 16{,}384$ subsample) mechanistic probes complemented by the five-seed full-dataset Settings~11--12. Setting~4 trains sample-additive MLPs, plain CNNs, and ViTs across CIFAR-10, CIFAR-100, FashionMNIST, and MNIST for $40$ epochs at $\lambda = 0$ ($|B| = 128$, $|B_{\mathrm{probe}}| = 32$, $\eta_{\mathrm{probe}} = 0.05$) across plain SGD ($\eta \in \{0.003, 0.01, 0.03, 0.10, 0.30\}$), SGDM, and AdamW, providing the four-rate plain-CNN Edge-of-Stability trajectories, CIFAR-10 coarse-superclass valley holonomy ($C_{\mathrm{intra}}, C_{\mathrm{inter}}^{\mathrm{near}}, C_{\mathrm{inter}}^{\mathrm{far}}, C_{\mathrm{rand}}$), and cross-class contrasts on the remaining three benchmarks ($C_{\mathrm{intra}}$ versus $C_{\mathrm{inter}}$). Setting~3 performs post-hoc spectral alignment probes across $493$ saved half-precision checkpoints ($233$ plain CNN, $260$ ViT, including $156$ plain-SGD checkpoints), measuring $|\langle v_1(H_\theta), u_1(M)\rangle|$ and Rayleigh ratio $u_1^\top H_\theta u_1 / \lambda_{\max}(H_\theta)$ against a random-direction baseline.

\paragraph{Settings 5--7 (Fixed-$L_U$ label coarsening, two-timescale window, and three-tier hierarchy).}
Setting~5 fixes $N = 1000$ unlabeled $2x - 1$ images and their symmetric pixel-$L_2$ $k$-NN graph Laplacian $L_U$ ($k_{\mathrm{nn}} = 10$) while comparing solitary ($C = 1000$), natural semantic ($C \in \{100, 20, 2\}$ on CIFAR-100; $C \in \{10, 2\}$ on CIFAR-10), and matched-$C$ random groupings across plain CNNs and MLPs ($108$ runs, $80$ epochs, $\eta = 0.05, |B| = 64$). Setting~6 ($135$ five-seed runs, $60$ epochs, $\eta = 0.05, |B| = 64$) evaluates a three-layer $\mathrm{ReLU}$ plain CNN across nested balanced CIFAR-10 subsets $N_{\mathrm{train}} \in \{2000, 4000, 6000\}$, widths $W \in \{8, 32, 128\}$, and pure clean, $15\%$ noisy, and $100\%$ random label regimes. Setting~7 ($145$ five-seed runs, $N_{\mathrm{train}} = 4000, |B| = 64$) evaluates three-tier CIFAR-100 ($C \in \{2, 20, 100\}$) progression across $\mathrm{ReLU}$ and $\tanh$ plain CNNs ($W \in \{16, 64, 256\}$, $80$ epochs) and MLPs ($W = 256$, $100$ epochs), alongside a five-rate step-size sweep $\eta \in \{0.005, 0.015, 0.04, 0.08, 0.15\}$ and epoch-$0$ step-norm-matched $100$-class squared loss.

\paragraph{Settings 8--10 (Mini-batch cancellation, width scaling, and unsaturated capacity / logit-Jacobian probes).}
Setting~8 ($80$ five-seed runs, $\lambda = 0$, zero momentum) trains $\mathrm{ReLU}$ and $\tanh$ plain CNNs and MLPs across CIFAR-10, CIFAR-100, FashionMNIST, and MNIST while comparing single-example ($|B| = 1$) against mini-batch ($|B| = 64$) fixed-step commutators across identical, intra-class, random-batch, and class-conditional inter-class pairs. Setting~9 ($600$ five-seed runs, $160$ epochs, $\eta = 0.06, |B| = 64$) sweeps CIFAR-10 sample sizes $N_{\mathrm{train}} \in \{500, 1000, 2000, 4000\}$ and widths ($W \in \{32, 128, 256\}$ on three-layer CNN; $W \in \{256, 512\}$ on three-layer MLP) across clean, $15\%$ noisy, and $100\%$ random labels. Setting~10 ($300$ five-seed runs over $N_{\mathrm{train}} \in \{1000, 4000\}$, $120$ epochs, $\eta = 0.05, |B| = 64$) measures unbiased $16$-probe Rademacher Hutchinson $\mathrm{stableRank}(M)$, exact $32$-sample gradient-Gram $\mathrm{stableRank}(V_{\mathrm{sample}})$, $14$-step power-iterated $(u_1(M), w_1(M))$ alignment and $2$D-FFT low-frequency energy, and top-$5\%$ cosine-aligned $\tau_2$.

\paragraph{Settings 11--12 (Full-dataset five-seed multi-benchmark scaling).}
Setting~11 ($80$ epochs, $\lambda = 0$, zero momentum, $|B| = 128$) trains architectures without cross-sample normalization: six-layer $\mathrm{ReLU}$ and $\tanh$ plain CNNs ($96 \to 192$ channels, zero normalization or skip connections), four-layer width-$1024$ $\mathrm{ReLU}$ and $\tanh$ plain MLPs (zero normalization or skip connections), and a six-block Pre-LN ViT (retaining per-token LayerNorm and residual skip connections without batch-coupled statistics) across full CIFAR-10 ($50{,}000/10{,}000$), CIFAR-100 ($50{,}000/10{,}000$), FashionMNIST ($60{,}000/10{,}000$), and $96\times 96$ STL-10 ($5{,}000/8{,}000$) at $\eta = 0.03$, together with a four-rate CIFAR-10 step-size sweep $\eta \in \{0.005, 0.02, 0.06, 0.12\}$ on six-layer plain CNNs. Setting~12 ($20$ five-seed runs, $80$ epochs, $\eta = 0.01, \lambda = 0$, zero momentum, $|B| = 128$) evaluates unnormalized six-layer $\mathrm{ReLU}$ plain CNN below its $\eta_{\mathrm{cat}} \approx 0.02$ catapult threshold across all four full datasets.

\paragraph{Settings 13--14 (Single-architecture memorization phase portrait and Sub-EoS balanced CIFAR-100 hierarchy).}
Setting~13 ($180$ five-seed runs, $120$ epochs, $\eta = 0.05, \lambda = 0$, zero momentum, $|B| = 64$) evaluates four-layer spatial-flatten plain CNNs ($W \in \{32, 64\}$) and three-layer plain MLPs ($W = 256$, $\mathrm{ReLU}$ and $\tanh$) across CIFAR-10 $N_{\mathrm{train}} \in \{1000, 4000\}$ under pure clean, $20\%$ noisy, and $100\%$ random labels, tracking epoch-free memorization trajectories of softmax-immune parameter-Jacobian capacity $\|J_\theta\|_F^2$ alongside pre-saturation unbiased Hutchinson $\mathrm{stableRank}(M)$ and post-interpolation cross-entropy Fisher attenuation. Setting~14 ($120$ five-seed runs, $80$ epochs, $\lambda = 0$, zero momentum, $|B| = 64$) evaluates four-layer plain CNNs ($W = 64$) and three-layer plain MLPs ($W = 256$, $\mathrm{ReLU}$ and $\tanh$) on CIFAR-100 ($N_{\mathrm{train}} = 10{,}000$) with an exact $50{:}50$ binary superclass split ($50$ versus $50$ fine classes), comparing cross-entropy ($\eta \in \{0.002, 0.006, 0.025\}$, verifying genuine Sub-EoS $\eta\lambda_{\max}(H_\theta)/2 < 0.85$ via Hessian-vector power iteration) against a three-rate $100$-class squared-loss sweep ($\eta \in \{0.006, 0.025, 0.080\}$), chance-corrected three-tier gains ($\mathrm{gain}_2, \mathrm{gain}_{20}, \mathrm{gain}_{100}$), and Sub-EoS coarse-valley versus label-blind $k$-NN holonomy probes.


\clearpage
\begin{thebibliography}{100}

\bibitem{arXiv:2202.08658}
Emmanuel Abbe, Enric Boix-Adser{\`a}, and Theodor Misiakiewicz.
\newblock {The merged-staircase property: a necessary and nearly sufficient
  condition for SGD learning of sparse functions on two-layer neural networks}.
\newblock COLT, PMLR 178:4782--4887, 2022.

\bibitem{arXiv:2302.11055}
Emmanuel Abbe, Enric Boix-Adser{\`a}, and Theodor Misiakiewicz.
\newblock {SGD learning on neural networks: leap complexity and
  saddle-to-saddle dynamics}.
\newblock COLT, 2023.

\bibitem{arXiv:2404.19261}
Atish Agarwala and Jeffrey Pennington.
\newblock {High dimensional analysis reveals conservative sharpening and a
  stochastic edge of stability}.
\newblock arXiv preprint (arXiv:2404.19261), 2024.

\bibitem{arXiv:2204.01050}
Kwangjun Ahn, Jingzhao Zhang, and Suvrit Sra.
\newblock {Understanding the unstable convergence of gradient descent}.
\newblock ICML, 2022.

\bibitem{arXiv:2209.04836}
Samuel~K. Ainsworth, Jonathan Hayase, and Siddhartha Srinivasa.
\newblock {Git Re-Basin: Merging Models Modulo Permutation Symmetries}.
\newblock ICLR, 2023.

\bibitem{doi:10.1137/0117041}
Arthur Albert.
\newblock {Conditions for Positive and Nonnegative Definiteness in Terms of
  Pseudoinverses}.
\newblock {\em SIAM Journal on Applied Mathematics}, 17(2):434--440, 1969.

\bibitem{arXiv:2001.04413}
Zeyuan Allen-Zhu and Yuanzhi Li.
\newblock {Backward Feature Correction: How Deep Learning Performs Deep
  (Hierarchical) Learning}.
\newblock arXiv preprint arXiv:2001.04413, 2020.

\bibitem{arXiv:2305.13673}
Zeyuan Allen-Zhu and Yuanzhi Li.
\newblock {Physics of Language Models: Part 1, Learning Hierarchical Language
  Structures}.
\newblock arXiv preprint (arXiv:2305.13673), 2023.

\bibitem{arXiv:2509.00024}
James Amarel, Nicolas Hengartner, Robyn Miller, Kamaljeet Singh, Siddharth
  Mansingh, Arvind Mohan, Benjamin Migliori, Emily Casleton, Alexei Skurikhin,
  Earl Lawrence, and Gerd~J. Kunde.
\newblock {Generalization vs. Memorization in Autoregressive Deep Learning: Or,
  Examining Temporal Decay of Gradient Coherence}.
\newblock arXiv preprint (arXiv:2509.00024), 2025.

\bibitem{doi:10.1162/089976698300017746}
{Shun-ichi} Amari.
\newblock {Natural Gradient Works Efficiently in Learning}.
\newblock Neural Computation, 10(2):251--276, 1998.

\bibitem{arXiv:2412.20553}
Arseniy Andreyev and Pierfrancesco Beneventano.
\newblock {Edge of Stochastic Stability: Revisiting the Edge of Stability for
  SGD}.
\newblock arXiv preprint (arXiv:2412.20553), 2024.

\bibitem{arXiv:2206.06232}
Maksym Andriushchenko and Nicolas Flammarion.
\newblock {Towards Understanding Sharpness-Aware Minimization}.
\newblock ICML, 2022.

\bibitem{arXiv:1905.12784}
Alessio Ansuini, Alessandro Laio, Jakob~H. Macke, and Davide Zoccolan.
\newblock {Intrinsic Dimension of Data Representations in Deep Neural
  Networks}.
\newblock NeurIPS, Vol. 32, 2019.

\bibitem{arXiv:2405.15459}
Luca Arnaboldi, Yatin Dandi, Florent Krzakala, Luca Pesce, and Ludovic Stephan.
\newblock {Repetita Iuvant: Data Repetition Allows SGD to Learn
  High-Dimensional Multi-Index Functions}.
\newblock arXiv preprint (arXiv:2405.15459), 2024.

\bibitem{arXiv:1901.08584}
Sanjeev Arora, Simon~S. Du, Wei Hu, Zhiyuan Li, and Ruosong Wang.
\newblock {Fine-Grained Analysis of Optimization and Generalization for
  Overparameterized Two-Layer Neural Networks}.
\newblock ICML, 2019.

\bibitem{arXiv:2205.09745}
Sanjeev Arora, Zhiyuan Li, and Abhishek Panigrahi.
\newblock {Understanding Gradient Descent on the Edge of Stability in Deep
  Learning}.
\newblock ICML, 2022.

\bibitem{arXiv:1706.05394}
Devansh Arpit, Stanis{\l}aw Jastrz{\k{e}}bski, Nicolas Ballas, David Krueger,
  Emmanuel Bengio, Maxinder~S. Kanwal, Tegan Maharaj, Asja Fischer, Aaron
  Courville, Yoshua Bengio, and Simon Lacoste-Julien.
\newblock {A Closer Look at Memorization in Deep Networks}.
\newblock ICML, PMLR 70, 233--242, 2017.

\bibitem{arXiv:2111.00034}
Alexander Atanasov, Blake Bordelon, and Cengiz Pehlevan.
\newblock {Neural Networks as Kernel Learners: The Silent Alignment Effect}.
\newblock ICLR, 2022.

\bibitem{arXiv:2205.13283}
Zhiwei Bai, Tao Luo, Zhi-Qin~John Xu, and Yaoyu Zhang.
\newblock {Embedding Principle in Depth for the Loss Landscape Analysis of Deep
  Neural Networks}.
\newblock CSIAM Transactions on Applied Mathematics, 5:350--389, 2024.

\bibitem{doi:10.1007/978-3-319-00227-9}
Dominique Bakry, Ivan Gentil, and Michel Ledoux.
\newblock {Analysis and Geometry of Markov Diffusion Operators}.
\newblock Springer, Grundlehren der mathematischen Wissenschaften, Vol. 348,
  2014.

\bibitem{arXiv:2405.15540}
Jacob Bamberger, Federico Barbero, Xiaowen Dong, and Michael Bronstein.
\newblock {Bundle Neural Networks for message diffusion on graphs}.
\newblock arXiv preprint (arXiv:2405.15540), 2024.

\bibitem{arXiv:2008.00938}
Aristide Baratin, Thomas George, C{\'e}sar Laurent, R~Devon Hjelm, Guillaume
  Lajoie, Pascal Vincent, and Simon Lacoste-Julien.
\newblock {Implicit Regularization via Neural Feature Alignment}.
\newblock AISTATS, PMLR 130, 2269--2277, 2021.

\bibitem{arXiv:2404.08602}
Lorenzo Bardone and Sebastian Goldt.
\newblock {Sliding Down the Stairs: How Correlated Latent Variables Accelerate
  Learning with Neural Networks}.
\newblock ICML, PMLR 235:3024--3045, 2024.

\bibitem{arXiv:2009.11162}
David G.~T. Barrett and Benoit Dherin.
\newblock {Implicit Gradient Regularization}.
\newblock ICLR, 2021.

\bibitem{arXiv:1706.08498}
Peter~L. Bartlett, Dylan~J. Foster, and Matus~J. Telgarsky.
\newblock {Spectrally-normalized margin bounds for neural networks}.
\newblock NeurIPS, 2017.

\bibitem{arXiv:1906.11300}
Peter~L. Bartlett, Philip~M. Long, G{\'a}bor Lugosi, and Alexander Tsigler.
\newblock {Benign Overfitting in Linear Regression}.
\newblock PNAS 117(48):30063-30070, 2020.

\bibitem{arXiv:2003.04560}
Ronen Basri, Meirav Galun, Amnon Geifman, David Jacobs, Yoni Kasten, and Shira
  Kritchman.
\newblock {Frequency Bias in Neural Networks for Input of Non-Uniform Density}.
\newblock ICML, PMLR 119, 685--694, 2020.

\bibitem{arXiv:2402.05271}
Daniel Beaglehole, Ioannis Mitliagkas, and Atish Agarwala.
\newblock {Feature learning as alignment: a structural property of gradient
  descent in non-linear neural networks}.
\newblock Transactions on Machine Learning Research (TMLR); arXiv:2402.05271,
  2024.

\bibitem{arXiv:1812.11118}
Mikhail Belkin, Daniel Hsu, Siyuan Ma, and Soumik Mandal.
\newblock {Reconciling modern machine-learning practice and the classical
  bias-variance trade-off}.
\newblock PNAS 116(32):15849-15854, 2019.

\bibitem{doi:10.1162/089976603321780317}
Mikhail Belkin and Partha Niyogi.
\newblock {Laplacian Eigenmaps for Dimensionality Reduction and Data
  Representation}.
\newblock Neural Computation, 15(6):1373--1396, 2003.

\bibitem{belkin-niyogi-sindhwani-2006}
Mikhail Belkin, Partha Niyogi, and Vikas Sindhwani.
\newblock {Manifold Regularization: A Geometric Framework for Learning from
  Labeled and Unlabeled Examples}.
\newblock Journal of Machine Learning Research, 7:2399--2434, 2006.

\bibitem{arXiv:2312.16143}
Pierfrancesco Beneventano.
\newblock {On the Trajectories of SGD Without Replacement}.
\newblock arXiv preprint arXiv:2312.16143, 2023.

\bibitem{arXiv:2501.09137}
Pierfrancesco Beneventano and Blake Woodworth.
\newblock {Gradient Descent Converges Linearly to Flatter Minima than Gradient
  Flow in Shallow Linear Networks}.
\newblock arXiv preprint (arXiv:2501.09137), 2025.

\bibitem{arXiv:1206.5538}
Yoshua Bengio, Aaron Courville, and Pascal Vincent.
\newblock {Representation Learning: A Review and New Perspectives}.
\newblock IEEE Transactions on Pattern Analysis and Machine Intelligence,
  35(8):1798--1828, 2013.

\bibitem{arXiv:2610.16161}
Daniel~T. Bernstein, Chase Goddard, Luca~Di Carlo, Vudtiwat Ngampruetikorn, and
  David~J. Schwab.
\newblock {Fisher information and the geometry of memorization in neural
  networks}.
\newblock NeurIPS, 2026.

\bibitem{arXiv:2609.01034}
Rapha{\"e}l Berthier.
\newblock {The Multiple Timescales of Gradient Descent on the Edge of
  Stability: A Perturbative Derivation of the Central Flow}.
\newblock arXiv preprint (arXiv:2609.01034), 2026.

\bibitem{arXiv:2303.00055}
Rapha{\"e}l Berthier, Andrea Montanari, and Kangjie Zhou.
\newblock {Learning time-scales in two-layers neural networks}.
\newblock Foundations of Computational Mathematics, 25:1627--1710, 2025.

\bibitem{arXiv:1905.12173}
Alberto Bietti and Julien Mairal.
\newblock {On the Inductive Bias of Neural Tangent Kernels}.
\newblock NeurIPS, 2019.

\bibitem{arXiv:2402.18491}
Giulio Biroli, Tony Bonnaire, Valentin de~Bortoli, and Marc M{\'e}zard.
\newblock {Dynamical Regimes of Diffusion Models}.
\newblock Nature Communications, 15, Article 9957, 2024.

\bibitem{arXiv:1904.09080}
Guy Blanc, Neha Gupta, Gregory Valiant, and Paul Valiant.
\newblock {Implicit regularization for deep neural networks driven by an
  Ornstein-Uhlenbeck like process}.
\newblock COLT, PMLR 125:483--513 (preprint 2019), 2020.

\bibitem{arXiv:2608.25598}
Paolo Boldi, Osvaldo~M. Velarde, and Hern{\'a}n~A. Makse.
\newblock {M-Fibration Theory with Applications to Weighted Graphs}.
\newblock arXiv preprint arXiv:2608.25598, 2026.

\bibitem{arXiv:2401.10791}
Etienne Boursier and Nicolas Flammarion.
\newblock {Early alignment in two-layer networks training is a two-edged
  sword}.
\newblock Journal of Machine Learning Research (JMLR), 2025.

\bibitem{arXiv:2206.00939}
Etienne Boursier, Loucas Pillaud-Vivien, and Nicolas Flammarion.
\newblock {Gradient flow dynamics of shallow ReLU networks for square loss and
  orthogonal inputs}.
\newblock NeurIPS, 2022.

\bibitem{bousquet-elisseeff-2002}
Olivier Bousquet and Andr{\'e} Elisseeff.
\newblock {Stability and Generalization}.
\newblock Journal of Machine Learning Research 2:499-526, 2002.

\bibitem{doi:10.4171/JEMS/14}
Anton Bovier, Michael Eckhoff, V{\'e}ronique Gayrard, and Markus Klein.
\newblock {Metastability in Reversible Diffusion Processes I: Sharp Asymptotics
  for Capacities and Exit Times}.
\newblock Journal of the European Mathematical Society, 6(4):399--424, 2004.

\bibitem{doi:10.4171/JEMS/22}
Anton Bovier, V{\'e}ronique Gayrard, and Markus Klein.
\newblock {Metastability in Reversible Diffusion Processes II: Precise
  Asymptotics for Small Eigenvalues}.
\newblock Journal of the European Mathematical Society, 7(1):69--99, 2005.

\bibitem{arXiv:1203.1513}
Joan Bruna and St{\'e}phane Mallat.
\newblock {Invariant Scattering Convolution Networks}.
\newblock {\em IEEE Transactions on Pattern Analysis and Machine Intelligence},
  35(8):1872--1886, 2013.

\bibitem{arXiv:2606.04754}
Vincent B{\"u}rgin, Daniel Herbst, Ya-Wei~Eileen Lin, and Stefanie Jegelka.
\newblock {Beyond Structural Symmetries: Linear Mode Connectivity via Neuron
  Identifiability}.
\newblock ICML, PMLR 306; arXiv:2606.04754, 2026.

\bibitem{arXiv:2505.07070}
Francesco Cagnetta, Alessandro Favero, Antonio Sclocchi, and Matthieu Wyart.
\newblock {Scaling Laws and Representation Learning in Simple Hierarchical
  Languages: Transformers vs. Convolutional Architectures}.
\newblock arXiv preprint (arXiv:2505.07070), 2025.

\bibitem{arXiv:2505.07067}
Francesco Cagnetta, Hyunmo Kang, and Matthieu Wyart.
\newblock {Learning curves theory for hierarchically compositional data with
  power-law distributed features}.
\newblock ICML, PMLR 267:6149--6164, 2025.

\bibitem{arXiv:2307.02129}
Francesco Cagnetta, Leonardo Petrini, Umberto~M. Tomasini, Alessandro Favero,
  and Matthieu Wyart.
\newblock {How Deep Neural Networks Learn Compositional Data: The Random
  Hierarchy Model}.
\newblock Physical Review X 14, 031001, 2024.

\bibitem{arXiv:2006.13198}
Abdulkadir Canatar, Blake Bordelon, and Cengiz Pehlevan.
\newblock {Spectral Bias and Task-Model Alignment Explain Generalization in
  Kernel Regression and Infinitely Wide Neural Networks}.
\newblock Nature Communications, 2021.

\bibitem{arXiv:2605.06258}
Taehun Cha, Daniel Beaglehole, Adityanarayanan Radhakrishnan, and Donghun Lee.
\newblock {The Weight Gram Matrix Captures Sequential Feature Linearization in
  Deep Networks}.
\newblock NeurIPS, 2026.

\bibitem{chapelle-zien-2005}
Olivier Chapelle and Alexander Zien.
\newblock {Semi-Supervised Classification by Low Density Separation}.
\newblock AISTATS, PMLR R5:57--64, 2005.

\bibitem{arXiv:2002.10657}
Satrajit Chatterjee.
\newblock {Coherent Gradients: An Approach to Understanding Generalization in
  Gradient Descent-based Optimization}.
\newblock ICLR, 2020.

\bibitem{arXiv:2008.01217}
Satrajit Chatterjee and Piotr Zielinski.
\newblock {Making Coherence Out of Nothing At All: Measuring the Evolution of
  Gradient Alignment}.
\newblock arXiv preprint arXiv:2008.01217, 2020.

\bibitem{arXiv:2203.10036}
Satrajit Chatterjee and Piotr Zielinski.
\newblock {On the Generalization Mystery in Deep Learning}.
\newblock arXiv preprint arXiv:2203.10036, 2022.

\bibitem{arXiv:2306.04251}
Feng Chen, Daniel Kunin, Atsushi Yamamura, and Surya Ganguli.
\newblock {Stochastic Collapse: How Gradient Noise Attracts SGD Dynamics
  Towards Simpler Subnetworks}.
\newblock NeurIPS, 2023.

\bibitem{arXiv:2006.13436}
Minshuo Chen, Yu~Bai, Jason~D. Lee, Tuo Zhao, Huan Wang, Caiming Xiong, and
  Richard Socher.
\newblock {Towards Understanding Hierarchical Learning: Benefits of Neural
  Representations}.
\newblock NeurIPS, 2020.

\bibitem{arXiv:1511.05641}
Tianqi Chen, Ian Goodfellow, and Jonathon Shlens.
\newblock {Net2Net: Accelerating Learning via Knowledge Transfer}.
\newblock ICLR, 2016.

\bibitem{arXiv:1805.09545}
L{\'e}na{\"i}c Chizat and Francis Bach.
\newblock {On the Global Convergence of Gradient Descent for Over-parameterized
  Models using Optimal Transport}.
\newblock NeurIPS, 2018.

\bibitem{arXiv:1812.07956}
L{\'e}na{\"\i}c Chizat, Edouard Oyallon, and Francis Bach.
\newblock {On Lazy Training in Differentiable Programming}.
\newblock NeurIPS, 2019.

\bibitem{arXiv:2605.27078}
Chi-Ning Chou, Oscar Uzdelewicz, Neng-Chun Chiu, Yao-Yuan Yang, and SueYeon
  Chung.
\newblock {Two Speeds of Learning: A Representation-Readout Decomposition of
  Grokking and Double Descent}.
\newblock NeurIPS, 2026.

\bibitem{arXiv:2410.24206}
Jeremy~M. Cohen, Alex Damian, Ameet Talwalkar, J.~Zico Kolter, and Jason~D.
  Lee.
\newblock {Understanding Optimization in Deep Learning with Central Flows}.
\newblock ICLR; arXiv:2410.24206, 2025.

\bibitem{arXiv:2103.00065}
Jeremy~M. Cohen, Simran Kaur, Yuanzhi Li, J.~Zico Kolter, and Ameet Talwalkar.
\newblock {Gradient Descent on Neural Networks Typically Occurs at the Edge of
  Stability}.
\newblock ICLR; arXiv:2103.00065, 2021.

\bibitem{doi:10.1016/j.acha.2006.04.006}
Ronald~R. Coifman and St{\'e}phane Lafon.
\newblock {Diffusion Maps}.
\newblock Applied and Computational Harmonic Analysis, 21(1):5--30, 2006.

\bibitem{arXiv:1203.0550}
Corinna Cortes, Mehryar Mohri, and Afshin Rostamizadeh.
\newblock {Algorithms for Learning Kernels Based on Centered Alignment}.
\newblock JMLR 13, 795--828, 2012.

\bibitem{cristianini-etal-2001}
Nello Cristianini, John Shawe-Taylor, Andr{\'e} Elisseeff, and Jaz~S. Kandola.
\newblock {On Kernel-Target Alignment}.
\newblock NIPS, Advances in Neural Information Processing Systems 14, 2001.

\bibitem{dai-etal-2019}
Wei Dai, Yi~Zhou, Nanqing Dong, Hao Zhang, and Eric~P. Xing.
\newblock {Toward Understanding the Impact of Staleness in Distributed Machine
  Learning}.
\newblock ICLR, 2019.

\bibitem{arXiv:2106.06530}
Alex Damian, Tengyu Ma, and Jason~D. Lee.
\newblock {Label Noise SGD Provably Prefers Flat Global Minimizers}.
\newblock NeurIPS, volume 34, 2021.

\bibitem{arXiv:2209.15594}
Alex Damian, Eshaan Nichani, and Jason~D. Lee.
\newblock {Self-Stabilization: The Implicit Bias of Gradient Descent at the
  Edge of Stability}.
\newblock ICLR; arXiv:2209.15594, 2023.

\bibitem{arXiv:2605.13612}
Yatin Dandi, Matteo Vilucchio, Luca Arnaboldi, Hugo Tabanelli, and Florent
  Krzakala.
\newblock {Deep Learning as Neural Low-Degree Filtering: A Spectral Theory of
  Hierarchical Feature Learning}.
\newblock NeurIPS, 2026.

\bibitem{arXiv:2401.02058}
Hien Dang, Tho Tran, Tan~Minh Nguyen, and Nhat Ho.
\newblock {Neural Collapse for Cross-entropy Class-Imbalanced Learning with
  Unconstrained ReLU Feature Model}.
\newblock ICML (arXiv:2401.02058), 2024.

\bibitem{arXiv:2310.04415}
Francesco D'Angelo, Maksym Andriushchenko, Aditya Varre, and Nicolas
  Flammarion.
\newblock {Why Do We Need Weight Decay in Modern Deep Learning?}
\newblock NeurIPS; arXiv:2310.04415, 2024.

\bibitem{arXiv:2412.09810}
Branton DeMoss, Silvia Sapora, Jakob Foerster, Nick Hawes, and Ingmar Posner.
\newblock {The Complexity Dynamics of Grokking}.
\newblock arXiv preprint (arXiv:2412.09810), 2024.

\bibitem{arXiv:2505.01618}
Nolan Dey, Bin~Claire Zhang, Lorenzo Noci, Mufan Li, Blake Bordelon, Shane
  Bergsma, Cengiz Pehlevan, Boris Hanin, and Joel Hestness.
\newblock {Don't be lazy: CompleteP enables compute-efficient deep
  transformers}.
\newblock NeurIPS; arXiv:2505.01618, 2025.

\bibitem{arXiv:2311.00235}
Benoit Dherin.
\newblock {Implicit Biases in Multitask and Continual Learning from a Backward
  Error Analysis Perspective}.
\newblock NeurIPS Workshop on Mathematics of Modern Machine Learning, 2023.

\bibitem{arXiv:2502.01557}
Benoit Dherin, Benny Avelin, Anders Karlsson, Hanna Mazzawi, Javier Gonzalvo,
  and Michael Munn.
\newblock {How iteration composition influences convergence and stability in
  deep learning}.
\newblock Transactions on Machine Learning Research (TMLR), 2025.

\bibitem{arXiv:1703.04933}
Laurent Dinh, Razvan Pascanu, Samy Bengio, and Yoshua Bengio.
\newblock {Sharp Minima Can Generalize For Deep Nets}.
\newblock ICML, 2017.

\bibitem{arXiv:1102.2950}
Florian D{\"o}rfler and Francesco Bullo.
\newblock {Kron Reduction of Graphs with Applications to Electrical Networks}.
\newblock IEEE Transactions on Circuits and Systems I: Regular Papers,
  60(1):150--163, 2013.

\bibitem{arXiv:1806.00900}
Simon~S. Du, Wei Hu, and Jason~D. Lee.
\newblock {Algorithmic Regularization in Learning Deep Homogeneous Models:
  Layers are Automatically Balanced}.
\newblock NeurIPS, 2018.

\bibitem{arXiv:1703.11008}
Gintare~Karolina Dziugaite and Daniel~M. Roy.
\newblock {Computing Nonvacuous Generalization Bounds for Deep (Stochastic)
  Neural Networks with Many More Parameters than Training Data}.
\newblock UAI, 2017.

\bibitem{arXiv:2610.06238}
Leo Elmecker-Plakolm and Matthew~R. Wicker.
\newblock {Certification-Enhanced Generalization Bounds}.
\newblock NeurIPS, 2026.

\bibitem{arXiv:2110.06296}
Rahim Entezari, Hanie Sedghi, Olga Saukh, and Behnam Neyshabur.
\newblock {The Role of Permutation Invariance in Linear Mode Connectivity of
  Neural Networks}.
\newblock ICLR, 2022.

\bibitem{doi:10.1090/jams/852}
Charles Fefferman, Sanjoy Mitter, and Hariharan Narayanan.
\newblock {Testing the Manifold Hypothesis}.
\newblock Journal of the American Mathematical Society, 29(4):983--1049, 2016.

\bibitem{arXiv:1906.05271}
Vitaly Feldman.
\newblock {Does Learning Require Memorization? A Short Tale about a Long Tail}.
\newblock STOC 2020, pp. 954--959, 2020.

\bibitem{arXiv:2008.03703}
Vitaly Feldman and Chiyuan Zhang.
\newblock {What Neural Networks Memorize and Why: Discovering the Long Tail via
  Influence Estimation}.
\newblock NeurIPS, 2020.

\bibitem{arXiv:2010.01412}
Pierre Foret, Ariel Kleiner, Hossein Mobahi, and Behnam Neyshabur.
\newblock {Sharpness-Aware Minimization for Efficiently Improving
  Generalization}.
\newblock ICLR, 2021.

\bibitem{arXiv:1901.09491}
Stanislav Fort, Pawe{\l}~Krzysztof Nowak, Stanislaw Jastrzebski, and Srini
  Narayanan.
\newblock {Stiffness: A New Perspective on Generalization in Neural Networks}.
\newblock arXiv:1901.09491, 2019.

\bibitem{arXiv:1803.03635}
Jonathan Frankle and Michael Carbin.
\newblock {The Lottery Ticket Hypothesis: Finding Sparse, Trainable Neural
  Networks}.
\newblock ICLR, 2019.

\bibitem{arXiv:1912.05671}
Jonathan Frankle, Gintare~Karolina Dziugaite, Daniel~M. Roy, and Michael
  Carbin.
\newblock {Linear Mode Connectivity and the Lottery Ticket Hypothesis}.
\newblock ICML, 2020.

\bibitem{arXiv:2101.01152}
Spencer Frei, Yuan Cao, and Quanquan Gu.
\newblock {Provable Generalization of SGD-trained Neural Networks of Any Width
  in the Presence of Adversarial Label Noise}.
\newblock ICML, PMLR 139:3427--3438, 2021.

\bibitem{arXiv:2110.02424}
Sara Fridovich-Keil, Raphael Gontijo-Lopes, and Rebecca Roelofs.
\newblock {Spectral Bias in Practice: The Role of Function Frequency in
  Generalization}.
\newblock NeurIPS, 2022.

\bibitem{fukumizu-amari-2000}
Kenji Fukumizu and {Shun-ichi} Amari.
\newblock {Local Minima and Plateaus in Hierarchical Structures of Multilayer
  Perceptrons}.
\newblock Neural Networks 13(3), 317--327, 2000.

\bibitem{arXiv:1906.04868}
Kenji Fukumizu, Shoichiro Yamaguchi, {Yoh-ichi} Mototake, and Mirai Tanaka.
\newblock {Semi-flat minima and saddle points by embedding neural networks to
  overparameterization}.
\newblock NeurIPS, 2019.

\bibitem{arXiv:2310.08358}
Peifeng Gao, Qianqian Xu, Yibo Yang, Peisong Wen, Huiyang Shao, Zhiyong Yang,
  Bernard Ghanem, and Qingming Huang.
\newblock {Towards Demystifying the Generalization Behaviors When Neural
  Collapse Emerges}.
\newblock arXiv preprint (arXiv:2310.08358), 2023.

\bibitem{arXiv:1802.10026}
Timur Garipov, Pavel Izmailov, Dmitrii Podoprikhin, Dmitry Vetrov, and
  Andrew~Gordon Wilson.
\newblock {Loss Surfaces, Mode Connectivity, and Fast Ensembling of DNNs}.
\newblock NeurIPS, 2018.

\bibitem{arXiv:2512.04006}
Connall Garrod, Jonathan~P. Keating, and Christos Thrampoulidis.
\newblock {Diagonalizing the Softmax: Hadamard Initialization for Tractable
  Cross-Entropy Dynamics}.
\newblock NeurIPS (Spotlight); arXiv:2512.04006, 2026.

\bibitem{arXiv:2312.10794}
Borjan Geshkovski, Cyril Letrouit, Yury Polyanskiy, and Philippe Rigollet.
\newblock {A mathematical perspective on Transformers}.
\newblock Bulletin of the American Mathematical Society (arXiv:2312.10794),
  2025.

\bibitem{arXiv:1901.10159}
Behrooz Ghorbani, Shankar Krishnan, and Ying Xiao.
\newblock {An Investigation into Neural Net Optimization via Hessian Eigenvalue
  Density}.
\newblock ICML, 2019.

\bibitem{arXiv:2309.15111}
Margalit Glasgow.
\newblock {SGD Finds then Tunes Features in Two-Layer Neural Networks with
  Near-Optimal Sample Complexity: A Case Study in the XOR problem}.
\newblock ICLR, 2024.

\bibitem{arXiv:1909.11500}
Sebastian Goldt, Marc M{\'e}zard, Florent Krzakala, and Lenka Zdeborov{\'a}.
\newblock {Modelling the influence of data structure on learning in neural
  networks: the hidden manifold model}.
\newblock Physical Review X 10, 041044, 2020.

\bibitem{arXiv:2306.06179}
J.~Elisenda Grigsby, Kathryn Lindsey, and David Rolnick.
\newblock {Hidden symmetries of ReLU networks}.
\newblock ICML, PMLR 202:11734--11760, 2023.

\bibitem{arXiv:1812.04754}
Guy Gur-Ari, Daniel~A. Roberts, and Ethan Dyer.
\newblock {Gradient Descent Happens in a Tiny Subspace}.
\newblock arXiv preprint arXiv:1812.04754, 2018.

\bibitem{arXiv:1510.08560}
Mert G{\"u}rb{\"u}zbalaban, Asuman Ozdaglar, and Pablo~A. Parrilo.
\newblock {Why Random Reshuffling Beats Stochastic Gradient Descent}.
\newblock Mathematical Programming, 186:49--84, 2021.

\bibitem{arXiv:2209.04121}
Insu Han, Amir Zandieh, Jaehoon Lee, Roman Novak, Lechao Xiao, and Amin
  Karbasi.
\newblock {Fast Neural Kernel Embeddings for General Activations}.
\newblock NeurIPS, 2022.

\bibitem{arXiv:2106.02073}
X.~Y. Han, Vardan Papyan, and David~L. Donoho.
\newblock {Neural Collapse Under MSE Loss: Proximity to and Dynamics on the
  Central Path}.
\newblock ICLR 2022 (arXiv:2106.02073), 2021.

\bibitem{arXiv:1509.01240}
Moritz Hardt, Benjamin Recht, and Yoram Singer.
\newblock {Train faster, generalize better: Stability of stochastic gradient
  descent}.
\newblock ICML, 2016.

\bibitem{arXiv:1902.00744}
Haowei He, Gao Huang, and Yang Yuan.
\newblock {Asymmetric Valleys: Beyond Sharp and Flat Local Minima}.
\newblock NeurIPS, 2019.

\bibitem{hein-audibert-von-luxburg-2007}
Matthias Hein, Jean-Yves Audibert, and Ulrike von Luxburg.
\newblock {Graph Laplacians and their Convergence on Random Neighborhood
  Graphs}.
\newblock Journal of Machine Learning Research, 8:1325--1368, 2007.

\bibitem{helffer-klein-nier-2004}
Bernard Helffer, Markus Klein, and Francis Nier.
\newblock {Quantitative analysis of metastability in reversible diffusion
  processes via a Witten complex approach}.
\newblock Matem{\'a}tica Contempor{\^a}nea, 26:41--86, 2004.

\bibitem{hochreiter-schmidhuber-1997}
Sepp Hochreiter and J{\"u}rgen Schmidhuber.
\newblock {Flat Minima}.
\newblock Neural Computation 9(1):1-42, 1997.

\bibitem{arXiv:1908.02729}
Judy Hoffman, Daniel~A. Roberts, and Sho Yaida.
\newblock {Robust Learning with Jacobian Regularization}.
\newblock arXiv preprint arXiv:1908.02729, 2019.

\bibitem{arXiv:2006.07322}
Like Hui and Mikhail Belkin.
\newblock {Evaluation of Neural Architectures Trained with Square Loss vs
  Cross-Entropy in Classification Tasks}.
\newblock ICLR (arXiv:2006.07322), 2021.

\bibitem{arXiv:2602.07378}
Shota Imai, Sota Nishiyama, and Masaaki Imaizumi.
\newblock {Dichotomy of Feature Learning and Unlearning: Fast-Slow Analysis on
  Neural Networks with Stochastic Gradient Descent}.
\newblock ICML, PMLR 306:49670--49702, 2026.

\bibitem{arXiv:2603.05002}
Rustem Islamov, Michael Crawshaw, Jeremy Cohen, and Robert Gower.
\newblock {Non-Euclidean Gradient Descent Operates at the Edge of Stability}.
\newblock ICML; arXiv:2603.05002, 2026.

\bibitem{arXiv:2510.08023}
Akira Ito, Masanori Yamada, Daiki Chijiwa, and Atsutoshi Kumagai.
\newblock {Do We Really Need Permutations? Impact of Model Width on Linear Mode
  Connectivity}.
\newblock ICLR; arXiv:2510.08023, 2026.

\bibitem{arXiv:2402.04051}
Akira Ito, Masanori Yamada, and Atsutoshi Kumagai.
\newblock {Analysis of Linear Mode Connectivity via Permutation-Based Weight
  Matching: With Insights into Other Permutation Search Methods}.
\newblock ICLR; arXiv:2402.04051, 2025.

\bibitem{arXiv:1803.05407}
Pavel Izmailov, Dmitrii Podoprikhin, Timur Garipov, Dmitry Vetrov, and
  Andrew~Gordon Wilson.
\newblock {Averaging Weights Leads to Wider Optima and Better Generalization}.
\newblock UAI, 2018.

\bibitem{arXiv:1806.07572}
Arthur Jacot, Franck Gabriel, and Cl{\'e}ment Hongler.
\newblock {Neural Tangent Kernel: Convergence and Generalization in Neural
  Networks}.
\newblock NeurIPS, 2018.

\bibitem{arXiv:2106.15933}
Arthur Jacot, Fran{\c{c}}ois Ged, Berfin {\c{S}}im{\c{s}}ek, Cl{\'e}ment
  Hongler, and Franck Gabriel.
\newblock {Saddle-to-Saddle Dynamics in Deep Linear Networks: Small
  Initialization Training, Symmetry, and Sparsity}.
\newblock arXiv preprint arXiv:2106.15933, 2021.

\bibitem{arXiv:1711.04623}
Stanis{\l}aw Jastrz{\k{e}}bski, Zachary Kenton, Devansh Arpit, Nicolas Ballas,
  Asja Fischer, Yoshua Bengio, and Amos Storkey.
\newblock {Three Factors Influencing Minima in SGD}.
\newblock ICLR Workshop, 2018.

\bibitem{arXiv:2006.06657}
Ziwei Ji and Matus Telgarsky.
\newblock {Directional convergence and alignment in deep learning}.
\newblock NeurIPS, 2020.

\bibitem{arXiv:1912.02178}
Yiding Jiang, Behnam Neyshabur, Hossein Mobahi, Dilip Krishnan, and Samy
  Bengio.
\newblock {Fantastic Generalization Measures and Where to Find Them}.
\newblock ICLR, 2020.

\bibitem{arXiv:2602.03515}
Hyunji Jung, Sungbin Shin, and Namhoon Lee.
\newblock {Mitigating Staleness in Asynchronous Pipeline Parallelism via Basis
  Rotation}.
\newblock ICML, 2026.

\bibitem{arXiv:2310.02557}
Zahra Kadkhodaie, Florentin Guth, Eero~P. Simoncelli, and St{\'e}phane Mallat.
\newblock {Generalization in Diffusion Models Arises from Geometry-Adaptive
  Harmonic Representations}.
\newblock ICLR (Outstanding Paper), 2024.

\bibitem{arXiv:1806.01316}
Ryo Karakida, Shotaro Akaho, and {Shun-ichi} Amari.
\newblock {Universal Statistics of Fisher Information in Deep Neural Networks:
  Mean Field Approach}.
\newblock AISTATS (arXiv:1806.01316), 2019.

\bibitem{arXiv:1609.04836}
Nitish~Shirish Keskar, Dheevatsa Mudigere, Jorge Nocedal, Mikhail Smelyanskiy,
  and Ping Tak~Peter Tang.
\newblock {On Large-Batch Training for Deep Learning: Generalization Gap and
  Sharp Minima}.
\newblock ICLR, 2017.

\bibitem{arXiv:2010.13160}
Woojeong Kim, Suhyun Kim, Mincheol Park, and Geonseok Jeon.
\newblock {Neuron Merging: Compensating for Pruned Neurons}.
\newblock NeurIPS, 2020.

\bibitem{arXiv:2410.23819}
Seijin Kobayashi, Yassir Akram, and Johannes von Oswald.
\newblock {Weight decay induces low-rank attention layers}.
\newblock NeurIPS; arXiv:2410.23819, 2024.

\bibitem{arXiv:2310.06110}
Tanishq Kumar, Blake Bordelon, Samuel~J. Gershman, and Cengiz Pehlevan.
\newblock {Grokking as the Transition from Lazy to Rich Training Dynamics}.
\newblock ICLR, 2024.

\bibitem{arXiv:2012.04728}
Daniel Kunin, Javier Sagastuy-Brena, Surya Ganguli, Daniel~L.K. Yamins, and
  Hidenori Tanaka.
\newblock {Neural Mechanics: Symmetry and Broken Conservation Laws in Deep
  Learning Dynamics}.
\newblock ICLR, 2021.

\bibitem{arXiv:1905.12558}
Frederik Kunstner, Lukas Balles, and Philipp Hennig.
\newblock {Limitations of the Empirical Fisher Approximation for Natural
  Gradient Descent}.
\newblock NeurIPS (arXiv:1905.12558), 2019.

\bibitem{arXiv:1111.1055}
James~R. Lee, Shayan~Oveis Gharan, and Luca Trevisan.
\newblock {Multiway Spectral Partitioning and Higher-Order Cheeger
  Inequalities}.
\newblock Journal of the ACM, 61(6), Article 37:1--30, 2014.

\bibitem{arXiv:2003.02218}
Aitor Lewkowycz, Yasaman Bahri, Ethan Dyer, Jascha Sohl-Dickstein, and Guy
  Gur-Ari.
\newblock {The Large Learning Rate Phase of Deep Learning: The Catapult
  Mechanism}.
\newblock arXiv preprint arXiv:2003.02218, 2020.

\bibitem{arXiv:1511.06251}
Qianxiao Li, Cheng Tai, and Weinan E.
\newblock {Stochastic Modified Equations and Adaptive Stochastic Gradient
  Algorithms}.
\newblock ICML, 2017.

\bibitem{arXiv:2405.12489}
Xin-Chun Li, Jin-Lin Tang, Bo~Zhang, Lan Li, and De-Chuan Zhan.
\newblock {Exploring and Exploiting the Asymmetric Valley of Deep Neural
  Networks}.
\newblock NeurIPS, 2024.

\bibitem{arXiv:2012.09839}
Zhiyuan Li, Yuping Luo, and Kaifeng Lyu.
\newblock {Towards Resolving the Implicit Bias of Gradient Descent for Matrix
  Factorization: Greedy Low-Rank Learning}.
\newblock arXiv preprint arXiv:2012.09839, 2020.

\bibitem{arXiv:2110.06914}
Zhiyuan Li, Tianhao Wang, and Sanjeev Arora.
\newblock {What Happens after SGD Reaches Zero Loss? --A Mathematical
  Framework}.
\newblock ICLR, 2022.

\bibitem{arXiv:1506.08272}
Xiangru Lian, Yijun Huang, Yuncheng Li, and Ji~Liu.
\newblock {Asynchronous Parallel Stochastic Gradient for Nonconvex
  Optimization}.
\newblock NeurIPS, 2015.

\bibitem{arXiv:2603.04807}
Tongtong Liang, Esha Singh, Rahul Parhi, Alex Cloninger, and Yu-Xiang Wang.
\newblock {Does Sparse Connectivity Improve Generalization? Convolutional
  Networks Below the Edge of Stability}.
\newblock NeurIPS, 2026.

\bibitem{arXiv:2604.20446}
Elon Litman.
\newblock {The Origin of Edge of Stability}.
\newblock arXiv preprint (arXiv:2604.20446), 2026.

\bibitem{arXiv:2503.02809}
Liming Liu, Zixuan Zhang, Simon Du, and Tuo Zhao.
\newblock {A Minimalist Example of Edge-of-Stability and Progressive
  Sharpening}.
\newblock NeurIPS; arXiv:2503.02809, 2025.

\bibitem{arXiv:2007.00151}
Sheng Liu, Jonathan Niles-Weed, Narges Razavian, and Carlos Fernandez-Granda.
\newblock {Early-Learning Regularization Prevents Memorization of Noisy
  Labels}.
\newblock NeurIPS, 2020.

\bibitem{arXiv:2606.32005}
Zijian Liu.
\newblock {Random Reshuffling Dominates Stochastic Gradient Descent}.
\newblock COLT, PMLR 336:4859--4882, 2026.

\bibitem{arXiv:2205.10343}
Ziming Liu, Ouail Kitouni, Niklas Nolte, Eric~J. Michaud, Max Tegmark, and Mike
  Williams.
\newblock {Towards Understanding Grokking: An Effective Theory of
  Representation Learning}.
\newblock NeurIPS, 2022.

\bibitem{arXiv:2210.01117}
Ziming Liu, Eric~J. Michaud, and Max Tegmark.
\newblock {Omnigrok: Grokking Beyond Algorithmic Data}.
\newblock ICLR, 2023.

\bibitem{arXiv:2406.03696}
Jackie Lok, Rishi Sonthalia, and Elizaveta Rebrova.
\newblock {Error Dynamics of Mini-Batch Gradient Descent with Random
  Reshuffling for Least Squares Regression}.
\newblock ALT; arXiv:2406.03696, 2025.

\bibitem{arXiv:2205.10733}
Yucheng Lu, Wentao Guo, and Christopher M.~De Sa.
\newblock {GraB: Finding Provably Better Data Permutations than Random
  Reshuffling}.
\newblock NeurIPS, Vol. 35, 8969--8981, 2022.

\bibitem{arXiv:2010.08153}
Tao Luo, Zheng Ma, Zhi-Qin~John Xu, and Yaoyu Zhang.
\newblock {On the exact computation of linear frequency principle dynamics and
  its generalization}.
\newblock arXiv preprint, 2020.

\bibitem{arXiv:1906.09235}
Tao Luo, Zheng Ma, Zhi-Qin~John Xu, and Yaoyu Zhang.
\newblock {Theory of the Frequency Principle for General Deep Neural Networks}.
\newblock CSIAM Transactions on Applied Mathematics, 2021.

\bibitem{arXiv:1906.05890}
Kaifeng Lyu and Jian Li.
\newblock {Gradient Descent Maximizes the Margin of Homogeneous Neural
  Networks}.
\newblock ICLR, 2020.

\bibitem{arXiv:2203.02240}
Chao Ma, Daniel Kunin, Lei Wu, and Lexing Ying.
\newblock {Beyond the Quadratic Approximation: The Multiscale Structure of
  Neural Network Loss Landscapes}.
\newblock Journal of Machine Learning (arXiv:2203.02240), 2022.

\bibitem{arXiv:2006.10455}
Hartmut Maennel, Ibrahim Alabdulmohsin, Ilya Tolstikhin, Robert J.~N. Baldock,
  Olivier Bousquet, Sylvain Gelly, and Daniel Keysers.
\newblock {What Do Neural Networks Learn When Trained With Random Labels?}
\newblock NeurIPS, 2020.

\bibitem{arXiv:2605.13434}
Ammar Mahran, Artavazd Maranjyan, and Peter Richt{\'a}rik.
\newblock {Rescaled Asynchronous SGD: Optimal Distributed Optimization under
  Data and System Heterogeneity}.
\newblock NeurIPS; arXiv:2605.13434, 2026.

\bibitem{arXiv:1601.04920}
St{\'e}phane Mallat.
\newblock {Understanding Deep Convolutional Networks}.
\newblock Philosophical Transactions of the Royal Society A (arXiv:1601.04920),
  2016.

\bibitem{arXiv:2501.16168}
Artavazd Maranjyan, Alexander Tyurin, and Peter Richt{\'a}rik.
\newblock {Ringmaster ASGD: The First Asynchronous SGD with Optimal Time
  Complexity}.
\newblock ICML, 2025.

\bibitem{arXiv:2506.06194}
Sibylle Marcotte, R{\'e}mi Gribonval, and Gabriel Peyr{\'e}.
\newblock {Transformative or Conservative? Conservation laws for ResNets and
  Transformers}.
\newblock arXiv preprint arXiv:2506.06194, 2025.

\bibitem{martens-etal-2020}
James Martens.
\newblock {New Insights and Perspectives on the Natural Gradient Method}.
\newblock Journal of Machine Learning Research (JMLR), 21(146):1--76, 2020.

\bibitem{arXiv:1503.05671}
James Martens and Roger Grosse.
\newblock {Optimizing Neural Networks with Kronecker-factored Approximate
  Curvature}.
\newblock ICML, PMLR 37:2408--2417, 2015.

\bibitem{arXiv:1908.05355}
Song Mei and Andrea Montanari.
\newblock {The generalization error of random features regression: Precise
  asymptotics and the double descent curve}.
\newblock Communications on Pure and Applied Mathematics 75(4):667-766, 2022.

\bibitem{arXiv:1202.1510}
Georg Menz and Andr{\'e} Schlichting.
\newblock {Poincar{\'e} and Logarithmic Sobolev Inequalities by Decomposition
  of the Energy Landscape}.
\newblock The Annals of Probability, 42(5):1809--1884, 2014.

\bibitem{arXiv:2610.33208}
Marco Miani, Albert~Kj{\o}ller Jacobsen, Albert~Lopez i~Serrano, S{\o}ren
  Hauberg, and Georgios Arvanitidis.
\newblock {Lower expected Fisher rank implies better PAC generalization}.
\newblock arXiv preprint (arXiv:2610.33208), 2026.

\bibitem{doi:10.1103/RevModPhys.52.617}
Louis Michel.
\newblock {Symmetry defects and broken symmetry. Configurations Hidden
  Symmetry}.
\newblock Reviews of Modern Physics 52, 617, 1980.

\bibitem{arXiv:2310.17247}
Jack Miller, Charles O'Neill, and Thang Bui.
\newblock {Grokking Beyond Neural Networks: An Empirical Exploration with Model
  Complexity}.
\newblock arXiv preprint arXiv:2310.17247, 2024.

\bibitem{arXiv:2206.07638}
Konstantin Mishchenko, Francis Bach, Mathieu Even, and Blake Woodworth.
\newblock {Asynchronous SGD Beats Minibatch SGD Under Arbitrary Delays}.
\newblock NeurIPS, 2022.

\bibitem{arXiv:2006.05988}
Konstantin Mishchenko, Ahmed Khaled, and Peter Richt{\'a}rik.
\newblock {Random Reshuffling: Simple Analysis with Vast Improvements}.
\newblock NeurIPS, Vol. 33, 17309--17320, 2020.

\bibitem{arXiv:1605.09774}
Ioannis Mitliagkas, Ce~Zhang, Stefan Hadjis, and Christopher R{\'e}.
\newblock {Asynchrony begets Momentum, with an Application to Deep Learning}.
\newblock Allerton, 2016.

\bibitem{arXiv:2011.11619}
Dustin~G. Mixon, Hans Parshall, and Jianyi Pi.
\newblock {Neural collapse with unconstrained features}.
\newblock Sampling Theory, Signal Processing, and Data Analysis
  (arXiv:2011.11619), 2020.

\bibitem{arXiv:2605.10290}
Lucas Morisset, Alain Durmus, and Adrien Hardy.
\newblock {Characterizing the Generalization Error of Random Feature Regression
  with Arbitrary Data-Augmentation}.
\newblock NeurIPS, 2026.

\bibitem{doi:10.1016/j.acha.2005.07.004}
Boaz Nadler, St{\'e}phane Lafon, Ronald~R. Coifman, and Ioannis~G. Kevrekidis.
\newblock {Diffusion Maps, Spectral Clustering and Reaction Coordinates of
  Dynamical Systems}.
\newblock Applied and Computational Harmonic Analysis, 21(1):113--127, 2006.

\bibitem{arXiv:1912.02292}
Preetum Nakkiran, Gal Kaplun, Yamini Bansal, Tristan Yang, Boaz Barak, and Ilya
  Sutskever.
\newblock {Deep Double Descent: Where Bigger Models and More Data Hurt}.
\newblock ICLR, 2020.

\bibitem{arXiv:1905.11604}
Preetum Nakkiran, Gal Kaplun, Dimitris Kalimeris, Tristan Yang, Benjamin~L.
  Edelman, Fred Zhang, and Boaz Barak.
\newblock {SGD on Neural Networks Learns Functions of Increasing Complexity}.
\newblock NeurIPS, 2019.

\bibitem{arXiv:2301.05217}
Neel Nanda, Lawrence Chan, Tom Lieberum, Jess Smith, and Jacob Steinhardt.
\newblock {Progress measures for grokking via mechanistic interpretability}.
\newblock ICLR, 2023.

\bibitem{arXiv:1506.02617}
Behnam Neyshabur, Ruslan Salakhutdinov, and Nathan Srebro.
\newblock {Path-SGD: Path-Normalized Optimization in Deep Neural Networks}.
\newblock NeurIPS, 2015.

\bibitem{arXiv:1412.6614}
Behnam Neyshabur, Ryota Tomioka, and Nathan Srebro.
\newblock {In Search of the Real Inductive Bias: On the Role of Implicit
  Regularization in Deep Learning}.
\newblock ICLR Workshop, 2015.

\bibitem{arXiv:1410.6021}
Eddie Nijholt, Bob Rink, and Jan Sanders.
\newblock {Graph fibrations and symmetries of network dynamics}.
\newblock Journal of Differential Equations, 261(9):4861--4896, 2016.

\bibitem{arXiv:1106.5730}
Feng Niu, Benjamin Recht, Christopher Re, and Stephen~J. Wright.
\newblock {Hogwild!: A Lock-Free Approach to Parallelizing Stochastic Gradient
  Descent}.
\newblock NeurIPS, 2011.

\bibitem{arXiv:1802.08760}
Roman Novak, Yasaman Bahri, Daniel~A. Abolafia, Jeffrey Pennington, and Jascha
  Sohl-Dickstein.
\newblock {Sensitivity and Generalization in Neural Networks: an Empirical
  Study}.
\newblock ICLR, 2018.

\bibitem{doi:10.1007/BF01941322}
Richard~S. Palais.
\newblock {The principle of symmetric criticality}.
\newblock Communications in Mathematical Physics 69, 19--30, 1979.

\bibitem{arXiv:1901.08244}
Vardan Papyan.
\newblock {Measurements of Three-Level Hierarchical Structure in the Outliers
  in the Spectrum of Deepnet Hessians}.
\newblock ICML, 2019.

\bibitem{arXiv:2008.08186}
Vardan Papyan, X.~Y. Han, and David~L. Donoho.
\newblock {Prevalence of Neural Collapse during the terminal phase of deep
  learning training}.
\newblock PNAS (arXiv:2008.08186), 2020.

\bibitem{arXiv:2304.00488}
Scott Pesme and Nicolas Flammarion.
\newblock {Saddle-to-Saddle Dynamics in Diagonal Linear Networks}.
\newblock NeurIPS, 2023.

\bibitem{arXiv:2106.09524}
Scott Pesme, Loucas Pillaud-Vivien, and Nicolas Flammarion.
\newblock {Implicit Bias of SGD for Diagonal Linear Networks: a Provable
  Benefit of Stochasticity}.
\newblock NeurIPS, 2021.

\bibitem{arXiv:1611.00740}
Tomaso Poggio, Hrushikesh Mhaskar, Lorenzo Rosasco, Brando Miranda, and Qianli
  Liao.
\newblock {Why and When Can Deep --- but Not Shallow --- Networks Avoid the
  Curse of Dimensionality: A Review}.
\newblock International Journal of Automation and Computing, 14(5):503--519,
  2017.

\bibitem{arXiv:2104.08894}
Phillip Pope, Chen Zhu, Ahmed Abdelkader, Micah Goldblum, and Tom Goldstein.
\newblock {The Intrinsic Dimension of Images and Its Impact on Learning}.
\newblock ICLR (Spotlight), 2021.

\bibitem{arXiv:2201.02177}
Alethea Power, Yuri Burda, Harri Edwards, Igor Babuschkin, and Vedant Misra.
\newblock {Grokking: Generalization Beyond Overfitting on Small Algorithmic
  Datasets}.
\newblock arXiv preprint arXiv:2201.02177, 2022.

\bibitem{arXiv:1806.08734}
Nasim Rahaman, Aristide Baratin, Devansh Arpit, Felix Draxler, Min Lin, Fred~A.
  Hamprecht, Yoshua Bengio, and Aaron Courville.
\newblock {On the Spectral Bias of Neural Networks}.
\newblock ICML, PMLR 97, 5301--5310, 2019.

\bibitem{rangamani-et-al-2023}
Akshay Rangamani, Marius Lindegaard, Tomer Galanti, and Tomaso~A. Poggio.
\newblock {Feature Learning in Deep Classifiers through Intermediate Neural
  Collapse}.
\newblock ICML, PMLR 202:28729--28745, 2023.

\bibitem{arXiv:2411.01350}
Hrithik Ravi, Clayton Scott, Daniel Soudry, and Yair Wang.
\newblock {The Implicit Bias of Gradient Descent on Separable Multiclass Data}.
\newblock arXiv preprint (arXiv:2411.01350), 2024.

\bibitem{arXiv:2601.19756}
Yunwei Ren, Yatin Dandi, Florent Krzakala, and Jason~D. Lee.
\newblock {Provable Learning of Random Hierarchy Models and Hierarchical
  Shallow-to-Deep Chaining}.
\newblock arXiv preprint (arXiv:2601.19756), 2026.

\bibitem{arXiv:2410.19637}
Riccardo Rende, Federica Gerace, Alessandro Laio, and Sebastian Goldt.
\newblock {A distributional simplicity bias in the learning dynamics of
  transformers}.
\newblock NeurIPS, 2024.

\bibitem{arXiv:1209.3209}
Bob Rink and Jan Sanders.
\newblock {Coupled cell networks: semigroups, Lie algebras and normal forms}.
\newblock arXiv v1, 2012.

\bibitem{arXiv:1304.1460}
Bob Rink and Jan Sanders.
\newblock {Coupled cell networks and their hidden symmetries}.
\newblock arXiv v1, 2013.

\bibitem{arXiv:1706.04454}
Levent Sagun, Utku Evci, V.~U{\u{g}}ur G{\"u}ney, Yann Dauphin, and L{\'e}on
  Bottou.
\newblock {Empirical Analysis of the Hessian of Over-Parametrized Neural
  Networks}.
\newblock ICLR Workshop, 2018.

\bibitem{arXiv:1904.06963}
Karthik~A. Sankararaman, Soham De, Zheng Xu, W.~Ronny Huang, and Tom Goldstein.
\newblock {The Impact of Neural Network Overparameterization on Gradient
  Confusion and Stochastic Gradient Descent}.
\newblock ICML, 2020.

\bibitem{saxe-et-al-2018}
Andrew~M. Saxe, Yamini Bansal, Joel Dapello, Madhu~S. Advani, Artemy
  Kolchinsky, Brendan~D. Tracey, and David~D. Cox.
\newblock {On the Information Bottleneck Theory of Deep Learning}.
\newblock ICLR, 2018.

\bibitem{arXiv:2402.16991}
Antonio Sclocchi, Alessandro Favero, and Matthieu Wyart.
\newblock {A Phase Transition in Diffusion Models Reveals the Hierarchical
  Nature of Data}.
\newblock Proceedings of the National Academy of Sciences (PNAS)
  (arXiv:2402.16991), 2025.

\bibitem{arXiv:2105.14301}
Haozhe Shan and Blake Bordelon.
\newblock {A Theory of Neural Tangent Kernel Alignment and Its Influence on
  Training}.
\newblock arXiv preprint arXiv:2105.14301, 2022.

\bibitem{arXiv:2404.06498}
Ekansh Sharma, Devin Kwok, Tom Denton, Daniel~M. Roy, David Rolnick, and
  Gintare~Karolina Dziugaite.
\newblock {Simultaneous linear connectivity of neural networks modulo
  permutation}.
\newblock ECML PKDD 2024; arXiv:2404.06498, 2024.

\bibitem{doi:10.1109/34.868688}
Jianbo Shi and Jitendra Malik.
\newblock {Normalized Cuts and Image Segmentation}.
\newblock IEEE Transactions on Pattern Analysis and Machine Intelligence,
  22(8):888--905, 2000.

\bibitem{arXiv:2606.05957}
Tejas~Pradeep Shirodkar.
\newblock {Dead Directions: Geometric Singular Learning}.
\newblock arXiv preprint arXiv:2606.05957, 2026.

\bibitem{arXiv:2606.19491}
Tejas~Pradeep Shirodkar and P.~J. Narayanan.
\newblock {Algebraic Dead Directions in LayerNorm Transformers: A
  Forward-Pass-Only Diagnostic at LLM Scale}.
\newblock arXiv preprint arXiv:2606.19491, 2026.

\bibitem{doi:10.1109/TSP.2015.2512529}
David~I. Shuman, Mohammad~Javad Faraji, and Pierre Vandergheynst.
\newblock {A Multiscale Pyramid Transform for Graph Signals}.
\newblock IEEE Transactions on Signal Processing, 64(8):2119--2134, 2016.

\bibitem{arXiv:1703.00810}
Ravid Shwartz-Ziv and Naftali Tishby.
\newblock {Opening the Black Box of Deep Neural Networks via Information}.
\newblock arXiv preprint arXiv:1703.00810, 2017.

\bibitem{simon-1962}
Herbert~A. Simon.
\newblock {The Architecture of Complexity}.
\newblock Proceedings of the American Philosophical Society, 106(6):467--482,
  1962.

\bibitem{arXiv:2105.12221}
Berfin {\c{S}}im{\c{s}}ek, Fran{\c{c}}ois Ged, Arthur Jacot, Francesco Spadaro,
  Cl{\'e}ment Hongler, Wulfram Gerstner, and Johanni Brea.
\newblock {Geometry of the Loss Landscape in Overparameterized Neural Networks:
  Symmetries and Invariances}.
\newblock ICML, PMLR 139, 2021.

\bibitem{arXiv:2101.12176}
Samuel~L. Smith, Benoit Dherin, David G.~T. Barrett, and Soham De.
\newblock {On the Origin of Implicit Regularization in Stochastic Gradient
  Descent}.
\newblock ICLR, 2021.

\bibitem{arXiv:1605.08254}
Jure Sokoli{\'c}, Raja Giryes, Guillermo Sapiro, and Miguel R.~D. Rodrigues.
\newblock {Robust Large Margin Deep Neural Networks}.
\newblock IEEE Transactions on Signal Processing 65(16):4265-4280, 2017.

\bibitem{arXiv:2011.13456}
Yang Song, Jascha Sohl-Dickstein, Diederik~P. Kingma, Abhishek Kumar, Stefano
  Ermon, and Ben Poole.
\newblock {Score-Based Generative Modeling through Stochastic Differential
  Equations}.
\newblock ICLR (Oral), 2021.

\bibitem{arXiv:1710.10345}
Daniel Soudry, Elad Hoffer, Mor~Shpigel Nacson, Suriya Gunasekar, and Nathan
  Srebro.
\newblock {The Implicit Bias of Gradient Descent on Separable Data}.
\newblock JMLR 19(70), 1--57, 2018.

\bibitem{doi:10.1017/S0305004107000345}
Ian Stewart.
\newblock {The lattice of balanced equivalence relations of a coupled cell
  network}.
\newblock Mathematical Proceedings of the Cambridge Philosophical Society 143,
  165--183, 2007.

\bibitem{arXiv:2405.14468}
Peter S{\'u}ken{\'\i}k, Daniel Beaglehole, and Marco Mondelli.
\newblock {Neural collapse vs. low-rank bias: Is deep neural collapse really
  optimal?}
\newblock NeurIPS (arXiv:2405.14468), 2024.

\bibitem{arXiv:2505.15239}
Peter S{\'u}ken{\'\i}k, Christoph~H. Lampert, and Marco Mondelli.
\newblock {Neural Collapse is Globally Optimal in Deep Regularized ResNets and
  Transformers}.
\newblock arXiv preprint (arXiv:2505.15239), 2025.

\bibitem{arXiv:2305.13165}
Peter S{\'u}ken{\'\i}k, Marco Mondelli, and Christoph~H. Lampert.
\newblock {Deep Neural Collapse Is Provably Optimal for the Deep Unconstrained
  Features Model}.
\newblock NeurIPS (arXiv:2305.13165), 2023.

\bibitem{sun-etal-2026}
Zhongtian Sun, Fan Mo, Prayag Tiwari, and Kelin Xia.
\newblock {Memorization Is Folding: Topological Signatures of Noisy-Label
  Learning}.
\newblock NeurIPS, 2026.

\bibitem{arXiv:2606.29554}
John~M. Sweeney.
\newblock {Optimizer Memory Makes Shuffle Order a First-Order Source of
  Fine-Tuning Noise}.
\newblock arXiv preprint (arXiv:2606.29554), 2026.

\bibitem{arXiv:2605.06395}
Kartik Tandon, Julian~J. Gould, Tanishq Bhatia, Francesca Dominici, Alejandro
  Ribeiro, and Claudio Battiloro.
\newblock {Consistent Geometric Deep Learning via Hilbert Bundles and Cellular
  Sheaves}.
\newblock NeurIPS, 2026.

\bibitem{doi:10.1126/science.290.5500.2319}
Joshua~B. Tenenbaum, Vin de~Silva, and John~C. Langford.
\newblock {A Global Geometric Framework for Nonlinear Dimensionality
  Reduction}.
\newblock Science, 290(5500):2319--2323, 2000.

\bibitem{arXiv:2206.04817}
Vimal Thilak, Etai Littwin, Shuangfei Zhai, Omid Saremi, Roni Paiss, and Joshua
  Susskind.
\newblock {The Slingshot Mechanism: An Empirical Study of Adaptive Optimizers
  and the Grokking Phenomenon}.
\newblock arXiv preprint arXiv:2206.04817, 2022.

\bibitem{arXiv:2410.22069}
Nikolaos Tsilivis, Eitan Gronich, Julia Kempe, and Gal Vardi.
\newblock {Flavors of Margin: Implicit Bias of Steepest Descent in Homogeneous
  Neural Networks}.
\newblock arXiv preprint (arXiv:2410.22069), 2024.

\bibitem{arXiv:2604.19740}
Mario Tuci, Caner Korkmaz, Umut {\c{S}}im{\c{s}}ekli, and Tolga Birdal.
\newblock {Generalization at the Edge of Stability}.
\newblock NeurIPS; arXiv:2604.19740, 2026.

\bibitem{arXiv:2309.02390}
Vikrant Varma, Rohin Shah, Zachary Kenton, J{\'a}nos Kram{\'a}r, and Ramana
  Kumar.
\newblock {Explaining grokking through circuit efficiency}.
\newblock arXiv preprint arXiv:2309.02390, 2023.

\bibitem{arXiv:2408.15894}
Osvaldo Velarde, Lucas~C. Parra, Paolo Boldi, and Hern{\'a}n~A. Makse.
\newblock {The Role of Fibration Symmetries in Geometric Deep Learning}.
\newblock arXiv v1, 2024.

\bibitem{arXiv:2609.01768}
Osvaldo~M. Velarde, Lucas~C. Parra, Alireza Hashemi, and Hern{\'a}n~A. Makse.
\newblock {Emergence of Fibrations, Compression, and Symmetry Breaking in
  Artificial Neural Networks}.
\newblock arXiv v1, 2026.

\bibitem{arXiv:2006.11727}
Verner Vla{\v{c}}i{\'c} and Helmut B{\"o}lcskei.
\newblock {Affine symmetries and neural network identifiability}.
\newblock Advances in Mathematics, article 107485, 2021.

\bibitem{arXiv:1906.06994}
Verner Vla{\v{c}}i{\'c} and Helmut B{\"o}lcskei.
\newblock {Neural network identifiability for a family of sigmoidal
  nonlinearities}.
\newblock Constructive Approximation, 55:173--224, 2022.

\bibitem{arXiv:0711.0189}
Ulrike von Luxburg.
\newblock {A Tutorial on Spectral Clustering}.
\newblock Statistics and Computing, 17(4):395--416, 2007.

\bibitem{arXiv:2510.00504}
Hong-Yi Wang, Di~Luo, Tomaso Poggio, Isaac~L. Chuang, and Liu Ziyin.
\newblock {A universal compression theory for lottery ticket hypothesis and
  neural scaling laws}.
\newblock arXiv preprint arXiv:2510.00504, 2026.

\bibitem{arXiv:2608.21752}
Hong-Yi Wang, Mingze Wang, and Liu Ziyin.
\newblock {Width-Independent Compressibility of Deep Neural Networks}.
\newblock arXiv preprint, v1, 2026.

\bibitem{arXiv:2411.13169}
Peng Wang, Li~Shen, Zerui Tao, Yan Sun, Guodong Zheng, and Dacheng Tao.
\newblock {A Unified Analysis for Finite Weight Averaging}.
\newblock arXiv preprint arXiv:2411.13169, 2024.

\bibitem{arXiv:2611.29043}
Vincent~X. Wang and Vikas Garg.
\newblock {Mirror Descent at the Edge of Stability}.
\newblock arXiv preprint (arXiv:2611.29043), 2026.

\bibitem{arXiv:1208.6338}
Sumio Watanabe.
\newblock {A Widely Applicable Bayesian Information Criterion}.
\newblock Journal of Machine Learning Research, 14:867--897, 2013.

\bibitem{doi:10.4310/jdg/1214437492}
Edward Witten.
\newblock {Supersymmetry and Morse theory}.
\newblock Journal of Differential Geometry, 17(4):661--692, 1982.

\bibitem{arXiv:2002.09277}
Blake Woodworth, Suriya Gunasekar, Jason~D. Lee, Edward Moroshko, Pedro
  Savarese, Itay Golan, Daniel Soudry, and Nathan Srebro.
\newblock {Kernel and Rich Regimes in Overparametrized Models}.
\newblock COLT, 2020.

\bibitem{arXiv:2501.19104}
Diyuan Wu and Marco Mondelli.
\newblock {Neural Collapse Beyond the Unconstrained Features Model: Landscape,
  Dynamics, and Generalization in the Mean-Field Regime}.
\newblock arXiv preprint (arXiv:2501.19104), 2025.

\bibitem{arXiv:2406.06420}
Xiaodong Wu, Wenyi Yu, Chao Zhang, and Philip~C. Woodland.
\newblock {An Improved Empirical Fisher Approximation for Natural Gradient
  Descent}.
\newblock NeurIPS (arXiv:2406.06420), 2024.

\bibitem{arXiv:2404.04454}
Shuo Xie and Zhiyuan Li.
\newblock {Implicit Bias of AdamW: $\ell_\infty$ Norm Constrained
  Optimization}.
\newblock ICML; arXiv:2404.04454, 2024.

\bibitem{arXiv:2610.04533}
Cheng Xu, Pengxiao Lin, Zhangchen Zhou, and Zhi-Qin~John Xu.
\newblock {Weight Decay and Neuron Condensation: A Three-Stage Analysis of
  Two-Layer ReLU Networks}.
\newblock arXiv preprint arXiv:2610.04533, 2026.

\bibitem{arXiv:1901.06523}
Zhi-Qin~John Xu, Yaoyu Zhang, Tao Luo, Yanyang Xiao, and Zheng Ma.
\newblock {Frequency Principle: Fourier Analysis Sheds Light on Deep Neural
  Networks}.
\newblock Communications in Computational Physics, 2020.

\bibitem{arXiv:2011.14522}
Greg Yang and Edward~J. Hu.
\newblock {Tensor Programs IV: Feature Learning in Infinite-Width Neural
  Networks}.
\newblock ICML, 2021.

\bibitem{arXiv:2310.02244}
Greg Yang, Dingli Yu, Chen Zhu, and Soufiane Hayou.
\newblock {Tensor Programs VI: Feature Learning in Infinite-Depth Neural
  Networks}.
\newblock ICLR; arXiv:2310.02244, 2024.

\bibitem{arXiv:2412.05144}
Jiang Yang, Yuxiang Zhao, and Quanhui Zhu.
\newblock {$\varepsilon$-rank and the Staircase Phenomenon: New Insights into
  Neural Network Training Dynamics}.
\newblock arXiv preprint (arXiv:2412.05144), 2024.

\bibitem{arXiv:2512.21075}
Zihan Yao, Ruoyu Wu, and Tianxiang Gao.
\newblock {Feature Learning Dynamics in Infinite-Depth Neural Networks}.
\newblock arXiv preprint arXiv:2512.21075, 2025.

\bibitem{arXiv:1706.05699}
Dong Yin, Ashwin Pananjady, Max Lam, Dimitris Papailiopoulos, Kannan
  Ramchandran, and Peter Bartlett.
\newblock {Gradient Diversity: a Key Ingredient for Scalable Distributed
  Learning}.
\newblock AISTATS, 2018.

\bibitem{yu-etal-2026}
Qingyuan Yu, Nuri~Mert Vural, Xin Tong, and Murat~A. Erdogdu.
\newblock {Feature learning in high-dimensions under structured covariance:
  Scaling laws in quadratic networks}.
\newblock NeurIPS, 2026.

\bibitem{arXiv:2503.06001}
Keyao Zhan, Puheng Li, and Lei Wu.
\newblock {Analyzing the Role of Permutation Invariance in Linear Mode
  Connectivity}.
\newblock AISTATS; arXiv:2503.06001, 2025.

\bibitem{arXiv:1611.03530}
Chiyuan Zhang, Samy Bengio, Moritz Hardt, Benjamin Recht, and Oriol Vinyals.
\newblock {Understanding deep learning requires rethinking generalization}.
\newblock ICLR, 2017.

\bibitem{arXiv:1511.05950}
Wei Zhang, Suyog Gupta, Xiangru Lian, and Ji~Liu.
\newblock {Staleness-Aware Async-SGD for Distributed Deep Learning}.
\newblock IJCAI, 2016.

\bibitem{arXiv:2111.15527}
Yaoyu Zhang, Yuqing Li, Zhongwang Zhang, Tao Luo, and Zhi-Qin~John Xu.
\newblock {Embedding Principle: a hierarchical structure of loss landscape of
  deep neural networks}.
\newblock Journal of Machine Learning, 1(1):60--113, 2022.

\bibitem{arXiv:2105.14573}
Yaoyu Zhang, Zhongwang Zhang, Tao Luo, and Zhi-Qin~John Xu.
\newblock {Embedding Principle of Loss Landscape of Deep Neural Networks}.
\newblock NeurIPS, 2021.

\bibitem{arXiv:2512.20607}
Yedi Zhang, Andrew Saxe, and Peter~E. Latham.
\newblock {Saddle-to-Saddle Dynamics Explains A Simplicity Bias Across Neural
  Network Architectures}.
\newblock ICLR, 2026.

\bibitem{arXiv:2510.09564}
Jiajie Zhao, Tao Luo, and Yaoyu Zhang.
\newblock {Architecture Induces Structural Invariant Manifolds of Neural
  Network Training Dynamics}.
\newblock arXiv preprint arXiv:2510.09564, 2026.

\bibitem{arXiv:2603.00541}
Chenyu Zheng, Rongzhen Wang, Xinyu Zhang, and Chongxuan Li.
\newblock {Spectral Condition for $\mu$P under Width-Depth Scaling}.
\newblock arXiv preprint arXiv:2603.00541, 2026.

\bibitem{arXiv:1609.08326}
Shuxin Zheng, Qi~Meng, Taifeng Wang, Wei Chen, Nenghai Yu, Zhi-Ming Ma, and
  Tie-Yan Liu.
\newblock {Asynchronous Stochastic Gradient Descent with Delay Compensation}.
\newblock ICML, 2017.

\bibitem{arXiv:2105.02375}
Zhihui Zhu, Tianyu Ding, Jinxin Zhou, Xiao Li, Chong You, Jeremias Sulam, and
  Qing Qu.
\newblock {A Geometric Analysis of Neural Collapse with Unconstrained
  Features}.
\newblock NeurIPS (arXiv:2105.02375), 2021.

\bibitem{arXiv:2003.07422}
Piotr Zielinski, Shankar Krishnan, and Satrajit Chatterjee.
\newblock {Weak and Strong Gradient Directions: Explaining Memorization,
  Generalization, and Hardness of Examples at Scale}.
\newblock arXiv preprint arXiv:2003.07422, 2020.

\bibitem{arXiv:2309.16932}
Liu Ziyin.
\newblock {Symmetry Induces Structure and Constraint of Learning}.
\newblock ICML, PMLR 235, 2024.

\end{thebibliography}
\end{document}